\documentclass[twoside]{article}

\let\appendixaddcontentsline\addcontentsline
\usepackage[preprint]{aistats2027}

\usepackage{amsmath}
\usepackage{amssymb}
\usepackage{amsthm}
\usepackage{thmtools}
\usepackage{mathtools}

\usepackage{booktabs}
\usepackage{array}
\usepackage{xcolor}

\usepackage{algorithm,algpseudocode}

\usepackage{url}
\usepackage[hidelinks]{hyperref}
\hypersetup{
    pdftitle={A Frequentist Analysis of Convergence and Regret in Local Bayesian Optimization},
    pdfauthor={Alexander von Rohr, Claire Vernade, Christian Fiedler}
  }
\usepackage{cleveref}
\usepackage{paralist}
\usepackage{enumitem}

\newtheorem{theorem}{Theorem}
\newtheorem{assumption}{Assumption}
\newtheorem{lemma}{Lemma}
\newtheorem{proposition}{Proposition}
\newtheorem{remark}{Remark}
\newtheorem{corollary}{Corollary}

\crefname{theorem}{Theorem}{Theorems}
\crefname{proposition}{Proposition}{Propositions}
\crefname{corollary}{Corollary}{Corollaries}
\crefname{lemma}{Lemma}{Lemmas}
\crefname{assumption}{Assumption}{Assumptions}
\crefname{remark}{Remark}{Remarks}
\crefname{figure}{Fig.}{Figs.}

\Crefname{theorem}{Theorem}{Theorems}
\Crefname{proposition}{Proposition}{Propositions}
\Crefname{corollary}{Corollary}{Corollaries}
\Crefname{lemma}{Lemma}{Lemmas}
\Crefname{assumption}{Assumption}{Assumptions}
\Crefname{remark}{Remark}{Remarks}
\Crefname{figure}{Figure}{Figures}

\usepackage[round]{natbib}

\newcommand{\RR}{\mathbb{R}}
\newcommand{\NN}{\mathbb{N}}
\newcommand{\PP}{\mathbb{P}}
\newcommand{\EE}{\mathbb{E}}
\newcommand{\Normal}{\mathcal{N}}
\newcommand{\GP}{\mathcal{GP}}

\newcommand{\domain}{\mathcal{X}}
\newcommand{\dataset}{\mathcal{D}}
\newcommand{\rkhs}{H_k}
\newcommand{\fstar}{f_\ast}
\newcommand{\gradwidth}{\mathcal{V}}
\newcommand{\batchsize}{b}
\newcommand{\confEvent}{\mathcal{E}}

\DeclarePairedDelimiter{\abs}{\lvert}{\rvert}
\DeclarePairedDelimiter{\norm}{\lVert}{\rVert}
\DeclarePairedDelimiterX{\inner}[2]{\langle}{\rangle}{#1,#2}
\DeclareMathOperator{\tr}{tr}
\DeclareMathOperator*{\argmin}{arg\,min}

\newcommand{\appref}[1]{Appendix~\ref{#1}}

\begin{document}

\runningtitle{A Frequentist Analysis of Convergence and Regret in Local Bayesian Optimization}

\twocolumn[

\aistatstitle{A Frequentist Analysis of Convergence and Regret \\ in Local Bayesian Optimization}

\aistatsauthor{Alexander von Rohr \And Claire Vernade \And  Christian Fiedler}

\aistatsaddress{ University of Technology \\ Nuremberg \And  University of Technology \\ Nuremberg \And Technical University of Munich \\ Munich Center for Machine Learning} ]

\begin{abstract}
Local Bayesian optimization aims to improve an existing design with few noisy function evaluations.
Gradient-information Bayesian optimization (GIBO) uses Bayesian experimental design to estimate the gradient at each of its iterates.
Larger batches can improve gradient accuracy but leave fewer descent steps within a fixed budget.
We develop a frequentist analysis of this tradeoff for a fixed objective in a reproducing kernel Hilbert space under conditionally sub-Gaussian observation noise.
We establish time-uniform confidence bounds for Gaussian process gradient estimates and derive sharper kernel-specific bounds on posterior gradient uncertainty.
These yield high-probability guarantees for convergence to stationarity.
Under local gradient dominance, we derive bounds on last-iterate local simple regret and introduce cumulative recommendation regret.
After $T$ function evaluations, both last-iterate and average recommendation regret are $\widetilde{\mathcal O}(T^{-1/2})$ for sufficiently smooth Matérn kernels.
For the squared-exponential kernel in fixed dimension, both are $\widetilde{\mathcal O}(T^{-1})$.
\end{abstract}

\section{INTRODUCTION}
\label{sec:introduction}
Bayesian optimization (BO) is a standard approach to optimizing expensive black-box functions from noisy evaluations.
Its classical formulation seeks a global optimum \citep{srinivas2010gaussian,vakili2021optimal}.
In many applications, however, a good initial solution is already available.
When tuning a robot controller, for example, the goal may be to improve an existing configuration with a limited number of experiments \citep{mueller2021local,he2025simulation}.
Gradient descent is a natural choice for such local optimization problems, but derivatives are typically unavailable.

Gradient-information Bayesian optimization (GIBO) addresses this problem by combining Bayesian experimental design with gradient descent \citep{mueller2021local}.
GIBO selects each batch of query points to reduce uncertainty about the gradient at the current iterate.
It then uses the posterior gradient mean to take a descent step.
This approach has motivated several extensions and related formulations \citep[e.g.][]{nguyen2022local,fan2024minimizing,he2025simulation}.

Motivated by the empirical performance of GIBO and related methods, we ask what convergence and regret rates we can guarantee for GIBO in terms of the number of noisy function evaluations.
These rates depend on the choice of batch sizes.
Larger batches can yield more accurate gradient estimates but leave room for fewer descent steps.
To quantify this tradeoff, we study how gradient accuracy improves with batch size and how gradient errors affect convergence.

For noisy observations, prior work establishes convergence to stationarity for GIBO and related methods under a Gaussian process model for the objective \citep{wu2023behavior,fan2024minimizing}.
We study GIBO in the frequentist setting common in kernelized bandit theory \citep{chowdhury2017kernelized,whitehouse2023sublinear}.
The objective is a fixed function in a reproducing kernel Hilbert space (RKHS), and the observation noise is conditionally sub-Gaussian.

Our contributions are threefold.
\begin{compactitem}
    \item Building on the RKHS confidence sets of \citet{whitehouse2023sublinear}, we derive gradient confidence bounds valid uniformly over time and space under adaptive sampling.
    These bounds might also be of independent interest.

    \item We derive sharper bounds on the gradient error function introduced by \citet{wu2023behavior}, obtaining explicit batch-size dependence for Mat\'ern and squared-exponential kernels.
    We use these bounds to show how batch size affects GIBO's rate of convergence to stationarity.

    \item Under local gradient dominance, we bound last-iterate local simple regret and cumulative recommendation regret.
    For the squared-exponential kernel in fixed dimension, we give a batch schedule that yields $\widetilde{\mathcal O}(T^{-1})$ last-iterate regret and polylogarithmic cumulative recommendation regret after $T$ function evaluations.
\end{compactitem}

\section{RELATED WORK}
\label{sec:related_work}
\noindent\textbf{Gradient-directed local Bayesian optimization.}
GIBO selects function evaluations to learn a local gradient and uses its posterior mean to update the incumbent \citep{mueller2021local}.
The closest analysis to ours is by \citet{wu2023behavior}, who establish evaluation-budget stationarity guarantees for fixed RKHS objectives with noiseless observations and for GP sample paths with Gaussian noise.
MinUCB instead minimizes a confidence bound and proves stationarity under a GP sample-path model \citep{fan2024minimizing}.
We analyze the GIBO gradient update for a fixed RKHS objective under conditionally sub-Gaussian noise, and derive stationarity and recommendation-regret guarantees in terms of the evaluation budget.
An expanded survey of GIBO variants and related local methods is in \appref{app:extended-related-work}.

\noindent\textbf{Gradient estimation from function values.}
Derivative-reproducing properties of RKHSs and generalized kernel interpolation provide the functional-analytic basis for recovering derivatives with kernels \citep{zhou2008derivative,wendland2005scattered}.
A substantial GP literature instead assumes that gradients are directly available \citep{solak2002derivative,wu2017bayesian}, while plug-in kernel ridge regression has been used to estimate derivatives under fixed or random designs \citep{liu2023estimation}.
\citet{mutny2022experimental} study experimental design and confidence sets for linear functionals in RKHSs, including gradients, and analyze finite-difference designs.
For GIBO, \citet{wu2023behavior}
bound the posterior gradient uncertainty using local finite designs.
Beyond optimization, active function sampling has also been studied for GP-based sensitivity estimation \citep{belakaria2024active}.
Building on the time-uniform RKHS confidence sets of \citet{whitehouse2023sublinear}, we derive time-uniform confidence bounds for GP gradient estimates at adaptively chosen locations.
The resulting error-function analysis exposes the smoothness-dependent rates of Mat\'ern and squared-exponential kernels and improves the batch-size exponent of the standard two-point construction for sufficiently smooth kernels.

\noindent\textbf{Zeroth-order optimization.}
GIBO shares the basic approach of many zeroth-order methods: estimate gradients from function values and use them to guide descent \citep{liu2020primer}.
\citet{shu2023zerothorder} also use GP-based gradient estimates, but their convergence-to-stationarity guarantee requires a uniform contraction of posterior gradient uncertainty.
We derive kernel-specific gradient-error bounds that give convergence guarantees explicitly in terms of the number of noisy function evaluations.
\citet{akhavan2024gradient} provide smoothness-dependent convergence and value-gap guarantees from noisy function evaluations.
Their analysis characterizes functions through derivative regularity, while ours retains the chosen RKHS through bounds on information gain and the gradient error function.
This allows different kernels to be treated within the same optimization analysis, with high-probability guarantees throughout the run.
\appref{app:zeroth-order-comparison} compares the assumptions and rates.

\noindent\textbf{Regret in Bayesian optimization.}
Classical GP-bandit theory treats every queried point as an action and studies cumulative regret relative to a global optimum \citep{srinivas2010gaussian,whitehouse2023sublinear}.
Pure-exploration BO instead assesses a recommendation after the sampling budget has been spent, leading to global simple-regret guarantees \citep{vakili2021optimal}.
For GIBO, we assess the optimization iterates rather than each individual query point, since most of them are used for gradient estimation.
We bound last-iterate local simple regret and introduce \emph{cumulative recommendation regret}, which sums the current recommendation’s gap once per evaluation.

\section{GRADIENT INFORMATION BAYESIAN OPTIMIZATION}
\label{sec:gibo}
We start by specifying the frequentist problem setting, describe GIBO and its evaluation budget, and introduce the performance criteria used in our analysis.

\subsection{Problem Setting}
\label{sec:problem_setting}

Let $\domain\subseteq\RR^d$ be nonempty and compact and let $\fstar:\domain\to\RR$ be a fixed, unknown objective.
We consider the optimization problem
\begin{equation}
    \min_{x\in\domain}\fstar(x).
    \label{eq:optimization_problem}
\end{equation}
Starting from an initial point $x^{(0)}\in\domain$, we study local optimization methods in the bandit setting that can only use noisy, zeroth-order function evaluations.
We measure performance in number of evaluations.

Let $(\mathcal F_t)_{t\geq0}$ be a filtration, where $\mathcal F_{t-1}$ represents the information available before the $t$-th evaluation.
At evaluation $t$, the algorithm selects an $\mathcal F_{t-1}$-measurable query $x_t\in\domain$ and observes the $\mathcal F_t$-measurable noisy value $y_t=\fstar(x_t)+\eta_t$.
We also refer to $x_t$ as the \emph{query point} and to $y_t$ as the corresponding \emph{observation}.

\begin{assumption}[Sequential observations]
\label{ass:sequential-observations}
The noise is conditionally $R$-sub-Gaussian: for every $t\geq1$ and $s\in\RR$,
\begin{equation}
    \EE[e^{s\eta_t}\mid\mathcal F_{t-1}]
    \leq e^{s^2R^2/2}.
    \label{eq:subgaussian_noise}
\end{equation}
\end{assumption}

This condition gives zero-mean noise conditional on the past and supports concentration bounds under adaptive sampling.
To control the estimation error, we assume that the objective belongs to a bounded subset of an RKHS.
We write $\partial_{r,i}$ for differentiation with respect to coordinate $i$ of the $r$-th argument.

\begin{assumption}
\label{ass:rkhs-model}
The function $\fstar$ belongs to the separable RKHS $\rkhs$ of a stationary positive-definite kernel $k$, with $\norm{\fstar}_{\rkhs}\leq B$.
The mixed derivatives $\partial_{1,i}\partial_{2,j} k(x,x')$ exist and are continuous for all $i,j\in\{1,\ldots,d\}$.
\end{assumption}
The RKHS norm bound and conditional noise assumption are standard in frequentist kernel bandits \citep[Section~2]{chowdhury2017kernelized}.
Kernel differentiability supports gradient estimation.

For the descent analysis, we additionally assume a Lipschitz gradient, as in smooth nonconvex optimization \citep[Section~1]{ghadimi2013stochastic}.

\begin{assumption}
\label{ass:optimization-regularity}
The objective $\fstar$ admits a continuously differentiable extension to an open neighborhood of $\domain$.
We use the same notation for this extension, and gradients on $\domain$ refer to its gradient.
There is a known constant $L>0$ such that, for all $x,x'\in\domain$,
\begin{equation}
    \norm{\nabla\fstar(x)-\nabla\fstar(x')}
    \leq L\norm{x-x'}.
    \label{eq:smoothness}
\end{equation}
\end{assumption}

To estimate $\fstar$ from noisy observations, GIBO uses a GP surrogate $F\sim\GP(0,k)$.
The surrogate posterior is computed using a Gaussian likelihood with nominal noise variance $\lambda>0$.
The parameter $\lambda$ regularizes the estimator and need not equal $R^2$.

Given $\dataset_t=\{(x_i,y_i)\}_{i=1}^t$, set $K_t=(k(x_i,x_j))_{i,j=1}^t$ and $K_t^\lambda=K_t+\lambda I_t$.
With $k_t(x)=(k(x_i,x))_{i=1}^t$ and $y_{1:t}=(y_1,\ldots,y_t)^\top$, the GP posterior mean is
\begin{equation}
    \widehat f_t(x)=k_t(x)^\top(K_t^\lambda)^{-1}y_{1:t}.
    \label{eq:posterior_mean}
\end{equation}
In our frequentist analysis, $\widehat f_t$ is the kernel ridge estimator of the fixed objective $\fstar$.

\subsection{The GIBO Algorithm}
\label{sec:gibo_algorithm}
\label{sec:gp_gradient_estimation}

\begin{figure}[t]
    \centering
    \includegraphics[width=\columnwidth]{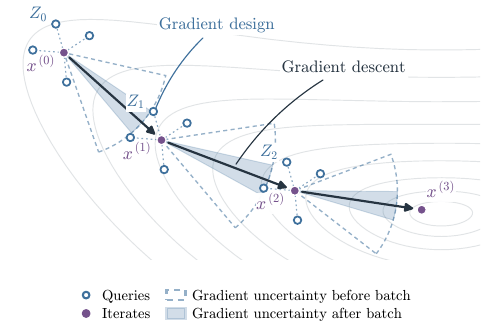}
    \caption{GIBO alternates gradient design and gradient descent.
    Cones show GP gradient uncertainty before and after each query batch (schematic).}
    \label{fig:gibo-trajectory}
\end{figure}

At iterate $x^{(k)}$, GIBO selects a batch $Z_k$ of $\batchsize_k$ query points to reduce uncertainty about $\nabla\fstar(x^{(k)})$.
It evaluates the objective and collects noisy observations of $\fstar$ at these points, updates the GP using all observations collected so far, and takes a step along the negative estimated gradient, as illustrated in \Cref{fig:gibo-trajectory}.
Each batch costs $\batchsize_k$ function evaluations: larger batches can improve gradient accuracy but leave fewer evaluations for subsequent optimization steps.

The differentiability of $k$ implies that the gradient of the surrogate $F$ is a vector-valued GP \citep{solak2002derivative} whose gradient posterior is
\begin{equation}
    \nabla F(x)\mid\dataset_t
    \sim\Normal(\nabla\widehat f_t(x),\Sigma_t(x)).
    \label{eq:gradient_posterior}
\end{equation}
Its mean provides the gradient estimate and its covariance describes the posterior uncertainty.
To compute these quantities, define the $d\times t$ cross-covariance matrix and the gradient covariance kernel by
\begin{align*}
    \nabla k_t(x)
    &:=\bigl[\nabla_x k(x_j,x)\bigr]_{j=1}^t,\\
    (\nabla k\nabla^\top)(x,x')
    &:=(\partial_{1,i}\partial_{2,j}k(x,x'))_{1\leq i,j\leq d}.
\end{align*}
The posterior mean and covariance are
\begin{align}
    &\nabla\widehat f_t(x)
    =\nabla k_t(x)(K_t^\lambda)^{-1}y_{1:t},
    \label{eq:posterior_gradient_mean}\\
&\Sigma_t(x)
    =(\nabla k\nabla^\top\!)(x,x)
    \!-\!\nabla k_t(x)(K_t^\lambda)^{-1}
      [\nabla k_t(x)]^\top\!\!.
    \label{eq:posterior_gradient_covariance}
\end{align}
We define the \emph{posterior gradient width} as
\begin{equation}
    \gradwidth_t(x):=\sqrt{\tr\Sigma_t(x)}.
    \label{eq:gradient_width}
\end{equation}
In \Cref{sec:gradient-estimation}, we relate this width to the error in estimating $\nabla\fstar(x)$.

Given $\dataset_t$ and a proposed batch (design) $Z=(z_1,\ldots,z_{\batchsize})\in\domain^{\batchsize}$, let $\gradwidth_{t+\batchsize}(x;Z)$ denote the posterior gradient width at $x$ after appending the query points in $Z$.
The gradient-information acquisition function is
\begin{equation}
    \alpha_{\mathrm{GI}}(x;Z\mid\dataset_t)
    :=\gradwidth_{t+\batchsize}(x;Z).
    \label{eq:gi_acquisition}
\end{equation}
For a fixed kernel and regularization parameter, the posterior covariance depends only on the existing and proposed query points, so $\alpha_{\mathrm{GI}}$ can be computed and optimized without additional evaluations of $\fstar$.
Its square is the trace of the resulting posterior gradient covariance, so \eqref{eq:gi_acquisition} has the same minimizers as the GI-trace acquisition of \citet{mueller2021local}.

For batch sizes $\batchsize_k\geq1$, let $T_k:=\sum_{\ell=0}^k\batchsize_\ell$ count the evaluations through batch $k$, with $T_{-1}:=0$.
Using $\dataset_{T_{k-1}}$, GIBO selects the query batch
\begin{equation}
    Z_k\in\argmin_{Z\in\domain^{\batchsize_k}}
    \alpha_{\mathrm{GI}}
    \bigl(x^{(k)};Z\mid\dataset_{T_{k-1}}\bigr).
    \label{eq:gibo_batch_selection}
\end{equation}
With the updated dataset $\dataset_{T_k}$, GIBO takes the step
\begin{equation}
    x^{(k+1)}
    :=x^{(k)}-\zeta_k\nabla\widehat f_{T_k}(x^{(k)}),
    \label{eq:gibo_update}
\end{equation}
where $\zeta_k$ is the step size.
We give a sufficient condition on the objective that ensures the iterates remain in $\domain$ with high probability.
We also call the current iterate $x^{(k)}$ the incumbent and use it as the algorithm’s recommendation.
See \Cref{alg:gibo} for the full procedure.

\begin{algorithm}[t]
\caption{Batched GIBO}
\label{alg:gibo}
\begin{algorithmic}[1]
\Require $x^{(0)}\in\domain$, step sizes $(\zeta_k)_{k\geq0}$,
    batch sizes $(\batchsize_k)_{k\geq0}$
\State $T_{-1}\gets0$, $\dataset_0\gets\varnothing$
\For{$k=0,1,2,\ldots$}
    \State Select a batch $Z_k$ of $\batchsize_k$ points by \eqref{eq:gibo_batch_selection}.
    \State Collect noisy observations of $\fstar$ at $Z_k$.
    \State Update $T_k\gets T_{k-1}+\batchsize_k$ and the dataset $\dataset_{T_k}$.
    \State Estimate the gradient using \eqref{eq:posterior_gradient_mean}.
    \State $x^{(k+1)}\gets
        x^{(k)}-\zeta_k\nabla\widehat f_{T_k}(x^{(k)})$
\EndFor
\end{algorithmic}
\end{algorithm}

\subsection{Performance Criteria}
\label{sec:performance-criteria}

We measure GIBO's stationarity and recommendation quality in terms of the number of function evaluations.

\paragraph{Convergence to stationarity.}
Our best-iterate stationarity criterion is the smallest squared gradient norm among the iterates used in updates $0,\ldots,K$, as
\begin{equation}
    \min_{0\leq k\leq K}\norm{\nabla\fstar(x^{(k)})}^2.
    \label{eq:stationarity_criterion}
\end{equation}
Gradient-based stationarity measures also appear as notions of local regret in online nonconvex optimization \citep{hazan2017efficient}.

\paragraph{Last-iterate local simple regret.}
We measure recommendation quality relative to $f^\diamond$, the minimum of $\fstar$ over a \emph{local} reference set we will define later.
After $K$ updates, the last-iterate local simple regret is
\begin{equation}
    r_K^{\mathrm{loc}}
    :=\fstar(x^{(K)})-f^\diamond.
    \label{eq:last_iterate_local_simple_regret}
\end{equation}
After $T_K$ evaluations, the recommendation is $x^{(K+1)}$, with regret $r_{K+1}^{\mathrm{loc}}$.

\paragraph{Cumulative recommendation regret.}
To measure how quickly GIBO provides useful recommendations throughout sampling, we introduce \emph{cumulative recommendation regret}.
During batch $k$, the recommendation remains $x^{(k)}$ while $\batchsize_k$ function evaluations inform the next update.
Summing the current recommendation's gap once per evaluation gives
\begin{equation}
    R_{T_K}^{\mathrm{rec}}
    :=\sum_{k=0}^{K}\batchsize_k\bigl(\fstar(x^{(k)})-f^\diamond\bigr).
    \label{eq:cumulative_recommendation_regret}
\end{equation}
This criterion rewards early improvement of recommendations, while auxiliary queries serve to estimate their gradients.
Classical cumulative query regret instead sums gaps at all queried points relative to a global optimizer \citep{srinivas2010gaussian}.

We next connect batch size to gradient accuracy, which determines progress under these criteria.

\section{GAUSSIAN PROCESS GRADIENT ESTIMATION}
\label{sec:gradient-estimation}
To allocate evaluations along the optimization trajectory, we first need to quantify the gradient accuracy attainable from each batch.
We relate posterior gradient width to estimation error, then bound this width for Mat\'ern and squared-exponential kernels.

\subsection{Time-Uniform Gradient Confidence Bounds}
\label{sec:gradient-confidence}

Since GIBO chooses its queries and iterates using previous observations, we need a gradient-error bound that remains valid throughout this adaptive trajectory.
For the realized query points $x_{1:t}$, let $\mathcal I_t(\lambda):=\frac12\log\det(I_t+\lambda^{-1}K_t)$ denote the information gain.
For $\delta\in(0,1)$, define the confidence factor
\begin{equation}
    \beta_t(\delta)
    :=B+\frac{R}{\sqrt\lambda}
    \sqrt{2\left(\log\frac1\delta+\mathcal I_t(\lambda)\right)}.
    \label{eq:gradient_confidence_factor}
\end{equation}

\begin{restatable}{theorem}{gradientConfidence}
\label{thm:gradient-confidence}
Suppose that \cref{ass:rkhs-model,ass:sequential-observations} hold, and let $\lambda>0$.
For every $\delta\in(0,1)$, with probability at least $1-\delta$,
\begin{equation}
    \norm{\nabla\widehat f_t(x)-\nabla\fstar(x)}
    \leq\beta_t(\delta)\gradwidth_t(x)
    \label{eq:gradient_confidence_bound}
\end{equation}
simultaneously for all $t\geq1$ and $x\in\operatorname{int}(\domain)$.
If $R=0$, the bound holds deterministically with $\beta_t=B$.
\end{restatable}

We write $\confEvent_\delta$ for this event, which applies at every GIBO iterate and after every batch.
The proof uses time-uniform self-normalized concentration in $\rkhs$ to control all derivative representers on one event, without an additional union bound (\appref{app:gradient-confidence}).

The confidence bound in \cref{thm:gradient-confidence} depends on the information gain of the realized query points.
To derive explicit rates in terms of the number of function evaluations, we upper bound $\mathcal I_t(\lambda)$ by the maximum information gain $\gamma_t(\lambda)$ over $t$ query points \citep{srinivas2010gaussian}.
This yields the deterministic bound
\begin{equation}
    \beta_t(\delta)^2
    \leq 2B^2+\frac{4R^2}{\lambda}
    \left(\gamma_t(\lambda)+\log\frac1\delta\right)
    =:\overline\beta_t(\delta)^2.
    \label{eq:confidence_information_gain_bound}
\end{equation}
For fixed $d$, kernel and domain parameters, and $\lambda$, we have $\gamma_t(\lambda)=\mathcal O((\log t)^{d+1})$ for the squared-exponential kernel and $\gamma_t(\lambda)=\widetilde{\mathcal O}(t^{q_\nu})$ for Mat\'ern-$\nu$, where $q_\nu:=d/(2\nu+d)$ \citep[Remark~2]{vakili2021information}.
Here $\widetilde{\mathcal O}$ suppresses polylogarithmic factors.
The definition of maximum information gain and the confidence-bound derivation are given in \appref{app:gradient-confidence}.

\subsection{The Gradient Error Function}
\label{sec:gradient-error-function}

To bound the gradient width attainable with $\batchsize$ new evaluations, we consider designs without prior observations.
We use a stationary kernel on $\RR^d$ and its restriction to $\domain$ for regression.
Translating the design and target together preserves the posterior gradient covariance, so we take the target to be the origin.
Let $\Sigma_\lambda(x;Z)$ denote the posterior gradient covariance at $x$ based solely on $Z\in(\RR^d)^{\batchsize}$.
For $\mathcal U\subseteq\RR^d$, define
\begin{equation}
    E_{d,\lambda}(\batchsize;\mathcal U)
    :=\inf_{Z\in\mathcal U^{\batchsize}}
    \tr\Sigma_\lambda(0;Z).
    \label{eq:gradient_error_function}
\end{equation}
This is the infimum of the squared gradient width over batches in $\mathcal U$.
The unconstrained quantity $E_{d,\lambda}(\batchsize):=E_{d,\lambda}(\batchsize;\RR^d)$ was introduced and related to GIBO's posterior gradient variance by \citet[Definition~2 and Lemma~8]{wu2023behavior}.

At iterate $x$, the translated reference designs are feasible if $x+\mathcal U:=\{x+u:u\in\mathcal U\}\subseteq\domain$.
GIBO minimizes the gradient width over all feasible batches, and conditioning on earlier observations can only reduce this width.
Thus $E_{d,\lambda}(\batchsize;\mathcal U)$ bounds GIBO's squared gradient width at $x$ (\cref{prop:acquisition-error-function} in \appref{app:finite-design-comparisons}).

Suppose that \cref{ass:rkhs-model,ass:sequential-observations} hold and $x^{(k)}\in\operatorname{int}(\domain)$.
For any $\mathcal U_k$ with $x^{(k)}+\mathcal U_k\subseteq\domain$, \cref{thm:gradient-confidence} then gives, on $\confEvent_\delta$,
\begin{equation}
    \norm{\nabla\widehat f_{T_k}(x^{(k)})
        -\nabla\fstar(x^{(k)})}^2
    \leq\overline\beta_{T_k}(\delta)^2
    E_{d,\lambda}(\batchsize_k;\mathcal U_k).
    \label{eq:gibo-gradient-error-function}
\end{equation}
The factor $\overline\beta_{T_k}(\delta)^2$ accounts for statistical confidence after all $T_k$ observations, while $E_{d,\lambda}(\batchsize_k;\mathcal U_k)$ bounds the uncertainty achievable with the current batch.

\subsection{Kernel-Specific Error Bounds}
\label{sec:kernel-error-bounds}

To bound the error function in \eqref{eq:gibo-gradient-error-function}, we construct reference designs using numerical differentiation.
A rule that accurately approximates a derivative from exact function values can still amplify observation noise if its weights are large.
For any linear rule with weights $w$, \cref{lem:gradient-error-variational} in \appref{app:finite-design-comparisons} bounds the posterior variance of the derivative by the squared worst-case approximation error over the RKHS unit ball plus a regularization term $\lambda\norm{w}_2^2$.

The kernels are restricted to $\domain$ and have unit variance and scalar lengthscale $\ell>0$ (see \appref{app:matern-central-differences} and \appref{app:high-order-se} for their formulas).
For $r>0$, let $\overline B_r:=\{u\in\RR^d:\norm{u}_2\leq r\}$.

\paragraph{Mat\'ern kernels.}
We use central differences along each coordinate axis, averaging $m$ observations on each side of the origin at distance $h>0$.
The $2m$ observations have weights $\pm1/(2mh)$, giving $\lambda\norm{w}_2^2=\lambda/(2mh^2)$.
Decreasing $h$ increases this term but reduces the squared approximation error, which is $\mathcal O(h^{\alpha_\nu})$ for $\nu>1$ with $\nu\notin\NN$.
Balancing these terms gives the error-function exponent $\rho_\nu$, where
\begin{equation}
    \alpha_\nu:=\min\{4,2\nu-2\},
    \qquad
    \rho_\nu:=\frac{\alpha_\nu}{\alpha_\nu+2}.
    \label{eq:matern_exponents}
\end{equation}

\begin{restatable}{proposition}{maternGradientError}
\label{prop:matern-gradient-error}
Let $k$ be the Mat\'ern-$\nu$ kernel with $\nu>1$, $\nu\notin\NN$, and lengthscale $\ell>0$.
There is a constant $C_\nu>0$, depending only on $\nu$, such that, for every $r,\lambda>0$ and every $\batchsize\geq b_{\min}$, where
\begin{equation*}
    b_{\min}:=\left\lceil
        4d\max\left\{1,\lambda(\ell/r)^{\alpha_\nu+2}\right\}
    \right\rceil,
\end{equation*}
we have
\begin{equation}
    E_{d,\lambda}(\batchsize;\overline B_r)
    \leq \frac{C_\nu}{\ell^2}
    d^{1+\rho_\nu}\lambda^{\rho_\nu}
    \batchsize^{-\rho_\nu}.
    \label{eq:matern_gradient_error_rate}
\end{equation}
\end{restatable}

In particular, $\rho_{3/2}=1/3$, $\rho_{5/2}=3/5$, and $\rho_{7/2}=2/3$.

\paragraph{Squared-exponential kernel.}
The central-difference bound saturates at $\alpha_\nu=4$.
To exploit the greater smoothness of the squared-exponential kernel, we interpolate at Chebyshev--Lobatto nodes along each axis and differentiate the interpolant at the origin.
As the batch size grows, we increase the polynomial degree in proportion to
\begin{equation}
    \chi_{\batchsize}
    :=1+
    \frac{\log(e+d\batchsize/\lambda)}
         {\log\log(e^e+d\batchsize/\lambda)}.
    \label{eq:se_log_factor}
\end{equation}

\begin{restatable}{proposition}{squaredExponentialGradientError}
\label{prop:se-gradient-error}
Let $k$ be the squared-exponential kernel with lengthscale $\ell>0$.
For every $r,\lambda>0$, there is a constant $C_{\ell,r}>0$ such that, whenever $\batchsize\geq C_{\ell,r}d\chi_{\batchsize}$,
\begin{equation}
    E_{d,\lambda}(\batchsize;\overline B_r)
    \leq C_{\ell,r}\frac{\lambda d^2}{\batchsize}
    \chi_{\batchsize}^4.
    \label{eq:se_gradient_error_rate}
\end{equation}
The constant $C_{\ell,r}$ is independent of $d$, $\lambda$, and $\batchsize$.
\end{restatable}

\begin{figure*}[ht]
    \centering \includegraphics[width=\textwidth]{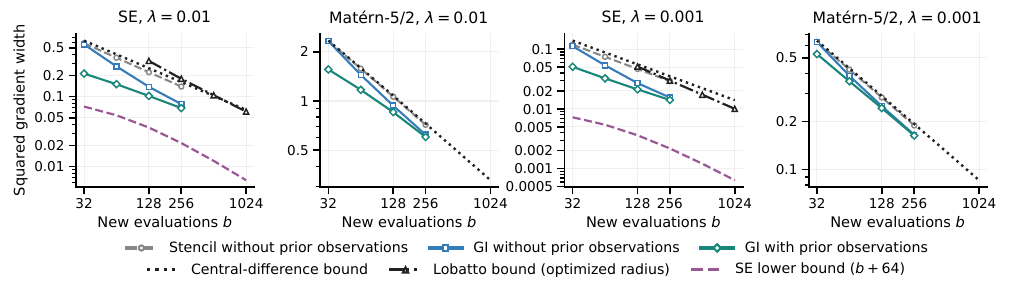} \caption{Squared posterior gradient widths and bounds for $d=16$ and $\batchsize$ new observations.
    GI with prior data includes 64 earlier observations centered $0.2\ell$ from the target.
    The lower bound (\cref{app:notes:lem:errorFunctionLowerBound-SE}) uses $\batchsize+64$ observations and applies to all SE curves.
    The Lobatto curve starts at $\batchsize=128$, the first plotted size with $\batchsize\geq6d=96$.
    Due to the cost of query optimization, we plot widths up to $\batchsize=256$ and bounds up to $\batchsize=1024$.}
    \label{fig:gradient-bounds}
\end{figure*}

At degree $p$, the squared approximation error decays as $\mathcal O(\exp(-cp\log p))$ for some $c>0$, while the regularization term grows only polynomially in $p$.
For the SE kernel, we also derive a lower bound on the gradient error function (\appref{app:high-order-se}, \cref{app:notes:lem:errorFunctionLowerBound-SE}).
It shows that for fixed problem parameters, the error function cannot decay faster than $1/\batchsize$.
Tightening our upper bound can therefore only improve constants and logarithmic factors in the batch-size dependence.
See Appendices~\ref{app:matern-central-differences} and~\ref{app:high-order-se} for the proofs.

For comparison, \citet[Lemmas~4 and~5]{wu2023behavior} obtain $\mathcal O(\sqrt\lambda\,d^{3/2}\batchsize^{-1/2})$ for the squared-exponential and Mat\'ern-$5/2$ kernels, after identifying their noise variance $\sigma^2$ with $\lambda$.
For fixed $d$ and $\lambda$, \cref{prop:matern-gradient-error} improves the batch-size exponent to $3/5$ for Mat\'ern-$5/2$, while \cref{prop:se-gradient-error} improves it to $1$ up to log factors.

\Cref{fig:gradient-bounds} compares our bounds with computed posterior gradient uncertainty for several query designs.
The central-difference bound closely matches the uncertainty of the stencil used to derive it, especially for Mat\'ern-$5/2$.
Optimizing the query locations using the GI acquisition reduces uncertainty further, showing that the stencil is not the optimal design.
For the SE kernel, optimizing the Lobatto radius within the unit ball gives a tighter bound than central differences only at larger budgets.
Prior observations near the iterate further reduce uncertainty, an improvement our current-batch bounds do not capture.

\section{CONVERGENCE WITH ESTIMATED GRADIENTS}
\label{sec:convergence}
We now bound the stationarity criterion \eqref{eq:stationarity_criterion} by propagating the GP gradient-estimation error through the GIBO update.
We first consider exact function observations and then observations corrupted by conditionally sub-Gaussian noise.
In both settings, GIBO estimates gradients from (noisy) function values.

Writing $e_k:=\nabla\widehat f_{T_k}(x^{(k)})-\nabla\fstar(x^{(k)})$ for the gradient-estimation error, $L$-smoothness and step size $1/L$ give
\begin{equation}
    \fstar(x^{(k+1)})
    \leq \fstar(x^{(k)})
    -\frac{1}{2L}\norm{\nabla\fstar(x^{(k)})}^2
    +\frac{1}{2L}\norm{e_k}^2,
    \label{eq:inexact-descent-step}
\end{equation}
whenever the update segment lies in $\domain$.
The estimation error can offset the decrease from an exact gradient step, and summing this inequality yields stationarity guarantees.
\appref{app:inexact-gradient-descent} proves a local version of \citet[Lemma~15]{wu2023behavior} for variable step sizes.

\subsection{Convergence with Exact Observations}
\label{sec:noiseless-convergence}

As a first benchmark, we recover the noiseless convergence rate of \citet[Corollary~1]{wu2023behavior}.
For optimization on $\domain=\RR^d$ with kernel interpolation ($\lambda=0$), $d+1$ suitably placed function evaluations per iteration suffice to make the gradient-estimation error arbitrarily small.
Choosing the batches to sufficient accuracy yields an $\mathcal O(d/T_K)$ bound on the smallest squared gradient norm after $T_K$ evaluations.
The full statement and proof are given in \cref{thm:noiseless-interpolation-convergence} in \appref{app:notes:sec:noiselessConvergence}.

\subsection{Convergence with Noisy Observations}
\label{sec:noisy-convergence}

To combine the gradient-error bound with the descent inequality, we need feasible designs around each iterate and smoothness along each update segment.
We obtain both properties by keeping the updates in a sublevel component separated from the domain boundary.

Fix $r>0$, $\delta\in(0,1)$, $\lambda>0$, and predetermined batch sizes $\batchsize_k\geq1$.
The deterministic squared gradient-error bound from \eqref{eq:gibo-gradient-error-function} is
\begin{equation}
    \xi_k
    :=\overline\beta_{T_k}(\delta)^2
      E_{d,\lambda}(\batchsize_k;\overline B_r).
    \label{eq:local_gradient_error_envelope}
\end{equation}
On $\confEvent_\delta$, we have $\norm{e_k}^2\leq\xi_k$ whenever $x^{(k)}+\overline B_r\subseteq\domain$.
If the update segment also lies in $\domain$, \eqref{eq:inexact-descent-step} bounds the increase in the objective by $\xi_k/(2L)$.
To bound this increase over the entire run, let
\begin{equation}
    \xi_{\max}:=\sup_k\xi_k,
    \label{eq:feasibility-error-bound}
\end{equation}
where the supremum is taken over $k=0,\ldots,K$ for a finite horizon $K\geq0$ and over all $k\geq0$ for an anytime schedule.
In the latter case, $K$ denotes the last update of an arbitrary finite prefix.
The level $c$ in the following assumption is fixed throughout the run.

\begin{assumption}
\label{ass:initial-sublevel-component}
Suppose that $\xi_{\max}<\infty$.
There is a level $c>\fstar(x^{(0)})$ such that the connected component $\mathcal C_c$ of $\{x\in\domain:\fstar(x)\leq c\}$ containing $x^{(0)}$ satisfies
\begin{equation}
    \mathcal C_c+\overline B_r\subseteq\domain.
    \label{eq:component-buffer}
\end{equation}
Moreover, $\norm{\nabla\fstar(x)}\geq\sqrt{\xi_{\max}}$ whenever $x\in\mathcal C_c$ satisfies both
\begin{equation}
    \begin{aligned}
        \fstar(x)&\geq c-\frac{\xi_{\max}}{2L},\\
        \operatorname{dist}(x,\partial\mathcal C_c)
        &\leq\frac{2\sqrt{\xi_{\max}}}{L}.
    \end{aligned}
    \label{eq:component-gradient-margin}
\end{equation}
\end{assumption}

\begin{figure}[t]
    \centering
    \includegraphics[width=\columnwidth]{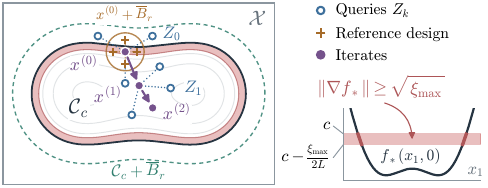}
    \caption{Geometry of \cref{ass:initial-sublevel-component}.
    The red band marks where the gradient bound applies.}
    \label{fig:initial-component}
\end{figure}

Assumption~\ref{ass:initial-sublevel-component} prevents iterates from leaving $\mathcal C_c$ on $\confEvent_\delta$ by requiring the gradient to dominate the estimation error near the enclosing level $c$ and the component boundary.
For an update starting in this region, the objective remains at most its starting value.
Together with \eqref{eq:component-buffer}, this keeps the updates in the interior of $\domain$.
We can thus study local optimization without boundary effects.
\Cref{fig:initial-component} illustrates $\mathcal C_c+\overline B_r$, the gradient condition, and the reference designs.

The gradient condition in \eqref{eq:component-gradient-margin} depends on the accuracy of the gradient estimates throughout the run.
In particular, it can fail if the initial batches are too small.
For any batch schedule with $\xi_k\to0$, we can make $\xi_{\max}$ arbitrarily small by starting sufficiently far along the schedule.
Thus, if \eqref{eq:component-buffer} holds and the component boundary contains no stationary points, a sufficiently large shift of the batch schedule ensures \cref{ass:initial-sublevel-component} (\appref{app:noisy-convergence-feasibility}).

The following lemma shows that the iterates and reference designs remain feasible on $\confEvent_\delta$.
To define the query process on all sample paths, the proof in \appref{app:noisy-convergence-feasibility} allows us to reject infeasible updates (\cref{rem:feasible-continuation}).

\begin{restatable}{lemma}{componentFeasibility}
\label{lem:component-feasibility}
Suppose that \cref{ass:rkhs-model,ass:optimization-regularity,ass:sequential-observations,ass:initial-sublevel-component} hold.
Run GIBO with step size $1/L$, regularization $\lambda>0$, and the prescribed batch sizes.
Then, on $\confEvent_\delta$,
\begin{equation}
    \begin{aligned}
        [x^{(k)},x^{(k+1)}]&\subseteq\mathcal C_c
        &&(0\leq k\leq K),\\
        x^{(k)}+\overline B_r&\subseteq\domain
        &&(0\leq k\leq K+1).
    \end{aligned}
    \label{eq:noisy_feasibility}
\end{equation}
\end{restatable}

\begin{restatable}{theorem}{noisyConvergence}
\label{thm:noisy-convergence}
Suppose that \cref{ass:rkhs-model,ass:optimization-regularity,ass:sequential-observations,ass:initial-sublevel-component} hold, and set $f_{\inf}:=\inf_{x\in\domain}\fstar(x)$.
Run GIBO with step size $1/L$, regularization parameter $\lambda>0$, and the prescribed batch sizes $\batchsize_k\geq1$.
Then, on $\confEvent_\delta$,
\begin{align}
    &\min_{0\leq k\leq K}\norm{\nabla\fstar(x^{(k)})}^2
    \notag\\
    &\quad\leq
    \frac{2L\bigl(\fstar(x^{(0)})-f_{\inf}\bigr)}{K+1}
    +\frac{1}{K+1}\sum_{k=0}^K\xi_k.
    \label{eq:noisy_convergence}
\end{align}
\end{restatable}

The first term in \eqref{eq:noisy_convergence} decreases with the number of updates, while the second averages the squared gradient-error bounds $\xi_k$ from \eqref{eq:local_gradient_error_envelope}.
Larger batches can improve gradient accuracy but leave fewer updates at a fixed budget.
The proof is given in \appref{app:noisy-convergence-feasibility}.

To recover the stationarity rate of exact gradient descent up to logarithmic factors, it suffices to choose the batch sizes such that $\xi_k=\widetilde{\mathcal O}((k+1)^{-1})$.
Indeed, the sum of these bounds grows at most polylogarithmically in $K$, so both terms in \eqref{eq:noisy_convergence} scale as $1/(K+1)$ up to logarithmic factors.
The following two corollaries give polynomial batch schedules that achieve this without advance knowledge of the evaluation budget (\appref{app:polynomial-batch-schedules}).

We state convergence and regret rates for fixed problem parameters, including the dimension $d$.
The implicit constants and logarithmic factors may also depend on $d$.

\begin{restatable}{corollary}{maternAnytimeConvergence}
\label{app:notes:cor:maternConvergenceRate}
Under the assumptions and GIBO setup of \cref{thm:noisy-convergence}, let $k$ be a Mat\'ern-$\nu$ kernel with $\nu>1$ and $\nu\notin\NN$.
Set $q_\nu:=d/(2\nu+d)$ and suppose that $q_\nu<\rho_\nu$, where $\rho_\nu$ is defined in \eqref{eq:matern_exponents}.
Use the batch schedule
\begin{equation}
    \batchsize_k=2d\left\lceil(k+1)^{a_\nu^\star}\right\rceil,
    \qquad
    a_\nu^\star:=\frac{1+q_\nu}{\rho_\nu-q_\nu}.
    \label{app:notes:eq:maternCriticalSchedule}
\end{equation}
Then, on $\confEvent_\delta$,
\begin{equation}
    \min_{0\le k\le K}\norm{\nabla\fstar(x^{(k)})}^2
    =\widetilde{\mathcal O}\!\left(
        d^{5/3}T_K^{-\frac35(\rho_\nu-q_\nu)}
      \right).
    \label{app:notes:eq:maternConvergenceRate}
\end{equation}
\end{restatable}

The condition $q_\nu<\rho_\nu$ arises from the two factors in the gradient-error bound \eqref{eq:local_gradient_error_envelope}.
Combining the information-gain and error-function bounds gives $\xi_k=\widetilde{\mathcal O}(T_k^{q_\nu}\batchsize_k^{-\rho_\nu})$.
Since $\batchsize_k\leq T_k$, this bound can vanish only if $q_\nu<\rho_\nu$.
For fixed smoothness, $q_\nu$ increases with dimension, whereas $\rho_\nu$ remains unchanged.
For the Mat\'ern-$5/2$ kernel, this limits our convergence guarantee to $d\leq7$.
Whether such a restriction is inherent to GIBO remains open.

The proof, sharper rates, and common half-integer cases are given in \appref{app:matern-anytime-convergence}.

\begin{restatable}{corollary}{seAnytimeConvergence}
\label{app:notes:cor:seConvergenceRate}
Under the assumptions and GIBO setup of \cref{thm:noisy-convergence}, let $k$ be the squared-exponential kernel.
Use the batch schedule
\begin{equation}
    \batchsize_k=2d(k+1).
    \label{app:notes:eq:seBatchSchedule}
\end{equation}
Then, on $\confEvent_\delta$,
\begin{align}
    \min_{0\le k\le K}\norm{\nabla\fstar(x^{(k)})}^2
    & =\widetilde{\mathcal O}\!\left(
        d^{3/2}\gamma_{T_K}(\lambda)T_K^{-1/2}
      \right)
      \notag\\
    & =\widetilde{\mathcal O}\!\left(d^{3/2}T_K^{-1/2}\right).
    \label{app:notes:eq:seConvergenceRate}
\end{align}
\end{restatable}

The proof and additional convergence bounds for this kernel are given in \appref{app:se-anytime-convergence}.
For the squared-exponential kernel, our anytime rate is $\widetilde{\mathcal O}(d^{3/2}T_K^{-1/2})$, compared with $\widetilde{\mathcal O}(d^{4/3}T_K^{-1/3})$ in \citet[Corollary~2]{wu2023behavior}.
Our result applies to a fixed RKHS objective under conditionally sub-Gaussian noise, while their result assumes a GP sample path with Gaussian noise.
See \appref{app:convergence-wu-comparison} for details.

\section{LOCAL REGRET}
\label{sec:local-regret}
The stationarity guarantees of \Cref{sec:convergence} bound the smallest squared gradient norm along the optimization trajectory.
However, a small gradient alone does not guarantee a small value gap.
Moreover, we are interested in the quality of the final iterate, regardless of when the smallest gradient norm was attained.
Under local gradient dominance, we derive bounds on the last-iterate local simple regret and cumulative recommendation regret introduced in \Cref{sec:performance-criteria}.

\subsection{Local Gradient Dominance}
\label{sec:local-gradient-dominance}

We consider the noisy setting of \cref{sec:noisy-convergence} with step size $1/L$.
We use the component $\mathcal C_c$ from \cref{ass:initial-sublevel-component} as the local reference set in \cref{sec:performance-criteria}.
The corresponding minimum and value gaps are
\begin{equation*}
    f^\diamond:=\min_{x\in\mathcal C_c}\fstar(x),
    \qquad
    \Delta_k:=\fstar(x^{(k)})-f^\diamond.
\end{equation*}
The minimum is attained by compactness of $\mathcal C_c$ and continuity of $\fstar$.
Since $f^\diamond\leq\fstar(x^{(0)})<c$, a sufficiently small ball around each minimizer on $\mathcal C_c$ lies in the same component.
Thus $f^\diamond$ is a local minimum value.
It need not be global, as other components may contain points with smaller objective values.
We keep $\mathcal C_c$ fixed when varying the horizon or comparing batch schedules.

To bound regret, we additionally impose the Polyak--\L{}ojasiewicz gradient dominance condition on $\mathcal C_c$.
This condition is weaker than strong convexity and permits geometric convergence without requiring a convex objective \citep{karimi2016linear}.
\begin{assumption}[Local gradient dominance]
\label{ass:local-gradient-dominance}
There is a constant $\mu>0$ such that
\begin{equation}
    \frac12\norm{\nabla\fstar(x)}^2
    \geq\mu\bigl(\fstar(x)-f^\diamond\bigr)
    \qquad
    \text{for all }x\in\mathcal C_c.
    \label{eq:local_gradient_dominance}
\end{equation}
\end{assumption}

Under \eqref{eq:component-buffer}, $\fstar=c>f^\diamond$ on $\partial\mathcal C_c$, so \eqref{eq:local_gradient_dominance} excludes stationary points there.
Thus a sufficiently large shift in the batch schedule ensures \cref{ass:initial-sublevel-component} whenever $\xi_k\to0$ (\appref{app:noisy-convergence-feasibility}).

We may take $\mu\leq L$ and set
\begin{equation}
    \kappa:=1-\frac{\mu}{L}\in[0,1).
    \label{eq:local_gap_and_contraction}
\end{equation}

On $\confEvent_\delta$, all iterates lie in $\mathcal C_c$ by \cref{lem:component-feasibility}.
Combining \eqref{eq:local_gradient_dominance} with the descent and error bounds \eqref{eq:inexact-descent-step} and \eqref{eq:local_gradient_error_envelope} gives, for $k=0,\ldots,K$,
\begin{equation}
    0\leq\Delta_{k+1}\leq\kappa\Delta_k+\frac{\xi_k}{2L}.
    \label{eq:local_gap_recursion}
\end{equation}
The proof is given in \appref{app:local-gap-recursion}.

\subsection{Last-Iterate Local Simple Regret}
\label{sec:last-iterate-local-simple-regret}

After $K$ updates, the last-iterate local simple regret is $r_K^{\mathrm{loc}}=\Delta_K$.
Iterating \eqref{eq:local_gap_recursion} gives the following bound.

\begin{restatable}{theorem}{lastIterateLocalSimpleRegret}
\label{thm:last-iterate-local-simple-regret}
Fix $K\geq0$.
Suppose that \cref{ass:rkhs-model,ass:optimization-regularity,ass:sequential-observations,ass:initial-sublevel-component,ass:local-gradient-dominance} hold.
Then, on $\confEvent_\delta$,
\begin{equation}
    r_K^{\mathrm{loc}}
    \leq\kappa^K\Delta_0
    +\frac{1}{2L}
      \sum_{j=0}^{K-1}\kappa^{K-1-j}\xi_j.
    \label{eq:last_iterate_convolution}
\end{equation}
The sum is zero when $K=0$, and $\kappa^0=1$, including when $\kappa=0$.
\end{restatable}

\appref{app:last-iterate-regret} gives the proof and a localized bound.

\subsection{Batch Schedules and Last-Iterate Rates}
\label{sec:kernel-schedule-regret}

The stationarity bound \eqref{eq:noisy_convergence} weights all squared gradient errors equally.
In the last-iterate bound \eqref{eq:last_iterate_convolution}, each update reduces the contributions of the initial gap and earlier errors by a factor $\kappa$.
This motivates faster batch growth than in \Cref{sec:noisy-convergence}, even at the cost of fewer updates.
Polynomial schedules take the form
\begin{equation}
    \batchsize_k=2d\left\lceil(k+1)^a\right\rceil,
    \qquad a>0.
    \label{eq:polynomial_batch_schedule}
\end{equation}
Stretched-exponential schedules use
\begin{equation}
    \batchsize_k=2d\left\lceil\exp\!\left(\tau(k+1)^s\right)\right\rceil,
    \quad \tau>0,\quad 0<s<1.
    \label{eq:stretched_exponential_batch_schedule}
\end{equation}
Their batches grow faster than any fixed power of $k$, while their relative growth vanishes, $\batchsize_{k+1}/\batchsize_k\to1$.
Neither schedule requires knowledge of the evaluation budget or the gradient-dominance constant.
\appref{app:generic-last-iterate-schedules} gives general bounds, proofs and a geometric alternative.
Constants in $\widetilde{\mathcal O}$ may also depend on the schedule and $\mu$.

\begin{restatable}{corollary}{maternLastIterateRegret}
\label{cor:matern-last-iterate-regret}
Suppose that \cref{ass:rkhs-model,ass:optimization-regularity,ass:sequential-observations,ass:initial-sublevel-component,ass:local-gradient-dominance} hold.
Let $k$ be a Mat\'ern-$\nu$ kernel with $\nu>1$, $\nu\notin\NN$, and $q_\nu<\rho_\nu$.
On $\confEvent_\delta$, the following bounds hold.
Under \eqref{eq:polynomial_batch_schedule} with $a=(1+q_\nu)/(\rho_\nu-q_\nu)$,
\begin{align}
    r_{K+1}^{\mathrm{loc}}
    &=\widetilde{\mathcal O}\!\left(
        d^{5/3}\gamma_{T_K}(\lambda)
        T_K^{-\frac{3\rho_\nu+2q_\nu}{5}}
      \right)
    \notag\\
    &=\widetilde{\mathcal O}\!\left(
        d^{5/3}T_K^{-\frac35(\rho_\nu-q_\nu)}
      \right).
    \label{eq:matern_polynomial_last_iterate_rate}
\end{align}
Under \eqref{eq:stretched_exponential_batch_schedule},
\begin{equation}
    r_{K+1}^{\mathrm{loc}}
    =\widetilde{\mathcal O}\!\left(
        d^{5/3}\gamma_{T_K}(\lambda)T_K^{-\rho_\nu}
      \right)
    =\widetilde{\mathcal O}\!\left(
        d^{5/3}T_K^{-(\rho_\nu-q_\nu)}
      \right).
    \label{eq:matern_stretched_last_iterate_rate}
\end{equation}
\end{restatable}

\begin{restatable}{corollary}{seLastIterateRegret}
\label{cor:se-last-iterate-regret}
Suppose that \cref{ass:rkhs-model,ass:optimization-regularity,ass:sequential-observations,ass:initial-sublevel-component,ass:local-gradient-dominance} hold.
Let $k$ be the squared-exponential kernel.
On $\confEvent_\delta$, the following bounds hold.
Under \eqref{eq:polynomial_batch_schedule} with $a=1$,
\begin{equation}
    r_{K+1}^{\mathrm{loc}}
    =\widetilde{\mathcal O}\!\left(
        d^{3/2}\gamma_{T_K}(\lambda)T_K^{-1/2}
      \right)
    =\widetilde{\mathcal O}\!\left(d^{3/2}T_K^{-1/2}\right).
    \label{eq:se_polynomial_last_iterate_rate}
\end{equation}
Under \eqref{eq:stretched_exponential_batch_schedule},
\begin{equation}
    r_{K+1}^{\mathrm{loc}}
    =\widetilde{\mathcal O}\!\left(
        d^2\gamma_{T_K}(\lambda)T_K^{-1}
      \right)
    =\widetilde{\mathcal O}\!\left(d^2T_K^{-1}\right).
    \label{eq:se_stretched_last_iterate_rate}
\end{equation}
\end{restatable}

For sufficiently smooth Mat\'ern kernels, \eqref{eq:matern_stretched_last_iterate_rate} gives a last-iterate regret of $\widetilde{\mathcal O}(T_K^{-1/2})$.
This holds whenever $\rho_\nu-q_\nu\geq1/2$, for example, if $\nu>3$ and $\nu\geq5d/2$.
The proofs of both corollaries and explicit logarithmic factors for the SE kernel are given in \appref{app:kernel-last-iterate-rates}.

For both kernels, stretched-exponential schedules yield faster asymptotic regret rates.
At finite budgets, however, faster batch growth leaves fewer gradient updates.
When contraction is slow ($\kappa$ close to one), more updates can outweigh gains in gradient accuracy.
\Cref{fig:batch-schedule-bounds} in \appref{app:numerical-batch-schedules} illustrates this trade-off.

\subsection{Cumulative Recommendation Regret}
\label{sec:cumulative-recommendation-regret}

Two batch schedules may yield equally good final recommendations while one provides useful recommendations much earlier.
Cumulative recommendation regret \eqref{eq:cumulative_recommendation_regret} captures this difference.
On $\confEvent_\delta$, the stretched-exponential schedule \eqref{eq:stretched_exponential_batch_schedule} gives the following bounds.
For Mat\'ern, under the assumptions of \cref{cor:matern-last-iterate-regret},
\begin{equation*}
    R_{T_K}^{\mathrm{rec}}
    =\widetilde{\mathcal O}\!\left(
        d^{5/3}T_K^{1-\rho_\nu+q_\nu}
      \right).
\end{equation*}
For SE, under the assumptions of \cref{cor:se-last-iterate-regret},
\begin{equation}
    R_{T_K}^{\mathrm{rec}}
    =\mathcal O\!\left(
        d^2(\log T_K)^{d+5+1/s}
      \right).
    \label{eq:se_explicit_average_recommendation_regret}
\end{equation}
For both kernels, the bounds on average recommendation regret $R_{T_K}^{\mathrm{rec}}/T_K$ match the last-iterate rates in \Cref{cor:matern-last-iterate-regret,cor:se-last-iterate-regret} up to logarithmic factors.
See \appref{app:cumulative-recommendation-regret} for proofs and general schedules.

\section{DISCUSSION}
\label{sec:discussion}
Our analysis of GIBO quantifies how the statistical cost of estimating gradients affects local optimization.
Higher kernel regularity allows for more accurate gradient estimates and smaller information-gain bounds.
For the squared-exponential kernel, this yields nearly inverse-linear rates in the number of function evaluations for both last-iterate local simple regret and average recommendation regret.

These results illustrate the potential of studying regret criteria tailored to local BO.
For the same kernel, \citet[Theorem~2]{whitehouse2023sublinear} establish $\widetilde{\mathcal O}(\sqrt{T_K})$ cumulative regret for GP-UCB relative to a global optimum, accounting for all queried points.
Comparatively little attention has been given to the quality of recommendations throughout a local search.
By allowing queries to serve purely exploratory purposes and measuring recommendation quality relative to a local optimum, we obtain a polylogarithmic regret bound under local gradient dominance.

Although local BO is often motivated by the difficulty of global optimization in higher dimensions, our bounds do not establish a more favorable dimensional dependence.
Even for the squared-exponential kernel, the exponent of the logarithmic factor in our regret bounds grows linearly with dimension (see \eqref{eq:se_explicit_average_recommendation_regret}).
Our analysis uses the maximum information gain over the entire domain, even though GIBO only requires accurate gradients along its optimization trajectory.
The optimal batch-size dependence of the Mat\'ern gradient error function remains open.
How much of the dimensional dependence is inherent to gradient estimation and how much is due to our analysis remains unclear.

For noisy observations, we follow \citet{wu2023behavior} in letting batch sizes grow with the evaluation budget.
The resulting schedules establish achievable rates but can require substantially larger batches than those used in practice.
GIBO has been applied successfully with both fixed \citep{mueller2021local} and adaptive \citep{he2025simulation} batch sizes.
GIBO reuses past observations to estimate gradients at nearby iterates.
Our error function considers only the current batch.
Whether accounting for past data yields similar rates with slower-growing or fixed batches remains open.

\clearpage

\subsubsection*{Acknowledgements}
C.\ Vernade acknowledges funding from the Deutsche Forschungsgemeinschaft (DFG, German Research Foundation) through the Emmy Noether Programme – Project number~468806714; and under Germany’s Excellence Strategy – EXC~2064/1 – Project number~390727645.
C.\ Vernade, A.\ von Rohr, and C.\ Fiedler also gratefully acknowledge funding from the European Union.
C.\ Fiedler acknowledges funding from DFG Project FO 767/10-2 (eBer-24-32734) ”Implicit Bias in Adversarial Training”.
\begin{center}
    \raisebox{0pt}{\includegraphics[height=1.5cm]{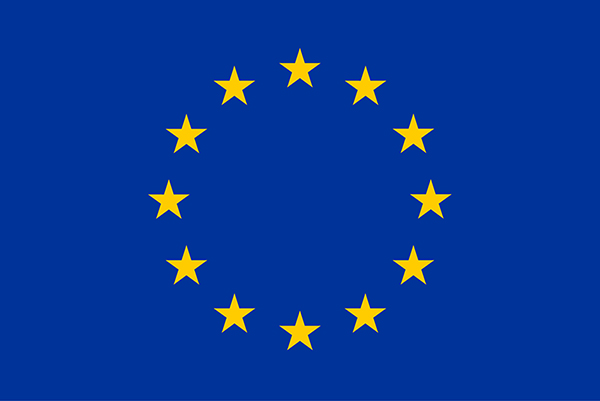}}\hspace{1em}\raisebox{0pt}{\includegraphics[height=1.5cm]{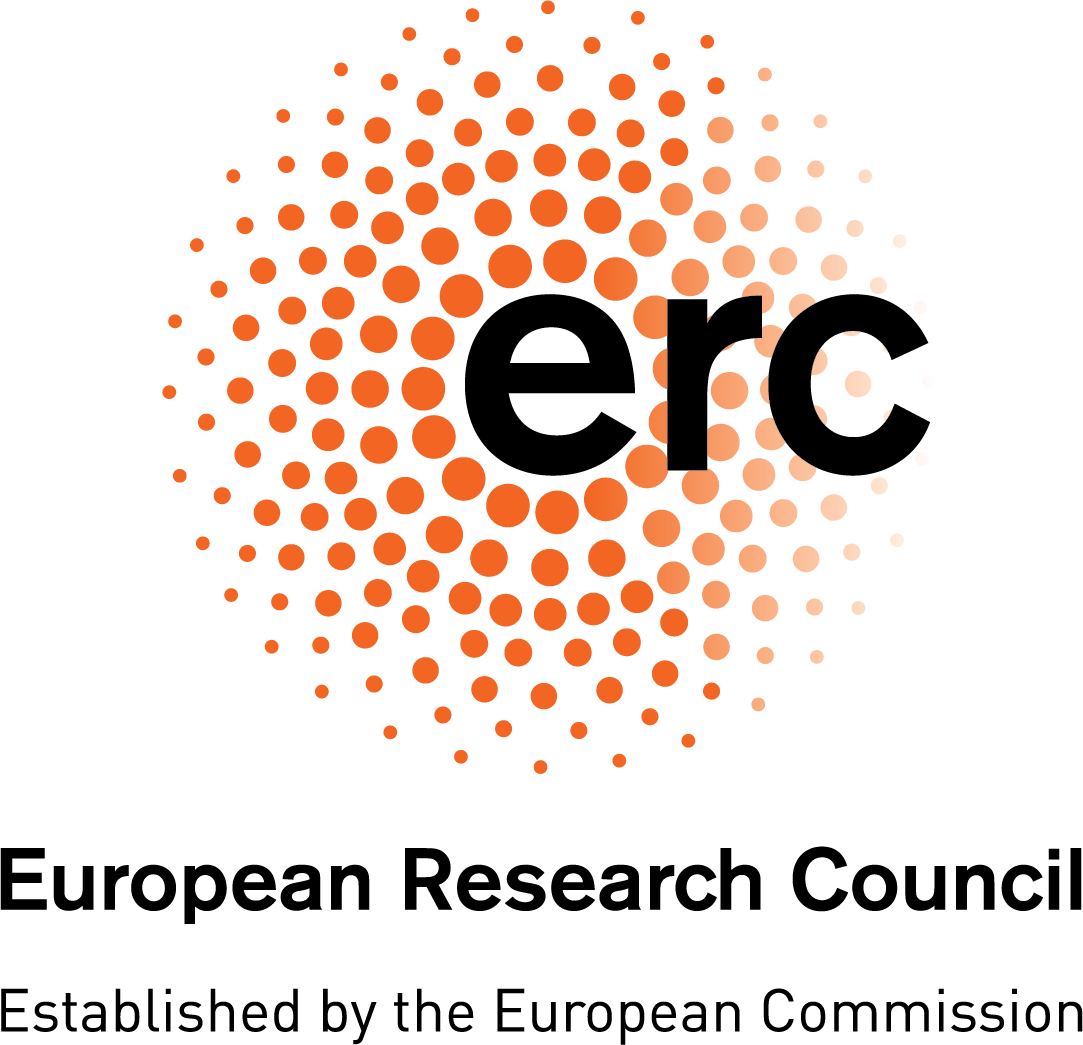}}\end{center}
Funded by the European Union. Views and opinions expressed are however those of the author(s) only and do not necessarily reflect those of the European Union or the European Research Council Executive Agency. Neither the European Union nor the granting authority can be held responsible for them. This project has received funding from the European Research Council (ERC) under the European Union’s Horizon Europe research and innovation programme (grant agreement No. 101198055, project acronym NEITALG and grant agreement No. 101165883, project acronym ConSequentIAL).

\subsection*{AI use statement}

The authors used generative AI tools to assist in formulating and refining mathematical claims and hypotheses, developing key proof arguments, writing proofs, and interpreting results.
These tools also assisted with designing the numerical illustrations, choosing their parameters, and implementing the computations and plotting code.
Additionally, these tools assisted with literature search, reference formatting, and drafting and editing the text.

Selected proofs were formalized with assistance from generative AI tools and checked by Lean.
The formalization covers gradient-error bounds underlying Section~4, the deterministic feasibility and descent arguments in Section~5, and the local gap recursion and resulting last-iterate bound in Section~6.

Independent of the formalization, the authors have checked all mathematical statements and text written by AI tools in detail.
The authors take responsibility for the final content of this work, including all AI-assisted text, mathematical claims, proofs, and code.

\bibliography{gibo}

\clearpage
\appendix
\thispagestyle{empty}

\onecolumn
\aistatstitle{A Frequentist Analysis of Convergence and Regret \\
in Local Bayesian Optimization: Supplementary Materials}

\renewcommand{\addcontentsline}[3]{\def\contentsfile{#1}\def\maintocfile{toc}\ifx\contentsfile\maintocfile
    \appendixaddcontentsline{apptoc}{#2}{#3}\else
    \appendixaddcontentsline{#1}{#2}{#3}\fi
}
\begingroup
\small
\setcounter{tocdepth}{2}
\makeatletter
\@starttoc{apptoc}
\makeatother
\endgroup
\clearpage

\section*{Organization of the Appendices}

The proofs of the results in \cref{sec:gradient-estimation,sec:convergence,sec:local-regret} are in \appref{app:gradient-estimation-proofs}, \appref{app:convergence-proofs}, and \appref{app:local-regret-proofs}, respectively.
They follow the same order as the main analysis: gradient estimation, convergence to stationarity, and local regret.
The guide below identifies the arguments needed to verify these results and distinguishes them from additional guarantees and comparisons.

\textbf{Gradient-estimation guarantees (\cref{sec:gradient-estimation}).}
Start with \appref{app:gradient-confidence} for the time-uniform confidence theorem and the deterministic information-gain bound.
\appref{app:finite-design-comparisons} supplies the common finite-design tools: the variational identity, monotonicity under additional data, replication and padding, and the acquisition-to-error-function comparison.
These tools connect the statistical confidence bound to the accuracy of an explicit reference design.
For the Mat\'ern bound, follow the central-difference construction in \appref{app:central-difference-construction} and its kernel-specific analysis in \appref{app:matern-central-differences}.
For the squared-exponential bound, \appref{app:high-order-se} develops the coordinate restriction and Chebyshev differentiation estimates, constructs a replicated design, and chooses its degree to prove \cref{prop:se-gradient-error}.
The simpler squared-exponential central-difference bound in \appref{app:se-central-differences} provides a comparison and the stencil bound used in \cref{fig:gradient-bounds}, but is not needed for the high-order bound.
The lower bound at the end of \appref{app:high-order-se} matches the high-order bound up to logarithmic factors for fixed parameters and supplies the lower-bound curve in that figure.

\textbf{Convergence to stationarity (\cref{sec:convergence}).}
\appref{app:inexact-gradient-descent} proves the descent inequality used throughout the optimization analysis.
\appref{app:notes:sec:noiselessConvergence} applies it to prove the noiseless benchmark and the finite-regularization variant.
\appref{app:noisy-convergence-feasibility} establishes feasibility in \cref{lem:component-feasibility} and combines the descent and gradient-error bounds to prove \cref{thm:noisy-convergence}.
For the main-paper kernel rates, continue with the polynomial-schedule calculation in \appref{app:polynomial-batch-schedules} and its Mat\'ern and squared-exponential specializations in \appref{app:matern-anytime-convergence} and \appref{app:se-anytime-convergence}.
Additional results include budget-dependent constant batch sizes in \appref{app:fixed-horizon-allocation} and \appref{app:fixed-horizon-kernel-rates}, and the detailed comparison with Wu et al.\ in \appref{app:convergence-wu-comparison}.

\textbf{Local regret (\cref{sec:local-regret}).}
\appref{app:local-gap-recursion} derives the gap recursion used to prove the last-iterate theorem in \appref{app:last-iterate-regret}.
The polynomial and stretched-exponential arguments in \appref{app:generic-last-iterate-schedules} yield the main-paper rates after the kernel substitutions in \appref{app:kernel-last-iterate-rates}.
\appref{app:cumulative-recommendation-regret} derives the cumulative rates by summing the batch-weighted last-iterate bounds over successive prefixes.
It also gives a general schedule-dependent theorem.
The cumulative stationarity and best-iterate results in \appref{app:cumulative-stationarity} and \appref{app:best-iterate-guarantees}, and the geometric-schedule results, are additional guarantees, not prerequisites for the main-paper regret results.

\textbf{Context and numerical illustrations.}
\appref{app:extended-related-work} expands the literature discussion, while \appref{app:discussion-limitations} examines finite-budget behavior, conservative steps in the analysis, and statistical and computational limitations.
Both can be read independently of the proofs.
\appref{app:additional-numerics} gives the parameters and computational details for \cref{fig:gradient-bounds} and an additional comparison of batch schedules through the regret recursion.
These illustrations concern posterior gradient widths and regret bounds, not end-to-end optimization experiments.
\clearpage

\section[Extended Related Work]{EXTENDED RELATED WORK}
\label{app:extended-related-work}

We review developments in local Bayesian optimization, including extensions to constrained problems and multiple information sources.

\subsection{Local Bayesian Optimization Methods}
\label{app:local-bo-variants}

\paragraph{Gradient-directed updates.}
GIBO, introduced by \citet{mueller2021local}, uses Bayesian experimental design to select function evaluations that reduce uncertainty about the gradient at the current iterate.
It then uses the posterior gradient mean for a descent step.
Since the introduction of GIBO, the idea of \emph{gradient-directed BO} has been extended into multiple related methods that combine gradient updates with Bayesian experimental design for gradients.

Instead of reducing gradient uncertainty directly, \citet{nguyen2022local} show that query selection and the search direction can directly target the posterior probability of descent.
\citet{fan2024minimizing} motivate a different update by viewing gradient descent as minimization of a quadratic upper bound of the objective.
Their MinUCB algorithm minimizes the GP upper confidence bound of the posterior instead.
This also eliminates the step size as a parameter.
Naturally, gradient-directed BO can incorporate more advanced gradient-based methods.
Examples include incorporating curvature information \citep{tang2026nestbo} and adding a line search \citep{delcaro2026twin}.

Another question in GIBO is how many evaluations we need before each update.
While we prescribe the batch schedule in advance, \citet{he2025simulation} introduce a confidence threshold for improvement after the update.
Their algorithm selects queries sequentially until this criterion is satisfied.
This makes the number of evaluations depend on the current belief about the gradient and the proposed step.

One drawback of gradient-directed BO is that the data collection is myopic, in the sense that we only collect evaluations informative for the next step.
\citet{stenger2026local} extend GIBO to multiple steps as a form of Bayesian algorithm execution \citep{neiswanger2021bayesian}.
Their method propagates the posterior over the objective through an iterative optimizer, obtaining a distribution over descent sequences.
It selects evaluations that provide information about these sequences and hence about the local solutions reachable from the initialization.
This allows the information target to include gradients at several locations along possible optimization trajectories.
There is a direct connection to gradient-information acquisitions.
For a single gradient-descent step, the entropy-search construction reduces to an entropy-based variant of GIBO \citep[Section~4 and Appendix~B.2]{stenger2026local}.

\paragraph{Other local Bayesian optimization methods.}

An approach to local BO different from GIBO is to directly restrict the search region.
TuRBO \citep{eriksson2019scalable} fits separate GP models for searches within adaptive trust regions.
Several regions can be maintained simultaneously, with evaluations allocated between them and unsuccessful searches restarted elsewhere.
These local searches can form part of a global optimization strategy, which raises the question of where to start the next local search.
\citet{namura2025regional} address this using regional expected improvement, which averages expected improvement over a candidate region.
\citet{papenmeier2022increasing} combine trust regions with dimensionality reduction, starting in a low-dimensional random subspace and increasing its dimension when progress stalls.

\subsection{Extensions of the Local Optimization Setting}
\label{app:local-bo-extensions}

Local BO has also been extended to problems with constraints and multiple information sources.
If evaluations outside the constraint simply fail (so called crash constraints) the model may use virtual evaluations to guide gradients away from the constraint boundary \citep{vonRohr2024local}.
If constraints can be evaluated they can guide local updates through Lagrangian or penalty-based methods \citep{he2026data,jing2026local}.
By building efficiently solvable sub-problems from the GP posterior BayeSQP combines GP derivative estimates with sequential quadratic programming \citep{brunzema2025bayesqp}.
Another practical consideration is that information about the objective may be available from sources with different costs and fidelities.
CAGES \citep{tang2024cages} makes the source part of the query choice, selecting evaluations by their expected reduction in gradient entropy per unit cost.
For robot policy tuning, \citet{he2025simulation} combine simulated and physical observations, modeling their relationship so that simulations can inform the gradient estimate and reduce the number of robot experiments.

\subsection{Zeroth-Order Optimization}
\label{app:zeroth-order-comparison}

Zeroth-order optimization studies how to optimize using function values when derivatives are unavailable.
Many methods estimate gradients through finite differences or randomized perturbations and then apply gradient-based updates \citep{liu2020primer}.
Their analysis must balance estimation bias, observation noise, and the progress made by each update.
GIBO faces the same tradeoff, but uses a GP to combine observations and selects queries to reduce posterior gradient uncertainty.
This connects our work both to GP-based derivative estimation and to smoothness-based analyses of noisy zeroth-order descent.

GP models offer a way to reuse observations from earlier iterates when estimating the current gradient.
\citet{shu2023zerothorder} exploit this through trajectory-informed gradient estimates and surrogate-based descent steps under a GP sample-path model with Gaussian observation noise.
Their convergence-to-stationarity guarantee requires posterior gradient uncertainty to contract by a fixed factor strictly below one with each observation, uniformly over the domain and time \citep[Theorems~2--3]{shu2023zerothorder}.
When this factor equals one, their bound retains a nonvanishing gradient-estimation error term.
Our analysis instead bounds the gradient accuracy attainable from finite query designs for a fixed RKHS objective, giving explicit evaluation-budget guarantees.

Smoothness-based analyses provide a benchmark for these guarantees.
For noisy zeroth-order optimization of $\beta$-H\"older smooth functions, \citet[Corollary~16]{akhavan2024gradient} obtain an expected last-iterate value gap of order $T^{-(\beta-1)/\beta}$ under global gradient dominance, for fixed dimension and problem parameters.
Their algorithms use two function evaluations per update, so the exponent is unchanged when expressed in terms of the evaluation budget.
Their H\"older-$5/2$ class is comparable in smoothness to a Mat\'ern-$5/2$ RKHS.
At $\beta=5/2$, their expected last-iterate rate is $\mathcal O(T^{-3/5})$, faster than our high-probability Mat\'ern-$5/2$ rate.
Comparable smoothness does not make the function classes identical: their H\"older condition controls derivative regularity directly, whereas our RKHS norm bound constrains membership in a kernel-dependent function space.
Their guarantee bounds the expected value gap under global gradient dominance.
Ours holds with high probability throughout the run under the initial sublevel component and local gradient dominance conditions in \cref{ass:initial-sublevel-component,ass:local-gradient-dominance}.
The parameter choices underlying their last-iterate guarantee depend on the optimization horizon and the gradient-dominance constant.
Our batch schedules in \Cref{sec:kernel-schedule-regret} require knowledge of neither.
Our analysis retains the structure of the chosen RKHS, yielding nearly inverse-linear rates for the squared-exponential kernel within the same analysis.
For other kernels, the same optimization argument applies once we have bounds on information gain and the gradient error function.
The optimal batch-size dependence of the Mat\'ern gradient error function remains open.

\section{Extended Discussion and Limitations}
\label{app:discussion-limitations}

\subsection{Asymptotic rates vs. finite budgets}

Our analysis connects two questions that arise whenever function evaluations are used to estimate a gradient: how much accuracy additional evaluations provide, and how that accuracy affects subsequent optimization progress.
Under local gradient dominance, the influence of an early estimation error decreases through later updates, which motivates spending more evaluations on gradients later in the trajectory.
The resulting schedules establish achievable rates, but choosing an allocation for a particular budget also requires considering the number of updates it permits.
The recursion illustrations (see \appref{app:numerical-batch-schedules}) show how this choice depends on contraction and on whether performance is measured by the final recommendation or by recommendations made throughout the run.

Stretched-exponential schedules attain the evaluation-budget exponents of the geometric benchmark without requiring knowledge of the contraction factor, but the prescribed batches may be too large for practical GIBO.
The analysis requires each new batch to provide sufficient gradient accuracy on its own.
As the iterates converge, nearby earlier observations may reduce the need for new evaluations, an effect not captured by these error-function bounds.
Polynomial schedules offer a simpler alternative whose weaker asymptotic guarantee can nevertheless give a smaller bound at practical budgets.
An adaptive rule could instead use the current gradient uncertainty and estimated progress to decide when to take an update.
Proving guarantees for such a rule would require controlling the resulting data-dependent allocation.

Our analysis measures the cost of optimization in function evaluations.
In practice, computing GP predictions and optimizing the gradient-information acquisition also incur computational costs, which increase with growing batch sizes and the number of retained observations.

\subsection{Where the bounds are loose}

Two worst-case reductions make the analysis conservative when compared to the actual GIBO performance.
Maximum information gain measures statistical complexity over the entire domain \citep{srinivas2010gaussian,vakili2021information}, although sampling is directed at gradients along a local optimization trajectory.
Here, recent results on localized information gain can help make our bounds tighter \citep{iwazaki2025improved}.

The gradient error function of \citet{wu2023behavior} also bounds the uncertainty attainable using only the current batch, whereas the algorithm retains earlier observations when estimating each gradient.
The gradient-width illustrations show how these additional observations can reduce uncertainty, particularly when the new batch is small.
Bounds that account for the realized sampling geometry and accumulated data could therefore sharpen the guarantees without changing the underlying descent argument.

For Mat\'ern kernels, our convergence and regret rates require the error-function exponent $\rho_\nu$ to exceed the information-gain exponent $q_\nu$.
For fixed smoothness, $q_\nu$ increases with dimension while $\rho_\nu$ stays constant.
This restricts dimension relative to smoothness and can lead to slow rates near the threshold.
Furthermore, our Mat\'ern bounds rely on a central-difference construction whose optimality remains open.
Sharper bounds on either quantity could therefore extend the range of dimensions covered by our results.
Even where the asymptotic exponent is favorable, constants and logarithmic factors affect the evaluation budgets at which the guarantee becomes informative.

\subsection{Model assumptions and scope of the guarantees}

The frequentist setting treats the objective as a fixed member of an RKHS ball and permits conditionally sub-Gaussian observation noise.
This differs from the GP sample-path and Gaussian-noise setting of the noisy analysis in \citet{wu2023behavior}, so the comparison of stationarity rates must be read together with that distinction.

Our analysis also extends directly to GP surrogates with a fixed, known, continuously differentiable prior mean $m$.
In \cref{ass:rkhs-model}, we require $\fstar-m\in\rkhs$ with $\norm{\fstar-m}_{\rkhs}\leq B$.
We apply \cref{thm:gradient-confidence} to the residual observations $y_t-m(x_t)$ and add $\nabla m$ to the resulting gradient estimate.
The posterior covariance and gradient error function remain unchanged, so the convergence and regret guarantees carry over under the same optimization assumptions on $\fstar$.

Our guarantees use a known kernel with fixed hyperparameters.
Extending them to learned hyperparameters or model misspecification requires additional analysis.
In global BO, \citet{rodemann2024imprecise} study robustness to prior-mean misspecification, while \citet{bogunovic2021misspecified} derive regret guarantees for objectives that admit a uniform approximation by a function in an RKHS ball.
Extending the latter approach to GIBO is particularly challenging since a uniform bound on the approximation error in function values alone does not generally control the corresponding gradient error.

Under \cref{ass:initial-sublevel-component}, the iterates remain in the sublevel component containing the initial point with high probability (\cref{lem:component-feasibility}).
The regret bounds require gradient dominance on this component and measure improvement relative to its minimum, which need not be global.
In \appref{app:numerical-batch-schedules}, we construct two one-dimensional objectives in the squared-exponential RKHS and verify that both satisfy \cref{ass:initial-sublevel-component,ass:local-gradient-dominance} for all six batch schedules over the prescribed evaluation budget.

As is common in BO theory, we establish achievable rates under assumptions that characterize the class of problems under consideration.
We do not expect that all problem parameters need to be identified to use GIBO successfully in practice.
Verifying these assumptions for a particular black-box objective can be difficult, since its local geometry and RKHS norm are typically unknown.

On convex compact domains, projection can keep iterates feasible, but requires a different analysis based on the gradient mapping \citep[Theorem~3]{wu2023behavior}.

\subsection{Approximate acquisition minimization}

The noisy convergence and regret guarantees extend to approximate minimizers of the GI acquisition.
Suppose that at each iteration $k$, the squared acquisition value of the selected batch exceeds its minimum by at most a prescribed tolerance $\varepsilon_k\geq0$.
Whenever $x^{(k)}+\overline B_r\subseteq\domain$, \cref{prop:acquisition-error-function} bounds this minimum by $E_{d,\lambda}(\batchsize_k;\overline B_r)$.
Thus, on $\confEvent_\delta$, \cref{thm:gradient-confidence} gives
\[
    \norm{e_k}^2
    \leq \overline\beta_{T_k}(\delta)^2
    \left(E_{d,\lambda}(\batchsize_k;\overline B_r)+\varepsilon_k\right).
\]
For fixed problem parameters, $\varepsilon_k=\mathcal O(1/\batchsize_k)$ suffices to preserve the noisy convergence and regret rates in \Cref{sec:convergence,sec:local-regret}.
Indeed, the Mat\'ern error-function bound decreases as $\batchsize_k^{-\rho_\nu}$ with $\rho_\nu<1$, while the squared-exponential bound decreases as $1/\batchsize_k$ up to logarithmic factors.
In both cases, the optimization error can therefore be absorbed into the corresponding bound.

Alternatively, we can initialize the acquisition optimization with the central-difference or Chebyshev--Lobatto design used in the proof of \cref{prop:matern-gradient-error} or \cref{prop:se-gradient-error}, respectively, and retain only improvements.
The resulting posterior gradient width is then bounded by that of the reference design, which suffices to recover the corresponding kernel-specific rates.

In either case, \cref{ass:initial-sublevel-component} must hold with the resulting squared gradient-error bound in place of $\xi_k$ in \eqref{eq:feasibility-error-bound}.
The supremum includes the initial batches below the design-size thresholds, for which the prior gradient variance bounds the squared gradient width.

\newpage

\section[Proofs for Gaussian Process Gradient Estimation]{PROOFS FOR GAUSSIAN PROCESS GRADIENT ESTIMATION}
\label{app:gradient-estimation-proofs}

The gradient-estimation analysis separates confidence under adaptive sampling from the accuracy attainable with a finite design.
\appref{app:gradient-confidence} proves a common confidence event over time and locations, and \appref{app:finite-design-comparisons} relates GIBO's posterior gradient width to explicit reference designs.
\appref{app:central-differences} develops the central-difference construction for radial kernels, including the Mat\'ern rates and the comparison with \citet{wu2023behavior}.
For the squared-exponential kernel, \appref{app:high-order-se} uses higher-order differentiation to obtain a faster rate and proves a lower bound that matches it up to logarithmic factors for fixed kernel and stencil parameters.

\subsection{Time-Uniform Gradient Confidence Bounds}
\label{app:gradient-confidence}

The derivative reproducing property lets us apply a Hilbert-space confidence bound to gradient estimation.
The resulting event controls every derivative representer simultaneously, including those at adaptively chosen iterates.

Under \cref{ass:rkhs-model}, derivative evaluation has the reproducing representation \citep{zhou2008derivative}
\begin{equation}
    \partial_i f(x)=\inner{f}{\partial_{2,i}k(\cdot,x)}_{\rkhs}
    \label{eq:derivative_reproducing}
\end{equation}
for every $f\in\rkhs$, $x\in\operatorname{int}(\domain)$, and $i\in\{1,\ldots,d\}$.

Let $H$ be a separable real Hilbert space, let $\fstar\in H$ satisfy $\norm{\fstar}_H\leq B$, and let $(h_t)_{t\geq1}$ be an $H$-valued process predictable with respect to the observation filtration.
Given observations $y_t=\inner{\fstar}{h_t}_H+\eta_t$, define the bounded observation map $\Phi_t:H\to\RR^t$ and its adjoint by
\[
    \Phi_t f=(\inner{f}{h_s}_H)_{s=1}^t,
    \qquad \Phi_t^\top v=\sum_{s=1}^t v_sh_s.
\]
Then
\begin{equation}
    V_t:=\Phi_t^\top\Phi_t=\sum_{s=1}^t h_s\otimes h_s,
    \qquad
    \widehat f_t:=(V_t+\lambda I)^{-1}\Phi_t^\top y_{1:t},
    \label{eq:appendix_hilbert_rls}
\end{equation}
where $(v\otimes w)h=\inner{h}{w}_H v$ and $\lambda>0$.

\begin{lemma}
\label{lem:self-normalized-hilbert}
Suppose that $(\eta_t)_{t\geq1}$ is conditionally $R$-sub-Gaussian.
For every $\delta\in(0,1)$, with probability at least $1-\delta$,
\begin{equation}
    \norm{(V_t+\lambda I)^{1/2}(\widehat f_t-\fstar)}_H
    \leq\sqrt\lambda B+R\sqrt{2\log\!\left(\frac1\delta\sqrt{\det(I+\lambda^{-1}V_t)}\right)}=:U_t
    \label{eq:self_normalized_hilbert}
\end{equation}
simultaneously for all $t\geq1$, where the determinant is the Fredholm determinant on $H$.
\end{lemma}
\begin{proof}
This is the regularized least-squares bound of \citet[Lemma~4]{whitehouse2023sublinear}.
To see the role of the regularization term, put $S_t=\sum_{s=1}^t\eta_sh_s$.
The observation equation gives
\[
    \widehat f_t-\fstar=(V_t+\lambda I)^{-1}S_t-\lambda(V_t+\lambda I)^{-1}\fstar.
\]
The time-uniform self-normalized bound of \citet[Theorem~1]{whitehouse2023sublinear} controls $\norm{(V_t+\lambda I)^{-1/2}S_t}_H$ by the square-root term in \eqref{eq:self_normalized_hilbert}, on one event of probability at least $1-\delta$.
Since $V_t+\lambda I\succeq\lambda I$,
\[
    \lambda\norm{(V_t+\lambda I)^{-1/2}\fstar}_H\leq\sqrt\lambda\norm{\fstar}_H\leq\sqrt\lambda B.
\]
The triangle inequality proves the claim.
\end{proof}

For an arbitrary $m\in H$, self-adjointness and invertibility of $(V_t+\lambda I)^{1/2}$ give
\begin{align*}
    |\inner{\widehat f_t-\fstar}{m}_H|
    &=|\inner{(V_t+\lambda I)^{1/2}(\widehat f_t-\fstar)}{(V_t+\lambda I)^{-1/2}m}_H|\\
    &\leq\norm{(V_t+\lambda I)^{1/2}(\widehat f_t-\fstar)}_H\norm{(V_t+\lambda I)^{-1/2}m}_H\\
    &\leq U_t\norm{(V_t+\lambda I)^{-1/2}m}_H.
\end{align*}
Thus the same event controls every $m\in H$ simultaneously, for every $t\geq1$.

\gradientConfidence*
\begin{proof}
Take $H=\rkhs$ and $h_s=k(\cdot,x_s)$.
The reproducing property gives
\[
    \Phi_t f=(f(x_s))_{s=1}^t,
    \qquad \Phi_t\Phi_t^\top=K_t.
\]
The pull-through identity gives the regularized estimator its GP posterior-mean form:
\begin{align*}
    \widehat f_t
    &=(\Phi_t^\top\Phi_t+\lambda I)^{-1}\Phi_t^\top y_{1:t}\\
    &=\Phi_t^\top(\Phi_t\Phi_t^\top+\lambda I_t)^{-1}y_{1:t}
     =k_t(\cdot)^\top(K_t+\lambda I_t)^{-1}y_{1:t}.
\end{align*}
For $x\in\operatorname{int}(\domain)$, set $\psi_{i,x}=\partial_{2,i}k(\cdot,x)$ and
\[
    k_t^{\partial_i}(x):=\Phi_t\psi_{i,x}
    =(\partial_{2,i}k(x_s,x))_{s=1}^t.
\]
The resolvent identity
\[
    \lambda(V_t+\lambda I)^{-1}=I-\Phi_t^\top(K_t+\lambda I_t)^{-1}\Phi_t
\]
and derivative reproduction yield
\begin{align*}
    \lambda\norm{(V_t+\lambda I)^{-1/2}\psi_{i,x}}_{\rkhs}^2
    &=\inner{\psi_{i,x}}{\lambda(V_t+\lambda I)^{-1}\psi_{i,x}}_{\rkhs}\\
    &=\norm{\psi_{i,x}}_{\rkhs}^2-\inner{\Phi_t\psi_{i,x}}{(K_t+\lambda I_t)^{-1}\Phi_t\psi_{i,x}}_{\RR^t}\\
    &=\partial_{1,i}\partial_{2,i}k(x,x)
      -k_t^{\partial_i}(x)^\top(K_t+\lambda I_t)^{-1}k_t^{\partial_i}(x)\\
    &=\bigl(\sigma_t^{\partial_i}(x)\bigr)^2.
\end{align*}
Here $\sigma_t^{\partial_i}(x)^2$ is the $i$th diagonal entry of the posterior gradient covariance.
The nonzero eigenvalues of $\Phi_t^\top\Phi_t$ and $\Phi_t\Phi_t^\top$ coincide, so
\[
    \det(I+\lambda^{-1}V_t)=\det(I_t+\lambda^{-1}K_t).
\]
Consequently $U_t/\sqrt\lambda=\beta_t(\delta)$.
Applying the preceding linear-functional inequality to every $\psi_{i,x}$ gives, on the same event,
\[
    |\partial_i\widehat f_t(x)-\partial_i\fstar(x)|\leq\beta_t(\delta)\sigma_t^{\partial_i}(x)
\]
simultaneously for all coordinates, locations in $\operatorname{int}(\domain)$, and times.
Squaring and summing over the coordinates gives
\[
    \norm{\nabla\widehat f_t(x)-\nabla\fstar(x)}^2
    \leq\beta_t(\delta)^2\sum_{i=1}^d\bigl(\sigma_t^{\partial_i}(x)\bigr)^2
    =\beta_t(\delta)^2\gradwidth_t(x)^2.
\]
If $R=0$, the noise vanishes almost surely and only the deterministic ridge-bias term remains, giving $\beta_t=B$.
\end{proof}

The maximum information gain over $t$ query points is
\begin{equation}
    \gamma_t(\lambda)
    :=\sup_{Z\in\domain^t}
    \frac12\log\det\bigl(I_t+\lambda^{-1}K(Z,Z)\bigr).
    \label{eq:maximum_information_gain}
\end{equation}

\begin{lemma}
\label{lem:confidence-information-gain}
For every $t\geq1$ and $\delta\in(0,1)$,
\begin{equation}
    \beta_t(\delta)^2\leq2B^2+\frac{4R^2}{\lambda}\left(\gamma_t(\lambda)+\log\frac1\delta\right).
    \label{eq:appendix_confidence_information_gain}
\end{equation}
\end{lemma}
\begin{proof}
The logarithm in the definition of $\beta_t$ is
\[
    \log\!\left(\frac1\delta\sqrt{\det(I_t+\lambda^{-1}K_t)}\right)
    =\log\frac1\delta+\frac12\log\det(I_t+\lambda^{-1}K_t).
\]
Using $(a+b)^2\leq2a^2+2b^2$, we obtain
\[
    \beta_t(\delta)^2
    \leq2B^2+\frac{4R^2}{\lambda}\log\frac1\delta+\frac{2R^2}{\lambda}\log\det(I_t+\lambda^{-1}K_t).
\]
The definition of maximum information gain, applied to the realized design, gives $\frac12\log\det(I_t+\lambda^{-1}K_t)\leq\gamma_t(\lambda)$.
Substitution proves the result.
\end{proof}
For the normalized kernels used below, $\gamma_t(\lambda)\geq\gamma_1(\lambda)=\frac12\log(1+1/\lambda)>0$.
Thus, for fixed $B,R,\lambda,\delta$, both $\beta_t(\delta)^2$ and its deterministic upper bound $\overline\beta_t(\delta)^2$ are $\mathcal O(\gamma_t(\lambda))$.
We write $a_n=\widetilde{\mathcal O}(b_n)$ if $a_n=\mathcal O(b_n(\log n)^c)$ as $n\to\infty$ for some fixed $c\geq0$, suppressing polylogarithmic factors.
For fixed $d$, kernel and domain parameters, and $\lambda$, the bounds of \citet[Remark~2]{vakili2021information} give
\begin{equation}
    \gamma_t(\lambda)
    =\mathcal O\!\left((\log t)^{d+1}\right)
    =\widetilde{\mathcal O}(1)
    \label{eq:se_information_gain_rate}
\end{equation}
for the squared-exponential kernel, and
\begin{equation}
    \gamma_t(\lambda)
    =\widetilde{\mathcal O}(t^{q_\nu}),
    \quad q_\nu:=\frac{d}{2\nu+d},
    \label{eq:matern_information_gain_rate}
\end{equation}
for a Mat\'ern-$\nu$ kernel.

\subsection{Finite-Design Comparisons}
\label{app:finite-design-comparisons}

To bound the posterior gradient width in \cref{thm:gradient-confidence}, we need not determine which query points GIBO selects.
Since GIBO minimizes this width, any feasible reference design of the same size provides an upper bound.
Earlier observations can only reduce the width, so it suffices to analyze the reference design in isolation.

We construct reference designs using numerical differentiation rules, such as the central differences in \appref{app:central-differences}.
Each rule approximates a partial derivative by a weighted sum of function values.
The variational identity in \cref{lem:gradient-error-variational} bounds the posterior variance of that derivative by the squared worst-case approximation error over the RKHS unit ball plus a regularization term.
Averaging repeated observations at each point reduces the regularization term without changing the approximation.
Summing the variance bounds over all coordinates gives an upper bound on the gradient error function.

Throughout the finite-design arguments, the stationary kernel is defined on the ambient space $\RR^d$.
Its ambient RKHS supplies the derivative representers used in the error function.
For $Z=(z_1,\ldots,z_\batchsize)$, let $\sigma_Z^{\partial_i}(x)^2$ be the posterior variance of $\partial_i F(x)$ from this design alone and put $\psi_i=\partial_{2,i}k(\cdot,0)$.
In the interpolation regime, define
\begin{equation}
    E_{d,0}(\batchsize;\mathcal U):=\inf_{Z\in\mathcal U^\batchsize}\sum_{i=1}^d\inf_{w\in\RR^\batchsize}
    \left\|\psi_i-\sum_{j=1}^\batchsize w_jk(\cdot,z_j)\right\|_k^2.
    \label{app:notes:eq:def:errorFunctionInterpolation}
\end{equation}
If the Gram matrix is invertible, the inner infimum is the interpolation posterior variance.

For $Z=(z_1,\ldots,z_\batchsize)$, write
\[
  K_Z:=\bigl(k(z_i,z_j)\bigr)_{i,j=1}^\batchsize, \qquad k_Z^{\partial_i}(x) :=\left( \partial_{2,i}k(z_s,x) \right)_{s=1}^\batchsize.
\]
\begin{lemma}[Variational identity]\label{lem:gradient-error-variational}
Consider $z_1,\ldots,z_\batchsize\in\RR^d$ and $\lambda>0$.
For $i=1,\ldots,d$ we have
\begin{equation}\label{eq:appendix_variational_identity}
   \sigma_Z^{\partial_i}(0)^2
  =\min_{w\in\RR^{\batchsize}}
   \Bigl\{\,\bigl\lVert \psi_i-\textstyle\sum_{j=1}^{\batchsize} w_j\,k(\cdot,z_j)\bigr\rVert_k^{2}
   +\lambda\lVert w\rVert_2^{2}\Bigr\},
\end{equation}
with the unique minimiser $w^{\star}=\bigl(K_Z+\lambda I\bigr)^{-1} k_Z^{\partial_i}(0)$.

If $K_Z$ is positive definite, then the result above holds also for $\lambda=0$.
\end{lemma}

The condition $K_Z \succ 0$ holds in particular for a (strictly) positive definite kernel and pairwise distinct $z_1,\ldots,z_\batchsize$.
\begin{proof}
For brevity, write $A:=K_Z+\lambda I$ and $c:=k_Z^{\partial_i}(0)$.
By expanding the square we get
\begin{align*}
  J(w)
  &:=\bigl\lVert \psi_i-\textstyle\sum_{j=1}^{\batchsize} w_j\,k(\cdot,z_j)\bigr\rVert_k^{2}+\lambda\lVert w\rVert_2^{2}\\
  &=\lVert\psi_i\rVert_k^{2}
    -2\sum_{j=1}^\batchsize w_j\bigl\langle \psi_i,k(\cdot,z_j)\bigr\rangle_k
    +\sum_{j,l=1}^\batchsize w_jw_l\bigl\langle k(\cdot,z_j),k(\cdot,z_l)\bigr\rangle_k
    +\lambda \lVert w\rVert_2^{2}\\
  & = \lVert\psi_i\rVert_k^{2} - 2\sum_{j=1}^\batchsize w_j \partial_{2,i}k(z_j,0) + \sum_{j,l=1}^\batchsize w_j w_l k(z_l, z_j) +\lambda\lVert w\rVert_2^{2} \\
  & = \lVert\psi_i\rVert_k^{2} - 2 w^\top k^{\partial_i}_Z(0) + w^\top K_Z w +\lambda w^\top w \\
  &=\lVert\psi_i\rVert_k^{2}-2\,w^{\top}c+w^{\top}A w.
\end{align*}
Since $K_Z\succeq 0$ and $\lambda>0$, the matrix $A=K_Z+\lambda I\succ 0$ is invertible, and completing the square gives
\[
  J(w)=\bigl(w-A^{-1}c\bigr)^{\top}A\bigl(w-A^{-1}c\bigr)+\lVert\psi_i\rVert_k^{2}-c^{\top}A^{-1}c.
\]
As $A\succ 0$, the first term is nonnegative and vanishes only at $w^{\star}=A^{-1}c$, which is therefore the unique minimiser.
The minimal value is
\[
  J(w^{\star})=\lVert\psi_i\rVert_k^{2}-c^{\top}A^{-1}c = \partial_{1,i}\partial_{2,i}k(0,0) - k^{\partial_i}_Z(0)^\top (K_Z + \lambda I)^{-1} k^{\partial_i}_Z(0).
\]
The last claim follows from the fact that for $K_Z\succ 0$ the preceding argument can be repeated with $A=K_Z \succ 0$.
\end{proof}

\paragraph{Monotonicity in data}
The following standard fact records that additional observations cannot increase a regularized posterior variance.
\begin{proposition}[Prior-data monotonicity]
\label{prop:prior-data-monotonicity}
Let $H$ be a real Hilbert space.
Let
\[
V: H\to H, \qquad C:H\to H
\]
be bounded self-adjoint positive-semidefinite operators, and let $\lambda>0$.
Then for every $g\in H$,
\begin{equation}
\lambda\,
\bigl\langle g,(V+C+\lambda I)^{-1}g\bigr\rangle
\le
\lambda\,
\bigl\langle g,(C+\lambda I)^{-1}g\bigr\rangle .
\label{eq:appendix_prior_data_monotonicity}
\end{equation}
\end{proposition}

\begin{proof}
Set
\[
A:=V+C+\lambda I, \qquad B:=C+\lambda I.
\]
Positive semidefiniteness gives $A\succeq B\succeq\lambda I$, so both operators are boundedly invertible.
Define $T:=B^{-1/2}AB^{-1/2}$.
Then $T\succeq I$, and the spectral theorem gives $T^{-1}\preceq I$.
Consequently,
\[
A^{-1}=B^{-1/2}T^{-1}B^{-1/2}\preceq B^{-1}.
\]
Taking the quadratic form at $g$ and multiplying by $\lambda>0$ proves \eqref{eq:appendix_prior_data_monotonicity}.
\end{proof}

\begin{lemma}[Replication and padding]
\label{lem:error-function-padding}
Let $\lambda\geq0$, $\mathcal U\neq\varnothing$, and $1\leq \batchsize'\leq \batchsize$.
Then
\begin{equation}
    E_{d,\lambda}(\batchsize;\mathcal U)\leq E_{d,\lambda}(\batchsize';\mathcal U).
    \label{eq:error_function_padding}
\end{equation}
For a coefficient rule on $N$ indexed locations, repeating each location $m$ times and dividing its coefficient by $m$ preserves the represented function and divides the squared coefficient norm by $m$.
\end{lemma}
\begin{proof}
Append any $\batchsize-\batchsize'$ points of $\mathcal U$ to a design with $\batchsize'$ points and extend every coefficient vector by zeros.
The represented function and coefficient norm are unchanged, so the variational objective for the enlarged design is no larger.
Taking the infimum over the coefficients and then over the original designs proves \eqref{eq:error_function_padding}; the interpolation definition gives the same argument when $\lambda=0$.
For replication, each group of $m$ equal sections has total coefficient $m(w_j/m)=w_j$, while its squared coefficient cost is $m(w_j/m)^2=w_j^2/m$.
Summing over the indexed locations proves the second assertion.
For $\batchsize\geq2N$, the choice $m=\lfloor \batchsize/N\rfloor$ satisfies $m\geq \batchsize/(2N)$; zero-weight padding supplies exactly $\batchsize$ locations.
\end{proof}

\paragraph{Noiseless error function.}
A common query at the origin allows a forward-difference design to approximate all $d$ gradient coordinates using $d+1$ points.
\begin{lemma}[{\protect\citealp[Lemma~2]{wu2023behavior}}]\label{app:notes:lem:noiselessErrorFunction}
Let $k$ be stationary, twice continuously differentiable, and positive definite.
Then for every $\batchsize \in \NN$,
    \begin{equation}
        E_{d,0}(\batchsize) \le C\max\!\left\{0,\ 1+d-\batchsize\right\},
        \qquad
        C := \max_{1\le i\le d}
        \left.\frac{\partial^2}{\partial x_i\, \partial x_i'} k(x,x')
        \right|_{x = x' = 0}.
    \end{equation}
In particular, $E_{d,0}(d+1) = 0$.
\end{lemma}

\begin{proof}
The coordinate-design proof of \cite[Lemma~2]{wu2023behavior} requires only the stated $C^2$ regularity.
To see this, write $k(x,x')=\varphi(x-x')$, $a_i=-\partial_{ii}\varphi(0)$, and $\psi_i=\partial_{2,i}k(\cdot,0)$.
For $h>0$, the forward-difference representer $q_{i,h}:=(k(\cdot,he_i)-k(\cdot,0))/h$ satisfies
\[
 \|\psi_i-q_{i,h}\|_{\rkhs}^2
 =a_i+\frac{2\partial_i\varphi(he_i)}{h}
       +\frac{2(\varphi(0)-\varphi(he_i))}{h^2}
 \longrightarrow 0.
\]
Indeed, symmetry gives $\partial_i\varphi(0)=0$, and the $C^2$ Taylor expansions give $\partial_i\varphi(he_i)=-a_i h+o(h)$ and $\varphi(he_i)=\varphi(0)-a_i h^2/2+o(h^2)$.

For $2\le \batchsize\le d+1$, use the design $(0,he_1,\ldots,he_{\batchsize-1})$.
In the interpolation definition \eqref{app:notes:eq:def:errorFunctionInterpolation}, use the forward-difference coefficients for the first $\batchsize-1$ coordinates and zero coefficients for the others.
This bounds the first $\batchsize-1$ coordinate errors by the residuals above and each remaining coordinate error by $\|\psi_i\|_k^2=a_i\le C$.
Letting $h\downarrow0$ proves the bound.
The cases $\batchsize=0,1$ follow from the prior variance bound, and larger budgets follow by padding a $(d+1)$-point design using \cref{lem:error-function-padding}.
\end{proof}

\begin{lemma}
\label{lem:translated-gradient-covariance}
Let $k$ be stationary and twice continuously differentiable on $\RR^d\times\RR^d$.
For $x\in\RR^d$ and $Z=(z_1,\ldots,z_\batchsize)$, the posterior gradient covariance at $x$ from $x+Z$ equals the posterior gradient covariance at the origin from $Z$.
\end{lemma}
\begin{proof}
Stationarity gives $k(x+z_j,x+z_l)=k(z_j,z_l)$, so the Gram matrices agree.
Differentiating the identity $k(x+u,x+v)=k(u,v)$ gives
\[
    \partial_{2,i}k(x+z_j,x)=\partial_{2,i}k(z_j,0),
    \qquad
    \partial_{1,i}\partial_{2,l}k(x,x)=\partial_{1,i}\partial_{2,l}k(0,0).
\]
The prior derivative covariance and both derivative cross-covariance factors in the posterior formula therefore agree, as does the inverse regularized Gram matrix.
This proves equality of the entire posterior gradient-covariance matrices.
The same calculation applies at $\lambda=0$ whenever the Gram matrices are invertible.
\end{proof}

\begin{restatable}{proposition}{acquisitionErrorFunction}
\label{prop:acquisition-error-function}
Suppose that the kernel conditions in \cref{ass:rkhs-model} hold.
Let $\lambda>0$, $x\in\domain$, and $\mathcal U\subseteq\RR^d$ satisfy $x+\mathcal U\subseteq\domain$.
Given $\dataset_t$, let $Z^\star\in\domain^{\batchsize}$ minimize the GI acquisition at $x$.
Then
\begin{equation}
    \gradwidth_{t+\batchsize}(x;Z^\star)^2
    \leq E_{d,\lambda}(\batchsize;\mathcal U).
    \label{eq:acquisition-error-function}
\end{equation}
\end{restatable}
\begin{proof}
For any $U=(u_1,\ldots,u_\batchsize)\in\mathcal U^\batchsize$, the translated design $x+U$ belongs to $\domain^\batchsize$.
Optimality of $Z^\star$ and monotonicity of posterior covariance under conditioning give
\[
    \gradwidth_{t+\batchsize}(x;Z^\star)^2
    \leq\gradwidth_{t+\batchsize}(x;x+U)^2
    \leq\sum_{i=1}^d\sigma_U^{\partial_i}(0)^2.
\]
For the second inequality, discard the preceding observations using \cref{prop:prior-data-monotonicity} and translate the remaining design to the origin using \cref{lem:translated-gradient-covariance}.
Taking the infimum over $U\in\mathcal U^\batchsize$ proves the result.
At iteration $k$, take $t=T_{k-1}$ and $\batchsize=\batchsize_k$ to obtain
\begin{equation}
    \gradwidth_{T_k}(x^{(k)})^2\leq E_{d,\lambda}(\batchsize_k;\mathcal U_k).
    \label{eq:appendix_gibo_width}
\end{equation}
Combining this with the gradient confidence bound at interior iterates gives \eqref{eq:gibo-gradient-error-function}.
\end{proof}

\begin{remark}[Interpolation]
\label{rem:interpolation-acquisition-comparison}
The comparison also holds at $\lambda=0$ for interpolation covariances whenever the relevant Gram matrices are invertible: enlarging a finite span cannot increase its best-approximation error, and the translation identity is unchanged.
These covariance comparisons use the ambient stationary kernel and hold at every feasible point; the objective-gradient confidence bound retains its interior-point condition.
\end{remark}
\subsection{Central Differences and Mat\'ern Kernels}
\label{app:central-differences}

Central differences estimate each gradient coordinate from two nearby function values.
Their RKHS residual depends on the kernel's regularity, while replication controls the contribution of observation noise.
Balancing these terms gives the squared-exponential two-point rate and the smoothness-dependent Mat\'ern rates below.
\begin{assumption}[Regular radial kernel]\label{ass:regular-radial-kernel}
The kernel is positive definite and radial, $k(x,x')=\Phi(\lVert x-x'\rVert)$ with $\Phi(0)=1$.
The even extension $t\mapsto\Phi(|t|)$ is twice continuously differentiable on $\RR$.
\end{assumption}
This assumption implies $\Phi'(0)=0$.
The mixed kernel derivatives are continuous near the diagonal, the gradient representers $\psi_i:=\partial_{2,i}k(\cdot,x)\big|_{x=0}\in \rkhs$ exist, and $a:=-\Phi''(0)=\lVert\psi_i\rVert_k^{2}$ is finite.

\begin{remark}[When the assumption holds]\label{app:notes:rem:nu-threshold}
The regularity of $u\mapsto\Phi(\lVert u\rVert)$ at $u=0$ depends on the behaviour of the radial profile at the origin.
The even-extension condition in Assumption~\ref{ass:regular-radial-kernel} guarantees a finite second derivative.
The squared-exponential kernel $\Phi(r)=e^{-r^{2}/2}$ is a function of $r^{2}$ alone and hence satisfies the assumption for every lengthscale.
For noninteger $\nu>0$, the Mat\'ern-$\nu$ kernel has leading non-analytic term proportional to $r^{2\nu}$, so it satisfies the assumption iff $\nu>1$; at $\nu\le 1$ the quantity $\Phi''(0)$ diverges and the stationary gradient variance $a$ is not even finite.
\end{remark}

\subsubsection{The central-difference approach in RKHSs}
\label{app:central-difference-construction}
Following \cite{wu2023behavior}, we bound the error function using a central-difference design.
We begin with results that apply to every sufficiently regular isotropic radial kernel.

For $T>0$, define
\begin{equation}
    D_d(T) = \bigcup_{i=1}^d \{ he_i \mid h \in [-T,T] \},
\end{equation}
where $e_1,\ldots,e_d\in\RR^d$ are the standard unit vectors.
Thus $D_d(T)$ is contained in the closed Euclidean ball $\bar B_T(0)$.
\begin{lemma}[Central-difference two-point bound]\label{lem:central-difference-error-function}
Let Assumption~\ref{ass:regular-radial-kernel} hold, let $m\in\NN_+$ and $\lambda >0$.
Let $\mathcal U\subseteq\RR^d$ and $h_{\max}>0$ satisfy $D_d(h_{\max})\subseteq\mathcal U$.
We then have
\begin{equation}\label{eq:central_difference_error_function}
  E_{d,\lambda}(2md;\mathcal U)\ \le\ d\,\inf_{0<h\leq h_{\max}}\Bigl(A(h)+\frac{\lambda}{2mh^{2}}\Bigr),
\end{equation}
where we defined for $h>0$
\begin{equation}\label{eq:central_difference_residual}
  A(h):=-\Phi''(0)+\frac{2\,\Phi'(h)}{h}+\frac{1-\Phi(2h)}{2h^{2}} \geq 0.
\end{equation}
If $k$ is strictly positive definite and $m=1$, then for $\lambda=0$ we get
\begin{equation}
     E_{d,0}(2d;\mathcal U) \leq d \inf_{0<h\leq h_{\max}} A(h).
\end{equation}
\end{lemma}

\begin{proof}
We establish the upper bound by using a specific choice of inputs.

Let $0<h\leq h_{\max}$ and consider the $2d$-point \emph{central-difference design} $Z_0=(he_1,-he_1,\ldots,he_d,-he_d)$.
Since $\pm h e_i\in D_d(h_{\max})\subseteq\mathcal U$, this design is feasible.

Fix a coordinate $i\in\{1,\ldots,d\}$ and assign coefficients $+1/(2h)$ and $-1/(2h)$ to $he_i$ and $-he_i$, respectively, and zero to the other points of $Z_0$.
The resulting coefficient vector $v_i\in\RR^{2d}$ represents
\begin{equation}\label{app:notes:eq:qdef}
  q_{i,h}=\frac{1}{2h}\bigl(k(\cdot,he_i)-k(\cdot,-he_i)\bigr),
\end{equation}
the representer of the central-difference scheme for coordinate $i$.
Its squared coefficient norm is
\[
  \lVert v_i\rVert_2^2=\Bigl(\frac{1}{2h}\Bigr)^2+\Bigl(-\frac{1}{2h}\Bigr)^2=\frac{1}{2h^2}.
\]

To compute the squared residual, expand $\lVert\psi_i-q_{i,h}\rVert_k^2 =\lVert\psi_i\rVert_k^2-2\langle\psi_i,q_{i,h}\rangle_k+\lVert q_{i,h}\rVert_k^2$.
By Assumption~\ref{ass:regular-radial-kernel}, $\psi_i$ is the representer of $f\mapsto\partial_if(0)$, so $\langle f,\psi_i\rangle_k=\partial_if(0)$ for all $f\in \rkhs$, and $k(\cdot,z)$ is the representer of $f\mapsto f(z)$, so
\begin{align}
  \lVert\psi_i\rVert_k^2
  &=\partial_{1,i}\partial_{2,i}k(x^{(1)},x^{(2)})\Big|_{x^{(1)}=x^{(2)}=0}
  =-\Phi''(0),
  \label{app:notes:eq:normpsi}\\[2pt]
  \langle\psi_i,\,k(\cdot,z)\rangle_k
  &=\partial_{1,i}k(0,z),
  \label{app:notes:eq:crossgen}\\[2pt]
  \langle k(\cdot,z),\,k(\cdot,z')\rangle_k
  &=k(z,z')=\Phi(\lVert z-z'\rVert).
  \label{app:notes:eq:gram}
\end{align}

By \eqref{app:notes:eq:qdef} and \eqref{app:notes:eq:crossgen}, using $k(x,\pm h e_i)=\Phi(\lVert x\mp h e_i\rVert)$ and, along the $i$-th axis, $\partial_i\Phi(\lvert x_i\mp h\rvert)\big|_{x_i=0}=\Phi'(h)\,\mathrm{sgn}(0\mp h)=\mp\Phi'(h)$,
\begin{equation}\label{app:notes:eq:cross}
  \langle\psi_i,q_{i,h}\rangle_k
  =\frac{1}{2h}\bigl(-\Phi'(h)-\Phi'(h)\bigr)=-\frac{\Phi'(h)}{h}.
\end{equation}

By \eqref{app:notes:eq:qdef} and \eqref{app:notes:eq:gram}, with $\Phi(0)=1$,
\begin{equation}\label{app:notes:eq:self}
  \lVert q_{i,h}\rVert_k^2
  =\frac{1}{4h^2}\bigl(\Phi(0)-2\Phi(2h)+\Phi(0)\bigr)
  =\frac{1-\Phi(2h)}{2h^2}.
\end{equation}

Combining \eqref{app:notes:eq:normpsi}, \eqref{app:notes:eq:cross}, and \eqref{app:notes:eq:self}, we arrive at
\begin{equation}\label{app:notes:eq:Aexact}
  \lVert\psi_i-q_{i,h}\rVert_k^2
  =-\Phi''(0)+\frac{2\Phi'(h)}{h}+\frac{1-\Phi(2h)}{2h^2}=A(h).
\end{equation}
This also shows that $A(h)\geq 0$ for all $h>0$.

Now repeat every point of $Z_0$ exactly $m$ times to obtain a feasible design $Z\in\mathcal U^{2md}$.
By Lemma~\ref{lem:error-function-padding}, dividing each coefficient of $v_i$ among its $m$ copies preserves $q_{i,h}$ and gives a coefficient vector $w_i\in\RR^{2md}$ with
\begin{equation}\label{app:notes:eq:wnorm}
  \lVert w_i\rVert_2^2=\frac{\lVert v_i\rVert_2^2}{m}=\frac{1}{2mh^2}.
\end{equation}
Applying the variational identity of Lemma~\ref{lem:gradient-error-variational} with these coefficients gives
\begin{equation}\label{app:notes:eq:peraxis}
  \sigma^{\partial_i}_Z(0)^2\leq\lVert\psi_i-q_{i,h}\rVert_k^2+\lambda\lVert w_i\rVert_2^2
  =A(h)+\frac{\lambda}{2mh^2}.
\end{equation}
The right-hand side of \eqref{app:notes:eq:peraxis} does not depend on $i$, so summing over the $d$ coordinates gives
\begin{align*}
  E_{d,\lambda}(2md;\mathcal U) & = \inf_{\tilde Z \in\mathcal U^{2md}} \sum_{i=1}^d \sigma^{\partial_i}_{\tilde Z}(0)^2
  \leq \sum_{i=1}^d\sigma^{\partial_i}_Z(0)^2
  \leq d\Bigl(A(h)+\frac{\lambda}{2mh^2}\Bigr),
\end{align*}
and taking the infimum over $0<h\leq h_{\max}$ yields \eqref{eq:central_difference_error_function}.

Finally, assume that $k$ is strictly positive definite, $\lambda=0$, and $m=1$.
For $\lambda=0$ the variational identity of Lemma~\ref{lem:gradient-error-variational} requires $K_Z\succ 0$.
The $2d$ points $\pm he_i$ are pairwise distinct for every $0<h\leq h_{\max}$, so strict positive definiteness gives $K_Z\succ0$.
Thus \eqref{app:notes:eq:peraxis} holds with $\lambda=0$, and summing and taking the infimum over admissible widths proves the final claim.
\end{proof}

For convenience, we record the unconstrained variant of the preceding bound, i.e., for the case $\mathcal U=\RR^d$.
\begin{corollary} \label{app:notes:cor:twoPointUnconstrained}
Under Assumption~\ref{ass:regular-radial-kernel}, for all $m\in\NN_+$ and $\lambda >0$ we have
\begin{equation}\label{app:notes:eq:twopoint-bound-unconstrained}
  E_{d,\lambda}(2md)\ \le\ d\,\inf_{h>0}\Bigl(A(h)+\frac{\lambda}{2mh^{2}}\Bigr),
\end{equation}
with $A(h)$ from \eqref{eq:central_difference_residual}.

If $k$ is strictly positive definite, then for $\lambda=0$ we get
\begin{equation}
     E_{d,0}(2d) \leq d \inf_{h>0} A(h).
\end{equation}
\end{corollary}

\begin{proof}
Take $\mathcal U=\RR^d$.
For every $h>0$, Lemma~\ref{lem:central-difference-error-function} applies with $h_{\max}=h$, since all central-difference points are feasible.
Consequently,
\[
    E_{d,\lambda}(2md)\leq d\Bigl(A(h)+\frac{\lambda}{2mh^2}\Bigr).
\]
Taking the infimum over $h>0$ proves \eqref{app:notes:eq:twopoint-bound-unconstrained}.
Under strict positive definiteness, the same argument using the lemma's case $\lambda=0$ and $m=1$ proves the second assertion.
\end{proof}

\begin{lemma}[Noiseless limit]\label{lem:central-difference-noiseless-limit}
Under Assumption~\ref{ass:regular-radial-kernel}, the residual $A(h)$ defined in \eqref{eq:central_difference_residual} satisfies $A(h)\to0$ as $h\downarrow0$.
\end{lemma}

\begin{proof}
Assumption~\ref{ass:regular-radial-kernel} gives $\Phi'(0)=0$ and $\Phi(0)=1$, so the Taylor expansions
\[
  \Phi'(h)=\Phi''(0)\,h+o(h), \qquad \Phi(2h)=1+2\Phi''(0)\,h^{2}+o(h^{2}) \qquad(h\to0^{+})
\]
hold.
Substituting into \eqref{eq:central_difference_residual}, the constant terms cancel:
\[
  A(h)=-\Phi''(0)+2\Phi''(0)-\Phi''(0)+o(1)=o(1)\xrightarrow[h\to0^{+}]{}0.
\]
\end{proof}
Since $A(h)=\|\psi_i-q_{i,h}\|_k^2$, the central-difference rule therefore approximates each derivative representer arbitrarily accurately.

\subsubsection{Squared-exponential kernel via central differences}
\label{app:se-central-differences}

We now provide a concrete bound for the Gaussian kernel with lengthscale $\ell>0$,
\[
  k(x,x')=\exp\!\Bigl(-\frac{\lVert x-x'\rVert^{2}}{2\ell^{2}}\Bigr),
\]
so its radial profile in the Euclidean distance $t=\lVert x-x'\rVert$ is $\Phi(t)=e^{-t^{2}/(2\ell^{2})}$.
Since $\Phi$ is a function of $t^{2}$, it is $C^{\infty}$ at the origin and Assumption~\ref{ass:regular-radial-kernel} holds for every $\ell$; in particular $a:=-\Phi''(0)=1/\ell^{2}$.

The following bound on the stencil residual determines the two-point rate.
\begin{lemma}[$A(h)$ for SE kernel]\label{app:notes:lem:step2-SE}
For the squared-exponential kernel with lengthscale $\ell>0$, the quantity $A(h)$ of \eqref{eq:central_difference_residual} is given, for every $h>0$, by
\begin{equation}\label{app:notes:eq:AhSE}
  A(h)=\frac{1}{\ell^{2}}-\frac{2}{\ell^{2}}e^{-h^{2}/(2\ell^{2})}+\frac{1-e^{-2h^{2}/\ell^{2}}}{2h^{2}}.
\end{equation}
Moreover,
\begin{equation}\label{app:notes:eq:AhSE-globalsharp}
  A(h)\ \le\ \frac{5}{12\,\ell^{6}}\,h^{4}\qquad\text{for all }h>0.
\end{equation}
\end{lemma}

\begin{proof}
Expression \eqref{app:notes:eq:AhSE} is \eqref{eq:central_difference_residual} with $\Phi(t)=e^{-t^{2}/(2\ell^{2})}$, $\Phi'(t)=-\tfrac{t}{\ell^{2}}e^{-t^{2}/(2\ell^{2})}$ and $-\Phi''(0)=1/\ell^{2}$.

For the global bound, define $s:=h/\ell$.
Then $A(h)=\ell^{-2}\bar A(s)$ with
\[
  \bar A(s)=1-2e^{-s^{2}/2}+\frac{1-e^{-2s^{2}}}{2s^{2}}.
\]
Thus \eqref{app:notes:eq:AhSE-globalsharp} is equivalent to $\bar A(s)\le\tfrac{5}{12}s^{4}$.
With $u=s^{2}>0$, this inequality reads
\[
  1-2e^{-u/2}+\frac{1-e^{-2u}}{2u}\leq \frac{5}{12}u^2.
\]
Multiplication by $2u>0$ gives the equivalent inequality
\[
  2u-4ue^{-u/2}+1-e^{-2u}\leq \frac56u^3.
\]
Moving all terms to the right shows that the desired bound is equivalent to $G(u)\geq0$ for all $u>0$, where
\begin{equation}\label{app:notes:eq:Gdef}
  G(u):=\tfrac{5}{6}u^{3}-2u-1+4u\,e^{-u/2}+e^{-2u}.
\end{equation}
Differentiating gives
\begin{align*}
  G'(u)&=\tfrac52u^2-2+(4-2u)e^{-u/2}-2e^{-2u},\\
  G''(u)&=5u+(u-4)e^{-u/2}+4e^{-2u},\\
  G'''(u)&=5+(3-u/2)e^{-u/2}-8e^{-2u}.
\end{align*}
In particular, $G(0)=G'(0)=G''(0)=0$.
For $u\geq0$, the inequality $e^{-2u}\leq e^{-u/2}$ yields
\[
  G'''(u)\geq 5-(5+u/2)e^{-u/2}\geq0.
\]
The last inequality follows from $5e^{u/2}\geq5(1+u/2)\geq5+u/2$.
Successive integration from the origin now gives
\[
  G''(u)=\int_0^u G'''(v)\,dv\geq0,\qquad
  G'(u)=\int_0^u G''(v)\,dv\geq0,\qquad
  G(u)=\int_0^u G'(v)\,dv\geq0,
\]
which proves \eqref{app:notes:eq:AhSE-globalsharp}.
\end{proof}

Balancing the residual against the regularization term gives the per-coordinate error bound.

\begin{lemma}[Per-coordinate bound for SE kernel]\label{app:notes:lem:step3-SE}
Let $k$ be the squared-exponential kernel with lengthscale $\ell>0$, and let $m\in\NN_+$ and $\lambda>0$.
Set
\[
  h_\star=\Bigl(\frac35\Bigr)^{1/6}\ell\Bigl(\frac{\lambda}{m}\Bigr)^{1/6},
  \qquad C_1=\frac{3^{2/3}5^{1/3}}4\approx0.889.
\]
Then
\begin{equation}\label{app:notes:eq:step3-peraxis}
  \inf_{h>0}\Bigl(A(h)+\frac{\lambda}{2mh^{2}}\Bigr)
  \leq A(h_\star)+\frac{\lambda}{2mh_\star^2}
  \leq C_1\,\frac{1}{\ell^{2}}\Bigl(\frac{\lambda}{m}\Bigr)^{2/3}.
\end{equation}
\end{lemma}

\begin{proof}
Since $h_\star>0$, the infimum is at most the value at $h_\star$.
Applying \eqref{app:notes:eq:AhSE-globalsharp} at this width and substituting its definition gives
\begin{align*}
  A(h_\star)+\frac{\lambda}{2mh_\star^2}
  &\leq\frac{5}{12\ell^{6}}h_{\star}^{4}+\frac{\lambda}{2m}h_{\star}^{-2} \\
  & =\Bigl(\frac{5}{12}\Bigl(\tfrac{3}{5}\Bigr)^{2/3}+\frac{1}{2}\Bigl(\tfrac{3}{5}\Bigr)^{-1/3}\Bigr)\frac{1}{\ell^{2}}\Bigl(\frac{\lambda}{m}\Bigr)^{2/3} \\
  & =\frac{3^{2/3}5^{1/3}}{4}\,\frac{1}{\ell^{2}}\Bigl(\frac{\lambda}{m}\Bigr)^{2/3}.
\end{align*}
\end{proof}

The per-coordinate bound applies to the full gradient whenever the chosen stencil is feasible.
\begin{proposition}[Constrained error-function bound for the SE kernel]\label{app:notes:prop:errorFuncBoundConstrained-SE}
Let $k$ be the squared-exponential kernel with lengthscale $\ell>0$, and let $m\in\NN_+$ and $\lambda>0$.
With $h_\star$ and $C_1$ as in Lemma~\ref{app:notes:lem:step3-SE}, suppose that $\mathcal U\subseteq\RR^d$ satisfies
\begin{equation} \label{app:notes:eq:errorFuncBoundConstrained-SE:constraintCondition}
    D_d(h_\star)\subseteq\mathcal U.
\end{equation}
Then
\begin{equation}\label{app:notes:eq:E-SE-constrained-md}
  E_{d,\lambda}(2md;\mathcal U)\ \le\ C_1 \,\frac{d}{\ell^{2}}\Bigl(\frac{\lambda}{m}\Bigr)^{2/3}.
\end{equation}
\end{proposition}

\begin{proof}
Condition~\eqref{app:notes:eq:errorFuncBoundConstrained-SE:constraintCondition} makes the central-difference design of half-width $h_\star$ feasible.
Lemma~\ref{lem:central-difference-error-function} sums the coordinate errors, and Lemma~\ref{app:notes:lem:step3-SE} bounds each one:
\[
  E_{d,\lambda}(2md;\mathcal U) \le d\left(A(h_\star)+\frac{\lambda}{2mh_\star^2}\right) \le C_1\frac{d}{\ell^2}\left(\frac{\lambda}{m}\right)^{2/3}.
\]
\end{proof}

Condition~\eqref{app:notes:eq:errorFuncBoundConstrained-SE:constraintCondition} holds whenever $\overline B(0,h_\star)\subseteq\mathcal U$.
The construction uses $m$ queries at each of the $2d$ stencil points, so its batch size is $\batchsize=2md$.
Substituting $m=\batchsize/(2d)$ in \eqref{app:notes:eq:E-SE-constrained-md} gives
\begin{equation}\label{app:notes:eq:E-SE-constrained-M}
  E_{d,\lambda}(\batchsize;\mathcal U)
  \leq\widetilde C_1\frac{d^{5/3}}{\ell^2}\lambda^{2/3}\batchsize^{-2/3},
  \qquad \widetilde C_1=2^{2/3}C_1=\frac{5^{1/3}6^{2/3}}4.
\end{equation}
Both constants are universal, independent of $d,\ell,m$, and $\lambda$.

\begin{corollary}\label{prop:se-two-point-gradient-error}
Let $k$ be the squared-exponential kernel with lengthscale $\ell>0$, and let $m\in\NN_+$ and $\lambda>0$.
With $C_1$ as in Lemma~\ref{app:notes:lem:step3-SE},
\begin{equation}\label{app:notes:eq:E-SE-md}
  E_{d,\lambda}(2md)\leq C_1\frac{d}{\ell^2}\Bigl(\frac{\lambda}{m}\Bigr)^{2/3}.
\end{equation}
For $\batchsize=2md$, the batch-size bound \eqref{app:notes:eq:E-SE-constrained-M} holds with $\mathcal U=\RR^d$.
\end{corollary}

\begin{proof}
Apply Proposition~\ref{app:notes:prop:errorFuncBoundConstrained-SE} with $\mathcal U=\RR^d$.
\end{proof}

\paragraph{Comparison with Wu et al.}
Corollary~\ref{prop:se-two-point-gradient-error} bounds the unconstrained error function of \citet[Lemma~4]{wu2023behavior} for the squared-exponential kernel, improving its batch-size rate from $\batchsize^{-1/2}$ to $\batchsize^{-2/3}$.
Writing $\lambda=\sigma^{2}$ and fixing the lengthscale, in batch size $\batchsize$ their bound reads $E_{d,\sigma^2}(\batchsize)=\mathcal O(\sigma\,d^{3/2}\,\batchsize^{-1/2})$, whereas Corollary~\ref{prop:se-two-point-gradient-error} gives
\[
  E_{d,\lambda}(\batchsize)\ \le\ \frac{5^{1/3}6^{2/3}}{4}\,\frac{d^{5/3}}{\ell^{2}}\,\lambda^{2/3}\,\batchsize^{-2/3} \ =\ \mathcal O\!\bigl(\sigma^{4/3}\,d^{5/3}\,\batchsize^{-2/3}\bigr).
\]
Our bound balances the stencil residual $A(h)=\Theta(h^4)$ against the regularization term $\lambda/(2mh^2)$, giving $h_\star\asymp(\lambda/m)^{1/6}$.
In their proof of Lemma~4, \citet{wu2023behavior} first upper-bound the two-point posterior covariance and then minimize the resulting expression using the Lambert $W$ function.
That upper bound gives the scale $h\asymp(\lambda/m)^{1/4}$ and the rate $\batchsize^{-1/2}$.
The improvement is not uniform: it comes at the price of a marginally larger dimension factor ($d^{5/3}$ versus $d^{3/2}$), and it is specific to smooth kernels.
The corresponding smoothness-dependent comparison for Mat\'ern kernels is given in \appref{app:matern-central-differences}.

\subsubsection{Mat\'ern kernels}
\label{app:matern-central-differences}

Let $s=\norm{x-x'}_2/\ell$.
The Mat\'ern-$\nu$ kernel is
\begin{equation}
    k_\nu(x,x')
    =\frac{2^{1-\nu}}{\Gamma(\nu)}
    (\sqrt{2\nu}\,s)^\nu K_\nu(\sqrt{2\nu}\,s),
    \label{eq:matern_kernel}
\end{equation}
where $K_\nu$ is the modified Bessel function of the second kind.
We first compute the central-difference residual for Mat\'ern-$5/2$, whose profile has an elementary expression.
The general expansion then gives the local residual bound used to prove \cref{prop:matern-gradient-error}.

\begin{lemma}[Exact leading order for the Mat\'ern-$5/2$ kernel]\label{app:notes:lem:matern52}
Let $k$ be the Mat\'ern-$\nu$ kernel with $\nu=\tfrac52$ and lengthscale $\ell>0$, whose radial profile in the Euclidean distance $t$ is
\[
  \Phi(t)=\Bigl(1+\frac{\sqrt5\,t}{\ell}+\frac{5\,t^{2}}{3\ell^{2}}\Bigr)\, e^{-\sqrt5\,t/\ell}.
\]
\begin{enumerate}
    \item[(i)] It holds that $a=-\Phi''(0)=\tfrac{5}{3}\,\ell^{-2}$.
    \item[(ii)] The quantity $A(h)$ of \eqref{eq:central_difference_residual} is given by
    \begin{equation}\label{app:notes:eq:A52-exact}
      A(h)=\frac{5}{3\ell^{2}}
           -\frac{10(\ell+\sqrt5\,h)}{3\ell^{3}}\,e^{-\sqrt5\,h/\ell}
           +\frac{1-\bigl(1+\tfrac{2\sqrt5\,h}{\ell}+\tfrac{20\,h^{2}}{3\ell^{2}}\bigr)e^{-2\sqrt5\,h/\ell}}{2h^{2}}.
    \end{equation}
    \item[(iii)] For $h\to0^{+}$ we have
    \begin{equation}\label{app:notes:eq:A52-taylor}
      A(h)=\frac{10\sqrt5}{3\,\ell^{5}}\,h^{3}-\frac{625}{36\,\ell^{6}}\,h^{4}+O(h^{5}).
    \end{equation}
    In particular $A(h)=\Theta(h^{3})$, i.e.\ $\alpha_{5/2}=3=2\nu-2$ (the smoothness cap).
    \item[(iv)] There is $h_0>0$ with $A(h)\le \tfrac{10\sqrt5}{3\ell^{5}}\,h^{3}$ for all $0<h\le h_0$.
\end{enumerate}
\end{lemma}

\begin{proof}
\emph{Parts (i) and (ii).}
We first separate the lengthscale from the kernel profile.
Set $c=\sqrt5/\ell$ and write $\Phi(t)=\phi(ct)$, where $\phi(z)=(1+z+z^2/3)e^{-z}$.
Direct differentiation gives
\[
    \phi'(z)=-\frac{z+z^2}{3}e^{-z},\qquad
    \phi''(0)=-\frac13.
\]
The chain rule therefore yields $a=-c^2\phi''(0)=c^2/3=5/(3\ell^2)$, proving (i).
For the two remaining terms of the residual, the same substitution gives
\[
    \frac{2\Phi'(h)}h=-\frac{2c^2}{3}(1+ch)e^{-ch},
    \qquad
    \Phi(2h)=\left(1+2ch+\frac{4c^2h^2}{3}\right)e^{-2ch}.
\]
Inserting these expressions into \eqref{eq:central_difference_residual} and replacing $c$ by $\sqrt5/\ell$ proves \eqref{app:notes:eq:A52-exact}.

\emph{Part (iii).}
To identify the leading residual terms, we expand $\phi$ before applying the central-difference formula.
Its convergent Taylor series gives
\[
    \phi(z)=1-\frac{z^2}{6}+\frac{z^4}{24}
    -\frac{z^5}{45}+\frac{z^6}{144}+R(z).
\]
The remainder is $z^7$ times a function analytic near zero, so $R(z)=O(z^7)$ and $R'(z)=O(z^6)$.
We need the derivative estimate because the residual contains $\phi'$.
With $z=ch$, the residual is
\[
    A(h)=c^2\left(-\phi''(0)+\frac{2\phi'(z)}z
    +\frac{1-\phi(2z)}{2z^2}\right).
\]
We now collect the contributions to the expression in parentheses.
The constant term cancels against $\phi(0)=1$, and the quadratic term contributes $1/3-2/3+1/3=0$.
For a term $a_pz^p$ with $p>2$, the second derivative at zero vanishes, and the other two terms contribute
\[
    \frac{2pa_pz^{p-1}}z-\frac{a_p(2z)^p}{2z^2}
    =a_p(2p-2^{p-1})z^{p-2}.
\]
The quartic term therefore cancels as well, since $2\cdot4-2^3=0$.
The first surviving terms are those of degree five and six:
\[
\begin{aligned}
    -\frac1{45}(2\cdot5-2^4)z^3&=\frac{2}{15}z^3,\\
    \frac1{144}(2\cdot6-2^5)z^4&=-\frac{5}{36}z^4.
\end{aligned}
\]
Finally, $R(0)=R''(0)=0$, and the remainder contributes
\[
    \frac{2R'(z)}z-\frac{R(2z)}{2z^2}=O(z^5).
\]
Consequently,
\[
    A(h)=c^2\left(\frac{2}{15}z^3-\frac{5}{36}z^4+O(z^5)\right),
\]
where $z=ch$.
The cubic and quartic coefficients in $h$ are thus $2c^5/15=10\sqrt5/(3\ell^5)$ and $-5c^6/36=-625/(36\ell^6)$, respectively, giving \eqref{app:notes:eq:A52-taylor}.
The positive cubic coefficient gives $A(h)=\Theta(h^3)$.

\emph{Part (iv).}
The negative quartic term makes the leading cubic term an upper bound for sufficiently small $h$.
Indeed, \eqref{app:notes:eq:A52-taylor} gives constants $C,h_1>0$ such that
\[
    A(h)\leq\frac{10\sqrt5}{3\ell^5}h^3
    -\frac{625}{36\ell^6}h^4+Ch^5
    \qquad(0<h\leq h_1).
\]
Choose $h_0\in(0,h_1]$ so that $Ch_0\leq625/(72\ell^6)$.
For $0<h\leq h_0$, the remainder is then at most half the magnitude of the negative quartic term, and hence
\[
    A(h)\leq\frac{10\sqrt5}{3\ell^5}h^3
    -\frac{625}{72\ell^6}h^4
    \leq\frac{10\sqrt5}{3\ell^5}h^3.
\]
\end{proof}

The same cancellations determine the residual order for general noninteger smoothness.
We write
\[
    M_\nu(t):=\frac{2^{1-\nu}}{\Gamma(\nu)}
    (\sqrt{2\nu}\,t)^\nu K_\nu(\sqrt{2\nu}\,t)
    \quad(t>0),\qquad M_\nu(0):=1,
\]
for the unit-lengthscale profile, so that $\Phi(t)=M_\nu(t/\ell)$.

\begin{lemma}
\label{lem:matern-profile-regularity}
Let $\nu>1$ with $\nu\notin\mathbb Z$.
The even extension of $M_\nu$ is twice continuously differentiable and satisfies
\[
    M_\nu'(0)=0,\qquad -M_\nu''(0)=\frac{\nu}{\nu-1}.
\]
\end{lemma}

\begin{proof}
We use the Bessel-series representation to identify the quadratic term of the profile and control the first two derivatives of its remainder.
For noninteger $\nu$, the Bessel connection formula and power series \cite[Equations~(10.27.4) and~(10.25.2)]{DLMF} give
\[
    K_\nu(z)=\frac{\pi}{2\sin(\pi\nu)}\bigl(I_{-\nu}(z)-I_\nu(z)\bigr),
    \qquad
    I_\mu(z)=\sum_{j\geq0}\frac{(z/2)^{2j+\mu}}{j!\,\Gamma(j+\mu+1)}.
\]
Substituting $z=\sqrt{2\nu}\,t$ into the definition of $M_\nu$ and using Euler's reflection formula $\Gamma(\nu)\Gamma(1-\nu)=\pi/\sin(\pi\nu)$ yields
\begin{equation}
    M_\nu(t)=\sum_{j\geq0}\frac{(\nu/2)^j t^{2j}}{j!\,(1-\nu)_j}
    +B_\nu t^{2\nu}\sum_{j\geq0}\frac{(\nu/2)^j t^{2j}}{j!\,(\nu+1)_j},
    \label{app:notes:eq:matern-split}
\end{equation}
where $(a)_j=\prod_{i=0}^{j-1}(a+i)$, $(a)_0=1$, and
\[
    B_\nu=-\left(\frac\nu2\right)^\nu
    \frac{\Gamma(1-\nu)}{\Gamma(\nu+1)}.
\]
Both power series in $t^2$ converge near zero.
The first series is analytic in $t^2$.
The second contribution is $t^{2\nu}$ times another analytic function of $t^2$.
We refer to these as the analytic and nonanalytic branches, respectively.

The constant and quadratic terms of the analytic branch give
\[
    M_\nu(t)=1-\frac{\nu}{2(\nu-1)}t^2+R_\nu(t).
\]
The remaining analytic terms start at degree four, while the nonanalytic branch starts at degree $2\nu$.
Thus $R_\nu(t)=t^4P_\nu(t^2)+t^{2\nu}Q_\nu(t^2)$ for functions $P_\nu,Q_\nu$ analytic near zero.
These functions and their first two derivatives are bounded on a sufficiently small closed neighborhood of zero.
The product and chain rules therefore give
\[
    R_\nu^{(j)}(t)=O(t^{4-j})+O(t^{2\nu-j}),
    \qquad j=0,1,2.
\]
Since $2\nu>2$, these estimates imply $R_\nu(t)=o(t^2)$, $R_\nu'(t)=o(t)$, and $R_\nu''(t)=o(1)$.
In particular, as $t\downarrow0$,
\[
\begin{aligned}
    M_\nu(t)&=1-\frac{\nu}{2(\nu-1)}t^2+o(t^2),\\
    M_\nu'(t)&=-\frac{\nu}{\nu-1}t+o(t),\\
    M_\nu''(t)&=-\frac{\nu}{\nu-1}+o(1).
\end{aligned}
\]
The even extension is consequently twice continuously differentiable at zero with the stated derivatives.
Away from zero, smoothness follows from the Bessel formula.
\end{proof}

For $s>0$, define the unit-lengthscale central-difference residual by
\[
    \bar A(s):=-M_\nu''(0)+\frac{2M_\nu'(s)}s
    +\frac{1-M_\nu(2s)}{2s^2}.
\]
We next compute its expansion at zero.

\begin{lemma}
\label{lem:matern-residual-expansion}
Let $\nu>1$ with $\nu\notin\mathbb Z$, and set
\[
\begin{aligned}
    B_\nu&=-\left(\frac\nu2\right)^\nu
    \frac{\Gamma(1-\nu)}{\Gamma(\nu+1)},\\
    C_\nu^{\mathrm{na}}&=\frac{8\nu-4^\nu}{2}B_\nu,
    \qquad
    C_\nu^{\mathrm{an}}=\frac{5\nu^3}{12(\nu-1)(\nu-2)(\nu-3)}.
\end{aligned}
\]
As $s\downarrow0$,
\begin{equation}
    \bar A(s)=C_\nu^{\mathrm{na}}s^{2\nu-2}
    +C_\nu^{\mathrm{an}}s^4+O(s^{2\nu})+O(s^6),
    \label{app:notes:eq:matern-bar-expansion}
\end{equation}
with implied constants depending only on $\nu$.
The coefficients satisfy $C_\nu^{\mathrm{na}}>0$ for $1<\nu<3$ and $C_\nu^{\mathrm{an}}>0$ for $\nu>3$.
\end{lemma}

\begin{proof}
We apply the radial stencil to the analytic and nonanalytic branches in \eqref{app:notes:eq:matern-split}.
Keeping the analytic terms through degree six and the first nonanalytic term gives
\[
\begin{aligned}
    M_\nu(t)&=1+a_2t^2+a_4t^4+a_6t^6+B_\nu t^{2\nu}+R_\nu(t),\\
    a_2&=-\frac\nu{2(\nu-1)},\qquad
    a_4=\frac{\nu^2}{8(\nu-1)(\nu-2)},\qquad
    a_6=-\frac{\nu^3}{48(\nu-1)(\nu-2)(\nu-3)}.
\end{aligned}
\]
The first omitted analytic term has degree eight, while the first omitted nonanalytic term has degree $2\nu+2$.
The remainder here therefore has the form
\[
    R_\nu(t)=t^8P_\nu(t^2)+t^{2\nu+2}Q_\nu(t^2),
\]
where $P_\nu$ and $Q_\nu$ are analytic near zero.
As in the proof of \cref{lem:matern-profile-regularity}, boundedness of these analytic factors and their derivatives gives
\[
    R_\nu^{(j)}(t)=O(t^{8-j})+O(t^{2\nu+2-j}),
    \qquad j=0,1,2,
\]
with implied constants depending only on $\nu$.

\emph{Action of the stencil on the leading terms.}
To compute the residual, write $\bar A(s)=\mathcal T_s[M_\nu]$, where
\[
    \mathcal T_s[f]:=-f''(0)+\frac{2f'(s)}s
    +\frac{f(0)-f(2s)}{2s^2}.
\]
The operator annihilates constants.
For a quadratic monomial $a_2t^2$, its three terms give $-2a_2+4a_2-2a_2=0$.
For a monomial $f(t)=a_pt^p$ with $p>2$,
\[
    \mathcal T_s[f]
    =\frac{2pa_ps^{p-1}}s-\frac{a_p(2s)^p}{2s^2}
    =a_p(2p-2^{p-1})s^{p-2}.
\]
Thus the quartic term also cancels, since $2\cdot4-2^3=0$.
The first surviving analytic contribution comes from the sixth-degree term:
\[
    \mathcal T_s[a_6t^6]=-20a_6s^4
    =\frac{5\nu^3}{12(\nu-1)(\nu-2)(\nu-3)}s^4
    =C_\nu^{\mathrm{an}}s^4.
\]
For the leading nonanalytic term, the same monomial calculation gives
\[
    \mathcal T_s[B_\nu t^{2\nu}]
    =B_\nu(4\nu-2^{2\nu-1})s^{2\nu-2}
    =C_\nu^{\mathrm{na}}s^{2\nu-2}.
\]
The two possible leading orders are therefore $s^4$ and $s^{2\nu-2}$.

\emph{Control of the remainder.}
We next check that applying the stencil to the remainder produces only higher-order terms.
The remainder estimates above give $R_\nu(0)=R_\nu''(0)=0$ and
\[
    \frac{2R_\nu'(s)}s=O(s^6)+O(s^{2\nu}),
    \qquad
    \frac{R_\nu(2s)}{2s^2}=O(s^6)+O(s^{2\nu}).
\]
For the second estimate, replacing $s$ by $2s$ changes only the constants, and we take $s$ small enough that both arguments lie in the expansion neighborhood.
Consequently,
\[
    \mathcal T_s[R_\nu]=\frac{2R_\nu'(s)}s-\frac{R_\nu(2s)}{2s^2}
    =O(s^6)+O(s^{2\nu}).
\]
Combining this estimate with the two leading contributions proves \eqref{app:notes:eq:matern-bar-expansion}.

\emph{Coefficient signs.}
For $1<\nu<3$, we determine the signs of the two factors of $C_\nu^{\mathrm{na}}$.
Set $q(\nu)=\nu\log4-\log(8\nu)$.
For $\nu>1$,
\[
    q'(\nu)=\log4-\frac1\nu>0,\qquad q(2)=0.
\]
Hence $8\nu-4^\nu$ is positive on $(1,2)$ and negative on $(2,3)$.
For the gamma factor, use
\[
    \Gamma(1-\nu)=\frac{\Gamma(3-\nu)}{(1-\nu)(2-\nu)}.
\]
The numerator is positive for $1<\nu<3$, while the denominator is negative on $(1,2)$ and positive on $(2,3)$.
The minus sign in the definition of $B_\nu$ therefore makes $B_\nu$ positive on $(1,2)$ and negative on $(2,3)$.
Both factors of $C_\nu^{\mathrm{na}}=(8\nu-4^\nu)B_\nu/2$ have the same sign, so $C_\nu^{\mathrm{na}}>0$.
For $\nu>3$, every factor in the displayed expression for $C_\nu^{\mathrm{an}}$ is positive.
\end{proof}

The expansion gives the following leading asymptotics and local upper bound for the residual at lengthscale $\ell$.
\begin{corollary}
\label{cor:matern-local-residual-bound}
Let $k$ be the Mat\'ern-$\nu$ kernel with $\nu>1$, $\nu\notin\mathbb Z$, and lengthscale $\ell>0$, and let $A(h)$ be its residual in \eqref{eq:central_difference_residual}.
Set $\alpha_\nu=\min\{4,2\nu-2\}$, and let $C_\nu^{\mathrm{na}}$ and $C_\nu^{\mathrm{an}}$ be the coefficients in \cref{lem:matern-residual-expansion}.
\begin{enumerate}
    \item[(i)] As $h\downarrow0$,
    \[
        A(h)\sim
        \begin{cases}
            \displaystyle\frac{C_\nu^{\mathrm{na}}}{\ell^2}
            \left(\frac h\ell\right)^{2\nu-2},&1<\nu<3,\\[6pt]
            \displaystyle\frac{C_\nu^{\mathrm{an}}}{\ell^2}
            \left(\frac h\ell\right)^4,&\nu>3.
        \end{cases}
    \]
    \item[(ii)] There exist $\bar C_\nu,s_0>0$, depending only on $\nu$, such that
    \begin{equation}
        A(h)\leq\frac{\bar C_\nu}{\ell^2}
        \left(\frac h\ell\right)^{\alpha_\nu}
        \qquad(0<h\leq\ell s_0).
        \label{app:notes:eq:matern-smallh}
    \end{equation}
\end{enumerate}
\end{corollary}

\begin{proof}
\emph{Part (i).}
We first identify the leading term of the unit-lengthscale residual.
For $1<\nu<3$, we have $2\nu-2<4$, and all other powers in \eqref{app:notes:eq:matern-bar-expansion} are strictly larger than $2\nu-2$.
Since $C_\nu^{\mathrm{na}}>0$ by \cref{lem:matern-residual-expansion}, it follows that
\[
    \bar A(s)=C_\nu^{\mathrm{na}}s^{2\nu-2}
    +o(s^{2\nu-2})\sim C_\nu^{\mathrm{na}}s^{2\nu-2}.
\]
For $\nu>3$, we have $4<2\nu-2$, and the remainder terms also have powers greater than four.
The same lemma gives $C_\nu^{\mathrm{an}}>0$, so
\[
    \bar A(s)=C_\nu^{\mathrm{an}}s^4+o(s^4)
    \sim C_\nu^{\mathrm{an}}s^4.
\]
To restore the lengthscale, substitute $\Phi(t)=M_\nu(t/\ell)$ into \eqref{eq:central_difference_residual}.
The derivatives contribute $\Phi'(h)=\ell^{-1}M_\nu'(h/\ell)$ and $\Phi''(0)=\ell^{-2}M_\nu''(0)$.
Each residual term therefore has the same factor $\ell^{-2}$, giving
\[
    A(h)=\ell^{-2}\bar A(h/\ell).
\]
Substituting the leading asymptotics above proves (i).
In particular, $A(h)=\Theta\bigl(\ell^{-(2+\alpha_\nu)}h^{\alpha_\nu}\bigr)$.

\emph{Part (ii).}
In both regimes, the ratio $\bar A(s)/s^{\alpha_\nu}$ tends to a finite positive coefficient depending only on $\nu$.
There are therefore constants $\bar C_\nu,s_0>0$, depending only on $\nu$, such that $\bar A(s)\leq\bar C_\nu s^{\alpha_\nu}$ for $0<s\leq s_0$.
For $0<h\leq\ell s_0$, we have $0<h/\ell\leq s_0$, and hence
\[
    A(h)=\ell^{-2}\bar A(h/\ell)
    \leq\frac{\bar C_\nu}{\ell^2}
    \left(\frac h\ell\right)^{\alpha_\nu}.
\]
\end{proof}

\begin{lemma}
\label{lem:matern-global-residual-bound}
Let $k$ and $A$ be as in \cref{cor:matern-local-residual-bound}.
With $c_\nu=4\nu/(\nu-1)$, we have
\[
    A(h)\leq c_\nu\ell^{-2}\qquad(h>0).
\]
\end{lemma}
\begin{proof}
Fix $h>0$ and a coordinate $i$, and set $a=-\Phi''(0)=\nu/((\nu-1)\ell^2)$ by \cref{lem:matern-profile-regularity}.
By derivative reproduction and stationarity, for every $f\in\rkhs$ and $z\in\RR^d$,
\[
    |\partial_i f(z)|\leq\sqrt a\,\|f\|_k.
\]
Apply the mean-value theorem to $t\mapsto f(te_i)$ on $[-h,h]$.
For the central-difference representer $q_{i,h}$ in \eqref{app:notes:eq:qdef}, this gives
\[
    |\langle f,q_{i,h}\rangle_k|
    =\left|\frac{f(he_i)-f(-he_i)}{2h}\right|
    \leq\sqrt a\,\|f\|_k.
\]
Taking $f=q_{i,h}$ yields $\|q_{i,h}\|_k^2\leq\sqrt a\,\|q_{i,h}\|_k$, and hence $\|q_{i,h}\|_k\leq\sqrt a$.
Since $\|\psi_i\|_k=\sqrt a$, the residual identity \eqref{app:notes:eq:Aexact} and the triangle inequality give
\[
    A(h)=\|\psi_i-q_{i,h}\|_k^2
    \leq\bigl(\|\psi_i\|_k+\|q_{i,h}\|_k\bigr)^2
    \leq4a=c_\nu\ell^{-2}.
\]
\end{proof}

\begin{remark}[Consistency and the integer cases]\label{app:notes:rem:matern-consistency}
The half-integer Mat\'ern kernels used in practice ($\nu=\tfrac32,\tfrac52,\tfrac72,\dots$) are covered by \cref{lem:matern-residual-expansion,cor:matern-local-residual-bound}.
For $\nu=\tfrac52$, the coefficients $C^{\mathrm{na}}_{5/2}=10\sqrt5/3$ and $C^{\mathrm{an}}_{5/2}=-625/36$ agree with the independent calculation in \cref{app:notes:lem:matern52}.
As $\nu\to\infty$, $C^{\mathrm{an}}_\nu\to5/12$, agreeing with the quartic coefficient in the squared-exponential bound \eqref{app:notes:eq:AhSE-globalsharp}.
The integer cases require the integer-order expansion of $K_\nu$, which contains logarithmic terms.
Numerical calculations indicate order $s^2$ without a logarithmic factor at $\nu=2$, consistent with the removable limit $\lim_{\nu\to2}C^{\mathrm{na}}_\nu=8\log2-2$, and order $s^4\log(1/s)$ at $\nu=3$, where the smoothness and stencil orders coincide.
The integer cases are not covered by the results above.
\end{remark}

\paragraph{Balancing the residual and regularization}
The local residual estimate gives a power rate when the regularization-to-replication ratio is small.
The global bound extends this rate to every positive ratio.
Throughout the following results, let $\bar C_\nu,s_0$ and $c_\nu$ be the constants from \cref{cor:matern-local-residual-bound,lem:matern-global-residual-bound}, and write
\[
    \alpha_\nu=\min\{4,2\nu-2\},\qquad
    \rho_\nu=\frac{\alpha_\nu}{\alpha_\nu+2},\qquad
    \delta_\nu=\min\{s_0,1\}.
\]
Define the constant
\[
    C_1=\max\left\{
    \bar C_\nu\delta_\nu^{\alpha_\nu}+\frac1{2\delta_\nu^2},
    c_\nu+\frac12\right\}.
\]

\begin{proposition}
\label{prop:matern-balanced-residual}
Let $k$ be the Mat\'ern-$\nu$ kernel with $\nu>1$, $\nu\notin\mathbb Z$, and lengthscale $\ell>0$.
For every $m\in\NN_+$ and $\lambda>0$,
\[
    \inf_{h>0}\left(A(h)+\frac{\lambda}{2mh^2}\right)
    \leq\frac{C_1}{\ell^2}\left(\frac\lambda m\right)^{\rho_\nu}.
\]
\end{proposition}
\begin{proof}
Put $q=\lambda/m$ and write $h=\ell s$.
For $0<q\leq1$, choose $s=\delta_\nu q^{1/(\alpha_\nu+2)}$.
This choice balances the powers in the residual and regularization terms, and $s\leq\delta_\nu\leq s_0$ ensures that the local bound applies.
Consequently,
\[
\begin{aligned}
    A(\ell s)+\frac{q}{2\ell^2s^2}
    &\leq\frac1{\ell^2}\left(\bar C_\nu s^{\alpha_\nu}+\frac q{2s^2}\right)\\
    &=\frac1{\ell^2}\left(\bar C_\nu\delta_\nu^{\alpha_\nu}
      +\frac1{2\delta_\nu^2}\right)q^{\rho_\nu}.
\end{aligned}
\]
For $q>1$, choose $s=\sqrt q$ instead.
The regularization term is then $1/(2\ell^2)$, while \cref{lem:matern-global-residual-bound} bounds the residual independently of $s$.
Since $q^{\rho_\nu}\geq1$, we obtain
\[
    A(\ell\sqrt q)+\frac{q}{2\ell^2q}
    \leq\frac1{\ell^2}\left(c_\nu+\frac12\right)
    \leq\frac1{\ell^2}\left(c_\nu+\frac12\right)q^{\rho_\nu}.
\]
In each case an admissible width attains the claimed upper bound, and taking the infimum proves the result.
\end{proof}

\begin{corollary}
\label{cor:matern-unconstrained-rate}
For the kernel in \cref{prop:matern-balanced-residual}, every $m\in\NN_+$ and $\lambda>0$ satisfy
\[
    E_{d,\lambda}(2md;\RR^d)
    \leq\frac{C_1d}{\ell^2}\left(\frac\lambda m\right)^{\rho_\nu}.
\]
\end{corollary}
\begin{proof}
The regularity in \cref{lem:matern-profile-regularity} allows us to apply \cref{app:notes:cor:twoPointUnconstrained}.
Combining it with \cref{prop:matern-balanced-residual} gives
\[
    E_{d,\lambda}(2md;\RR^d)
    \leq d\inf_{h>0}\left(A(h)+\frac{\lambda}{2mh^2}\right)
    \leq\frac{C_1d}{\ell^2}\left(\frac\lambda m\right)^{\rho_\nu}.
\]
\end{proof}
For $\batchsize=2md$, this is the evaluation-budget bound with constant $2^{\rho_\nu}C_1$ multiplying $\ell^{-2}d^{1+\rho_\nu}\lambda^{\rho_\nu}\batchsize^{-\rho_\nu}$.
For an arbitrary integer $\batchsize\geq2d$, take $m=\lfloor\batchsize/(2d)\rfloor\geq\batchsize/(4d)$ and pad the design using \cref{lem:error-function-padding}.
The same bound then holds with constant $4^{\rho_\nu}C_1$.

\paragraph{Feasible stencils}
On a constrained domain, the width must also keep the query points feasible.
We use the prescribed width below for every ratio $\lambda/m$, with a constant that accounts for both the local and global residual bounds.
Set
\[
    C_3=\max\{\bar C_\nu\delta_\nu^{\alpha_\nu},c_\nu\}
    +\frac1{2\delta_\nu^2}.
\]
\begin{proposition}
\label{prop:matern-feasible-all-ratios}
Let $k$ be as in \cref{prop:matern-balanced-residual}, let $m\in\NN_+$ and $\lambda>0$, and put
\[
    h_\star=\delta_\nu\ell\left(\frac\lambda m\right)^{1/(\alpha_\nu+2)}.
\]
If $D_d(h_\star)\subseteq\mathcal U\subseteq\RR^d$, then
\[
    E_{d,\lambda}(2md;\mathcal U)
    \leq\frac{C_3d}{\ell^2}\left(\frac\lambda m\right)^{\rho_\nu}.
\]
\end{proposition}
\begin{proof}
Write $q=\lambda/m$ and $s_\star=h_\star/\ell=\delta_\nu q^{1/(\alpha_\nu+2)}$.
The feasibility assumption and \cref{lem:central-difference-error-function} give
\[
    E_{d,\lambda}(2md;\mathcal U)
    \leq d\left(A(h_\star)+\frac{\lambda}{2mh_\star^2}\right).
\]
At this width, the regularization term has the same power of $q$ for every $q>0$:
\[
    \frac{\lambda}{2mh_\star^2}
    =\frac{q^{1-2/(\alpha_\nu+2)}}{2\ell^2\delta_\nu^2}
    =\frac{q^{\rho_\nu}}{2\ell^2\delta_\nu^2}.
\]
It remains to bound the residual.
If $q\leq1$, then $s_\star\leq s_0$, so \cref{cor:matern-local-residual-bound} yields
\[
    A(h_\star)\leq\frac{\bar C_\nu}{\ell^2}s_\star^{\alpha_\nu}
    =\frac{\bar C_\nu\delta_\nu^{\alpha_\nu}}{\ell^2}q^{\rho_\nu}.
\]
If $q>1$, \cref{lem:matern-global-residual-bound} instead gives
\[
    A(h_\star)\leq\frac{c_\nu}{\ell^2}
    \leq\frac{c_\nu}{\ell^2}q^{\rho_\nu}.
\]
The maximum of these two constants bounds the residual in both cases.
Adding the regularization term proves the claim with $C_3$.
\end{proof}

\begin{corollary}
\label{cor:matern-feasible-small-ratio}
Under the hypotheses of \cref{prop:matern-feasible-all-ratios}, if $\lambda\leq m$, then
\[
    E_{d,\lambda}(2md;\mathcal U)
    \leq\frac{C_1d}{\ell^2}\left(\frac\lambda m\right)^{\rho_\nu}.
\]
\end{corollary}
\begin{proof}
Only the local case of the preceding proof is needed.
Its residual and regularization constants sum to $\bar C_\nu\delta_\nu^{\alpha_\nu}+1/(2\delta_\nu^2)\leq C_1$.
\end{proof}

\paragraph{The error-function bound on a ball}
The feasible-stencil result applies once the batch contains enough replications to place the prescribed width inside the ball.
\maternGradientError*
\begin{proof}
Choose
\[
    m=\left\lfloor\frac{\batchsize}{2d}\right\rfloor.
\]
For $\batchsize\geq b_{\min}$, we have $\batchsize\geq4d$ and therefore
\[
    m\geq\frac{\batchsize}{2d}-1
    \geq\frac{\batchsize}{4d}\geq1.
\]
The other term in the threshold, together with $\delta_\nu\leq1$, ensures that
\[
    m\geq\lambda\left(\frac{\ell}{r}\right)^{\alpha_\nu+2},
    \qquad
    h_\star=\delta_\nu\ell(\lambda/m)^{1/(\alpha_\nu+2)}\leq\delta_\nu r\leq r.
\]
Thus $D_d(h_\star)\subseteq\overline B_r$, and \cref{prop:matern-feasible-all-ratios} applies to the $2md$ stencil queries.
We add $\batchsize-2md$ queries at the origin to reach the prescribed batch size.
By \cref{lem:error-function-padding}, these additional queries cannot increase the error function.
Consequently,
\[
\begin{aligned}
    E_{d,\lambda}(\batchsize;\overline B_r)
    &\leq\frac{C_3d}{\ell^2}\left(\frac\lambda m\right)^{\rho_\nu}\\
    &\leq\frac{C_3d}{\ell^2}\left(\frac{4d\lambda}{\batchsize}\right)^{\rho_\nu}\\
    &=4^{\rho_\nu}C_3\frac{d^{1+\rho_\nu}}{\ell^2}
      \lambda^{\rho_\nu}\batchsize^{-\rho_\nu}.
\end{aligned}
\]
One may therefore take $C_\nu=4^{\rho_\nu}C_3$, which depends only on $\nu$.
\end{proof}

\begin{corollary}
\label{cor:matern-constrained-gradient-error}
Let $k,\nu,\ell,r,\lambda,C_\nu,b_{\min}$ be as in \cref{prop:matern-gradient-error}.
If $D_d(r)\subseteq\mathcal U\subseteq\RR^d$ and $\batchsize\geq b_{\min}$, then
\[
    E_{d,\lambda}(\batchsize;\mathcal U)
    \leq\frac{C_\nu}{\ell^2}
    d^{1+\rho_\nu}\lambda^{\rho_\nu}\batchsize^{-\rho_\nu}.
\]
\end{corollary}
\begin{proof}
The design in the proof of \cref{prop:matern-gradient-error} has nodes $\pm h_\star e_i$ with $h_\star\leq r$ and padding points at zero.
All these points lie in $D_d(r)\subseteq\mathcal U$, and the same variance bound applies.
\end{proof}

\paragraph{Comparison with Wu et al.}
For the Mat\'ern-$5/2$ kernel, \citet[Lemma~5]{wu2023behavior} prove the bound $\mathcal O(\sigma d^{3/2}\batchsize^{-1/2})$.
With $\lambda=\sigma^2$ and fixed lengthscale, \cref{prop:matern-gradient-error} gives $\mathcal O(\sigma^{6/5}d^{8/5}\batchsize^{-3/5})$.
Thus, for fixed $d$ and $\sigma>0$, the batch-size exponent improves from $1/2$ to $3/5$, with dimension factor $d^{8/5}$ in place of $d^{3/2}$.
More generally, our noninteger Mat\'ern bound has exponent $\rho_\nu>1/2$ for $\nu>2$, with $\rho_{7/2}=2/3$.
For $1<\nu<2$, it has $\rho_\nu<1/2$, with $\rho_{3/2}=1/3$.
These lower-smoothness kernels lie outside the four-times-continuously-differentiable setting of \citet[Assumption~1]{wu2023behavior}.
The limit $\nu\to2$ gives $\rho_\nu\to1/2$, while the integer case itself requires a separate expansion as discussed in \cref{app:notes:rem:matern-consistency}.

\subsection{High-Order Squared-Exponential Designs}
\label{app:high-order-se}

The squared-exponential kernel is
\begin{equation}
    k_{\mathrm{SE}}(x,x')
    :=\exp\!\left(-\frac{\norm{x-x'}_2^2}{2\ell^2}\right).
    \label{eq:se_kernel}
\end{equation}

The squared-exponential kernel permits derivative approximations of increasing order, improving on the two-point rate in \appref{app:se-central-differences}.
We restrict RKHS functions to coordinate lines, control their complex extensions, and use Chebyshev--Lobatto interpolation to bound the differentiation error.
Replication controls the regularization term, and choosing the interpolation degree yields \cref{prop:se-gradient-error}.
The lower bound in \cref{app:notes:lem:errorFunctionLowerBound-SE} then shows that the resulting batch-size dependence is sharp up to logarithmic factors.

For $d\geq1$ and $\ell>0$, write $k_\ell^{(d)}(x,x')=\exp(-\|x-x'\|^2/(2\ell^2))$ and $k_\ell(t,t')=\exp(-(t-t')^2/(2\ell^2))$ for the ambient and one-dimensional squared-exponential kernels.
Their RKHS norms are denoted by $\|\cdot\|_{k_\ell^{(d)}}$ and $\|\cdot\|_{k_\ell}$.
\paragraph{Restriction and extension}
The standard RKHS restriction theorem implies that restriction cannot increase the RKHS norm.
We record the specialization to coordinate lines for later use.

\begin{proposition}[Restriction to coordinate lines] \label{prop:se-coordinate-restriction}
Let $d\in\NN_+$, $\ell>0$, and fix a coordinate $i\in\{1,\dots,d\}$.
Let $k_\ell^{(d)}(x,x')=\exp(-\|x-x'\|^2/(2\ell^2))$ be the SE kernel on $\RR^d$ with RKHS $H_{k_\ell^{(d)}}$ and norm $\|\cdot\|_{k_\ell^{(d)}}$, and let $k_\ell(t,t')=\exp(-(t-t')^2/(2\ell^2))$ be the SE kernel on $\RR$ with RKHS $H_{k_\ell}$ and norm $\|\cdot\|_{k_\ell}$.
If $f\in H_{k_\ell^{(d)}}$ and $u(t):=f(te_i)$, then $u\in H_{k_\ell}$ and
\begin{equation}
\|u\|_{k_\ell}\le\|f\|_{k_\ell^{(d)}}.
\label{eq:appendix_se_coordinate_restriction}
\end{equation}
\end{proposition}

\begin{proof}
Write $\iota\colon\RR\to\RR^d$, $\iota(t):=te_i$, for the embedding of the $i$-th coordinate line, and define the pullback kernel
\begin{equation*}
\kappa(t,t'):=k_\ell^{(d)}\bigl(\iota(t),\iota(t')\bigr)
=\exp\!\Bigl(-\tfrac{\|(t-t')e_i\|^2}{2\ell^2}\Bigr)
=\exp\!\Bigl(-\tfrac{(t-t')^2}{2\ell^2}\Bigr)=k_\ell(t,t'),
\end{equation*}
using $\|e_i\|=1$.
Thus the kernel restricted to the coordinate line, transported to $\RR$ by $\iota$, is exactly the one-dimensional SE kernel $k_\ell$.
The claim is the restriction theorem for this embedding; we give the argument in full.

Consider the linear \emph{restriction map}
\begin{equation*}
T\colon H_{k_\ell^{(d)}}\to\RR^{\RR},\qquad (Tf)(t):=f(\iota(t))=f(te_i),
\end{equation*}
so that $u=Tf$.
For every $t\in\RR$ the point evaluation of $Tf$ is a bounded functional on $H_{k_\ell^{(d)}}$: by the reproducing property,
\begin{equation}
(Tf)(t)=f(te_i)=\bigl\langle f,\,k_\ell^{(d)}(\cdot,te_i)\bigr\rangle_{k_\ell^{(d)}}.
\label{app:notes:eq:reproPoint}
\end{equation}
In particular $\ker T=\{f:f(te_i)=0\ \forall t\}$ is an intersection of kernels of bounded functionals, hence a closed subspace of $H_{k_\ell^{(d)}}$.
Let $M:=(\ker T)^\perp$ and let $P\colon H_{k_\ell^{(d)}}\to M$ be the orthogonal projection.
Since $\ker(T|_M)=M\cap\ker T=\{0\}$, the map $T|_M\colon M\to R:=\operatorname{ran}T$ is a linear bijection.
Equip $R$ with the pushed-forward inner product making $T|_M$ an isometry, i.e.
\begin{equation}
\|g\|_R:=\bigl\|(T|_M)^{-1}g\bigr\|_{k_\ell^{(d)}}
=\min\bigl\{\|f\|_{k_\ell^{(d)}}:Tf=g\bigr\},
\label{app:notes:eq:quotientNorm}
\end{equation}
the minimum being attained at the unique preimage in $M$ (any other preimage differs by an element of $\ker T\perp M$, so has larger norm).
As $M$ is complete and $T|_M$ is an isometric isomorphism, $(R,\|\cdot\|_R)$ is a Hilbert space of real functions on $\RR$.

We now show that $\kappa$ is the reproducing kernel of $(R,\|\cdot\|_R)$.
Fix $t\in\RR$ and set
\begin{equation*}
h_t:=P\,k_\ell^{(d)}(\cdot,te_i)\in M.
\end{equation*}
Because $k_\ell^{(d)}(\cdot,te_i)-h_t\in\ker T$ and $T$ annihilates $\ker T$, we have, for every $s\in\RR$,
\begin{equation*}
(Th_t)(s)=\bigl(T\,k_\ell^{(d)}(\cdot,te_i)\bigr)(s)=k_\ell^{(d)}(se_i,te_i)=\kappa(s,t),
\end{equation*}
so $\kappa(\cdot,t)=Th_t\in R$ with $(T|_M)^{-1}\kappa(\cdot,t)=h_t$.
Take any $g\in R$ and let $f:=(T|_M)^{-1}g\in M$, so $Tf=g$ and $\|g\|_R=\|f\|_{k_\ell^{(d)}}$.
Using the isometry \eqref{app:notes:eq:quotientNorm}, self-adjointness of $P$, $Pf=f$, and finally \eqref{app:notes:eq:reproPoint},
\begin{equation*}
\bigl\langle g,\kappa(\cdot,t)\bigr\rangle_R
=\bigl\langle f,h_t\bigr\rangle_{k_\ell^{(d)}}
=\bigl\langle f,P\,k_\ell^{(d)}(\cdot,te_i)\bigr\rangle_{k_\ell^{(d)}}
=\bigl\langle f,k_\ell^{(d)}(\cdot,te_i)\bigr\rangle_{k_\ell^{(d)}}
=f(te_i)=g(t).
\end{equation*}
Hence $\kappa(\cdot,t)\in R$ and $\langle g,\kappa(\cdot,t)\rangle_R=g(t)$ for all $g\in R$, $t\in\RR$: that is, $\kappa$ is a reproducing kernel for $(R,\|\cdot\|_R)$.
By the uniqueness part of the Moore--Aronszajn theorem, a Hilbert space of functions is determined by its reproducing kernel, so
\begin{equation*}
(R,\|\cdot\|_R)=H_\kappa=H_{k_\ell},\qquad \|\cdot\|_R=\|\cdot\|_{k_\ell}.
\end{equation*}

Finally, $u=Tf\in R=H_{k_\ell}$, and \eqref{app:notes:eq:quotientNorm} gives
\begin{equation*}
\|u\|_{k_\ell}=\|u\|_R=\min\bigl\{\|f'\|_{k_\ell^{(d)}}:Tf'=u\bigr\}\le\|f\|_{k_\ell^{(d)}},
\end{equation*}
which is \eqref{eq:appendix_se_coordinate_restriction}.
\end{proof}
The interpolation estimate also requires control of Gaussian RKHS functions away from the real axis.

\begin{lemma}[Complex evaluation]
\label{lem:se-complex-evaluation}
Every $u\in H_{k_\ell}$ admits a unique entire extension to $\mathbb C$, again denoted by $u$, and for all $z\in\mathbb C$,
\begin{equation}
|u(z)|
\le
\|u\|_{k_\ell}
\exp\!\Bigl(\frac{(\operatorname{Im}z)^2}{\ell^2}\Bigr).
\label{eq:appendix_se_complex_evaluation}
\end{equation}
\end{lemma}

\begin{proof}

Let $\mu_\ell$ be the centred Gaussian probability measure on $\RR$ with variance $\ell^{-2}$.
Its characteristic function gives the spectral representation
\[
k_\ell(t,t') = \int_{\RR} e^{i\omega(t-t')}\,\mathrm d\mu_\ell(\omega).
\]
First consider a finite kernel sum
\[
u_N = \sum_{m=1}^{N} a_m k_\ell(\cdot,t_m), \qquad a_m,t_m\in\RR,
\]
and define
\[
U_N(z) := \sum_{m=1}^{N}a_m \exp\!\Bigl(-\frac{(z-t_m)^2}{2\ell^2}\Bigr).
\]
Then $U_N$ is entire and agrees with $u_N$ on $\RR$.
The spectral representation also gives
\[
U_N(z) = \int_{\RR} \left(\sum_{m=1}^{N}a_m e^{-i\omega t_m}\right) e^{i\omega z} \,\mathrm d\mu_\ell(\omega).
\]
Moreover,
\[
\int_{\RR} \left|\sum_{m=1}^{N}a_m e^{-i\omega t_m}\right|^2 \,\mathrm d\mu_\ell(\omega) = \|u_N\|_{k_\ell}^2,
\]
whereas the Gaussian moment-generating function yields
\[
\int_{\RR}|e^{i\omega z}|^2\,\mathrm d\mu_\ell(\omega) = \exp\!\Bigl(\frac{2(\operatorname{Im}z)^2}{\ell^2}\Bigr).
\]
Cauchy--Schwarz therefore gives
\begin{equation}
|U_N(z)|
\le
\|u_N\|_{k_\ell}
\exp\!\Bigl(\frac{(\operatorname{Im}z)^2}{\ell^2}\Bigr).
\label{app:notes:eq:finiteComplexEvaluation}
\end{equation}

Finite kernel sums are dense in $H_{k_\ell}$.
Choose $u_N\to u$ in $H_{k_\ell}$ and let $U_N$ be the corresponding entire extensions.
Applied to $u_N-u_M$, \eqref{app:notes:eq:finiteComplexEvaluation} shows that $(U_N)_N$ is uniformly Cauchy on every compact subset of $\mathbb C$.
Its locally uniform limit $U$ is entire.
For every $t\in\RR$, continuity of point evaluation gives $U_N(t)=u_N(t)\to u(t)$, and hence $U(t)=u(t)$.
Passing to the limit in \eqref{app:notes:eq:finiteComplexEvaluation} proves \eqref{eq:appendix_se_complex_evaluation}.
Uniqueness follows from the identity theorem.
\end{proof}

\paragraph{Chebyshev polynomials and derivatives}
We relate the error function to derivative approximation by polynomial interpolation.
\begin{proposition}[Chebyshev derivative formula in the SE RKHS] \label{prop:se-chebyshev-derivative}
Fix $\ell,r>0$.
Let
\[
k_\ell(t,t') = \exp\!\Bigl(-\frac{(t-t')^2}{2\ell^2}\Bigr)
\]
on $\RR$, with RKHS $H_{k_\ell}$ and norm $\|\cdot\|_{k_\ell}$.
For $p\in\NN$, $p\ge2$, let
\[
t_j=r\cos(j\pi/p), \qquad j=0,\dots,p,
\]
be the Chebyshev--Lobatto nodes on $[-r,r]$, and let $I_pu$ be the unique polynomial of degree at most $p$ satisfying
\[
I_pu(t_j)=u(t_j), \qquad j=0,\dots,p.
\]
Write the differentiation rule at the origin as
\begin{equation}
(I_pu)'(0) = \sum_{j=0}^{p} w_{j,p}^{(r)}\,u(t_j),
\label{eq:appendix_chebyshev_rule}
\end{equation}
where the weights $w_{j,p}^{(r)}$ depend only on $r,p,j$.
Then there exist constants
\[
A_{\ell,r},\,D_{\ell,r},\,c_{\ell,r}>0
\]
such that for every $p\ge2$,
\begin{align}
\varepsilon_p
:=
\sup_{\|u\|_{k_\ell}\le1}
\bigl|u'(0)-(I_pu)'(0)\bigr|
&\le
A_{\ell,r}
\exp\!\bigl(-c_{\ell,r}\,p\log p\bigr),
\label{eq:appendix_chebyshev_residual}
\\
\sum_{j=0}^{p}
\bigl(w_{j,p}^{(r)}\bigr)^2
&\le
D_{\ell,r}(1+p)^3.
\label{eq:appendix_chebyshev_weights}
\end{align}
\end{proposition}

\begin{proof}
\textbf{Step 1.} We prove \eqref{eq:appendix_chebyshev_weights}.
Set
\[
\delta_j=
\begin{cases}
\tfrac12,&j\in\{0,p\},\\
1,&1\le j\le p-1.
\end{cases}
\]
For data $y_0,\ldots,y_p$, the Chebyshev--Lobatto interpolant on $[-r,r]$ has the discrete Chebyshev expansion
\[
P(rs)=\sum_{k=0}^{p}a_kT_k(s), \qquad a_k=\frac{2\delta_k}{p} \sum_{j=0}^{p}\delta_jy_j\cos\!\left(\frac{kj\pi}{p}\right).
\]
Since $T_k'(0)=k\sin(k\pi/2)$, differentiating at the origin and exchanging the two finite sums gives
\[
 w_{j,p}^{(r)} = \frac{2\delta_j}{pr} \sum_{k=0}^{p} \delta_k\,k\sin\!\left(\frac{k\pi}{2}\right) \cos\!\left(\frac{kj\pi}{p}\right).
\]
Using $0\le\delta_k\le1$ and the elementary bounds for sine and cosine,
\[
\bigl|w_{j,p}^{(r)}\bigr| \le \frac{2}{pr}\sum_{k=0}^{p}k \le \frac{2(p+1)}{r}.
\]
Consequently,
\[
\sum_{j=0}^{p} \bigl(w_{j,p}^{(r)}\bigr)^2 \le \frac{4}{r^2}(p+1)^3,
\]
so \eqref{eq:appendix_chebyshev_weights} holds, for example, with $D_{\ell,r}=4/r^2$.

\textbf{Step 2.} We prove \eqref{eq:appendix_chebyshev_residual}.
Fix \(u\in H_{k_\ell}\) with \(\|u\|_{k_\ell}\le1\), and let \(U\) denote its entire extension from Lemma~\ref{lem:se-complex-evaluation}.
For \(p\ge2\), set
\[
R_p:=r\sqrt{p+1}
\]
and let \(T_p\) be the real part on \(\RR\) of the degree-\(p\) Taylor polynomial of \(U\) at the origin.
Since \(U\) is real-valued on \(\RR\), \(T_p\) is a real polynomial of degree at most \(p\) and
\[
T_p'(0)=u'(0).
\]

Cauchy's estimate on the circle \(|z|=R_p\), followed by summation of the Taylor tail, gives for every \(|t|\le r\)
\begin{equation}
|u(t)-T_p(t)|
\le
M_p
\frac{(r/R_p)^{p+1}}{1-r/R_p},
\qquad
M_p:=\sup_{|z|=R_p}|U(z)|.
\label{app:notes:eq:taylorTail}
\end{equation}
Lemma~\ref{lem:se-complex-evaluation} yields
\[
M_p \le \exp\!\Bigl(\frac{R_p^2}{\ell^2}\Bigr).
\]

The Lobatto rule is exact on polynomials of degree at most \(p\).
Consequently,
\[
u'(0)-(I_pu)'(0) = \sum_{j=0}^{p} w_{j,p}^{(r)} \bigl(T_p(t_j)-u(t_j)\bigr).
\]
The explicit weights above satisfy
\[
|w_{j,p}^{(r)}| \le \frac{2(p+1)}{r}.
\]
Combining this estimate with \eqref{app:notes:eq:taylorTail} gives
\begin{equation}
\varepsilon_p
\le
\frac{2(p+1)^2}{r}
\exp\!\Bigl(\frac{R_p^2}{\ell^2}\Bigr)
\frac{(r/R_p)^{p+1}}{1-r/R_p}.
\label{app:notes:eq:explicitTaylorBound}
\end{equation}

Write \(n:=p+1\) and \(a:=(r/\ell)^2\).
Since \(R_p=r\sqrt n\), equation \eqref{app:notes:eq:explicitTaylorBound} becomes
\[
\varepsilon_p \le \frac{2n^2}{r} \exp(an) \frac{n^{-n/2}}{1-n^{-1/2}}.
\]
For \(n\ge3\), we have \(n^{-1/2}\le3/4\), and hence
\begin{equation}
\varepsilon_p
\le
\frac{8}{r}
\exp\!\left((a+2)n-\frac n2\log n\right).
\label{app:notes:eq:explicitTaylorBound2}
\end{equation}

For \(C,c,x>0\), the elementary inequality \(\log y\le y-1\), applied with \(y=e^{C/c}/x\), gives
\[
Cx-cx\log x \le c e^{C/c}.
\]
Applying this with \(C=a+2\), \(c=3/8\), and \(x=n\), and using \(p\log p\le n\log n\), yields
\[
(a+2)n-\frac n2\log n \le B_{\ell,r}-\frac18 p\log p,
\]
where
\[
B_{\ell,r} := \frac38 \exp\!\left(\frac83\left(\frac{r^2}{\ell^2}+2\right)\right).
\]
Thus \eqref{eq:appendix_chebyshev_residual} holds for every \(p\ge2\) with
\[
c_{\ell,r}:=\frac18, \qquad A_{\ell,r}:= \frac8r e^{B_{\ell,r}}.
\]

\end{proof}

\paragraph{Degree-dependent bound}
Combining the interpolation residual and the regularization term gives a bound with an explicit dependence on the degree.
\begin{proposition}[Global SE derivative design bound]
\label{prop:se-degree-dependent-design}
Let \(d\in\NN_+\), \(\ell,r>0\), and let
\[
k_\ell^{(d)}(x,x') = \exp\!\Bigl(-\frac{\|x-x'\|^2}{2\ell^2}\Bigr)
\]
be the squared-exponential kernel on \(\RR^d\), with RKHS \(H_{k_\ell^{(d)}}\).
For $i=1,\ldots,d$, write
\[
  \psi_i:=\partial_{2,i}k_\ell^{(d)}(\cdot,0) \in H_{k_\ell^{(d)}}.
\]

There exist constants \(A_{\ell,r},D_{\ell,r},c_{\ell,r}>0\) such that for every integer \(p\ge2\), every $\batchsize\in\NN_+$ with
\[
\batchsize\ge 2d(p+1),
\]
and every $\lambda>0$,
\begin{equation}
    E_{d,\lambda}(\batchsize;\overline B_r)
    \le
    dA_{\ell,r}^2
    \exp\!\bigl(-2c_{\ell,r}p\log p\bigr)
    +
    2D_{\ell,r}
    \frac{\lambda}{\batchsize}
    d^2(1+p)^4.
    \label{eq:appendix_se_degree_design}
\end{equation}
\end{proposition}

\begin{proof}
Fix $p\ge2$ and $\batchsize\ge2d(p+1)$.
Let $w_{j,p}^{(r)}$ be the differentiating weights of Proposition~\ref{prop:se-chebyshev-derivative}, and set
\[
  t_j:=r\cos(j\pi/p),\qquad z_{i,j}:=t_je_i\in\overline B_r,
  \qquad i=1,\ldots,d,\quad j=0,\ldots,p.
\]
There are $N:=d(p+1)$ indexed locations.
For coordinate $i$, use the weights $w_{j,p}^{(r)}$ at its own indexed locations and zero weights at the other locations.

We first bound the RKHS residual of this rule.
For every $f\in H_{k_\ell^{(d)}}$ with $\|f\|_{k_\ell^{(d)}}\le1$, Proposition~\ref{prop:se-coordinate-restriction} gives $u(t):=f(te_i)\in H_{k_\ell}$ with $\|u\|_{k_\ell}\le1$.
Since $u'(0)=\partial_i f(0)$ and $u(t_j)=f(t_je_i)$, the reproducing property and \eqref{eq:appendix_chebyshev_residual} imply
\begin{align*}
  \left\|\psi_i-\sum_{j=0}^p w_{j,p}^{(r)}k_\ell^{(d)}(\cdot,z_{i,j})\right\|_{k_\ell^{(d)}}
  &=\sup_{\|f\|_{k_\ell^{(d)}}\le1}
    \left|\partial_i f(0)-\sum_{j=0}^p w_{j,p}^{(r)}f(t_je_i)\right|\\
  &\le A_{\ell,r}\exp(-c_{\ell,r}p\log p).
\end{align*}
The squared coefficient norm is bounded by \eqref{eq:appendix_chebyshev_weights}:
\[
  \sum_{j=0}^p\bigl(w_{j,p}^{(r)}\bigr)^2\le D_{\ell,r}(1+p)^3.
\]

Apply Lemma~\ref{lem:error-function-padding} with $n:=\lfloor\batchsize/N\rfloor$ replications, padding at the origin to obtain a design $Z\in\overline B_r^{\batchsize}$.
Replication preserves the RKHS approximant and divides its squared coefficient norm by $n$.
The padding points have coefficient zero.
The variational identity therefore gives
\begin{equation}
  \sigma_Z^{\partial_i}(0)^2
  \le\left\|\psi_i-\sum_{j=0}^p w_{j,p}^{(r)}k_\ell^{(d)}(\cdot,z_{i,j})\right\|_{k_\ell^{(d)}}^2
  +\frac{\lambda}{n}\sum_{j=0}^p\bigl(w_{j,p}^{(r)}\bigr)^2.
  \label{app:notes:eq:varChoice}
\end{equation}
Since $\batchsize\ge2N$, we have $n\ge\batchsize/(2N)$ and hence $1/n\le2d(p+1)/\batchsize$.
Summing \eqref{app:notes:eq:varChoice} over the coordinates and applying the two bounds above yields
\begin{align*}
  E_{d,\lambda}(\batchsize;\overline B_r)
  &\le\sum_{i=1}^d\sigma_Z^{\partial_i}(0)^2\\
  &\le dA_{\ell,r}^2\exp(-2c_{\ell,r}p\log p)
       +\frac{\lambda d}{n}D_{\ell,r}(1+p)^3\\
  &\le dA_{\ell,r}^2\exp(-2c_{\ell,r}p\log p)
       +2D_{\ell,r}\frac{\lambda}{\batchsize}d^2(1+p)^4.
\end{align*}
\end{proof}

\paragraph{Choosing the interpolation degree}
We choose the interpolation degree so that the first term in \eqref{eq:appendix_se_degree_design} is at most $\lambda/\batchsize$.

\squaredExponentialGradientError*
\begin{proof}
Let $A_{\ell,r},D_{\ell,r},c_{\ell,r}>0$ be the constants of Proposition~\ref{prop:se-degree-dependent-design}, and set
\[
  X:=\frac{d\batchsize}{\lambda},\qquad
  z:=\log(e+X),\qquad
  w:=\log(e^e+X),\qquad G:=\log w.
\]
Then $z,G\ge1$ and $\chi_{\batchsize}=1+z/G$.
Define
\[
  \kappa:=\max\left\{1,\frac{1+\max\{0,\log A_{\ell,r}^2\}}{2c_{\ell,r}}\right\},
  \qquad q:=8\kappa\chi_{\batchsize},\qquad p:=\lceil q\rceil.
\]
We first verify that $p$ is large enough to control the residual, while remaining small enough to satisfy the batch-size condition.
Since $e^e+X\le e^e(e+X)$, we have $w\le e+z$.
Using $\log w\le2\sqrt w$, $z,G,\kappa\ge1$, and $e<3$, we obtain
\[
  \sqrt w\,G\le2w\le2(e+z)\le8\kappa(G+z)=qG.
\]
Thus $q\ge\sqrt w$ and $\log q\ge G/2$.
Since $q\ge8\kappa z/G$ and $p\ge q\ge8$, monotonicity of $u\mapsto u\log u$ on $[1,\infty)$ gives
\[
  p\log p\ge q\log q\ge4\kappa z\ge\kappa z,
  \qquad p+1\le q+2\le10\kappa\chi_{\batchsize}.
\]
By $z\ge1$, $z\ge\log X$, and the definition of $\kappa$,
\[
  \log(A_{\ell,r}^2X)
  \le\bigl(1+\max\{0,\log A_{\ell,r}^2\}\bigr)z
  \le2c_{\ell,r}\kappa z
  \le2c_{\ell,r}p\log p.
\]
Consequently,
\[
  A_{\ell,r}^2\exp(-2c_{\ell,r}p\log p)
  \le\frac1X=\frac{\lambda}{d\batchsize}.
\]

Choose
\[
  C_{\ell,r}:=\max\bigl\{20\kappa,\,1+2D_{\ell,r}(10\kappa)^4\bigr\}.
\]
The assumed lower bound $\batchsize\ge C_{\ell,r}d\chi_{\batchsize}$ implies $\batchsize\ge2d(p+1)$, so Proposition~\ref{prop:se-degree-dependent-design} applies.
Substituting the residual and degree bounds into \eqref{eq:appendix_se_degree_design} gives
\begin{align*}
  E_{d,\lambda}(\batchsize;\overline B_r)
  &\le\frac{\lambda}{\batchsize}
    +2D_{\ell,r}\frac{\lambda d^2}{\batchsize}(p+1)^4\\
  &\le\bigl(1+2D_{\ell,r}(10\kappa)^4\bigr)
    \frac{\lambda d^2}{\batchsize}\chi_{\batchsize}^4\\
  &\le C_{\ell,r}\frac{\lambda d^2}{\batchsize}\chi_{\batchsize}^4,
\end{align*}
where the second inequality uses $d,\chi_{\batchsize}\ge1$.
The constant depends only on $\ell$ and $r$.
\end{proof}

\paragraph{Feasible constraint sets}
\begin{corollary}
\label{cor:se-constrained-gradient-error}
Let $k,\ell,r,\lambda$ be as in \cref{prop:se-gradient-error}, and take $C_{\ell,r}$ as constructed in its proof.
If $\mathcal U\subseteq\RR^d$ contains $D_d(r)$ and $\batchsize\ge C_{\ell,r}d\chi_{\batchsize}$, then
\begin{equation}
    E_{d,\lambda}(\batchsize;\mathcal U)
    \le C_{\ell,r}\frac{\lambda d^2}{\batchsize}\chi_{\batchsize}^4.
    \label{eq:se_constrained_gradient_error_rate}
\end{equation}
\end{corollary}
\begin{proof}
Choose the degree from the proof of \cref{prop:se-gradient-error} and the corresponding replicated design $Z$ from the proof of \cref{prop:se-degree-dependent-design}.
Its nodes and padding points lie in $D_d(r)\subseteq\mathcal U$, so $Z\in\mathcal U^{\batchsize}$.
The same variance calculation gives
\[
    E_{d,\lambda}(\batchsize;\mathcal U)
    \le\sum_{i=1}^d\sigma_Z^{\partial_i}(0)^2
    \le C_{\ell,r}\frac{\lambda d^2}{\batchsize}\chi_{\batchsize}^4.
\]
\end{proof}
Combined with \cref{prop:acquisition-error-function}, \cref{cor:se-constrained-gradient-error} applies at every $x\in\domain$ satisfying $x+D_d(r)\subseteq\domain$.
In particular, $x+\overline B_r\subseteq\domain$ suffices.
For convex $\domain$, the stencil condition is equivalent to $x\pm re_i\in\domain$ for $i=1,\ldots,d$.

\paragraph{A lower bound.}
The following lower bound gives the batch-size order for fixed kernel and domain parameters.

\begin{lemma}[Lower bound on the error function for the SE kernel]
\label{app:notes:lem:errorFunctionLowerBound-SE}
Let $k$ be the squared-exponential kernel with lengthscale $\ell>0$ on $\RR^d$, and let $\lambda>0$ and $\batchsize\in\NN_+$.
Then for every $\mathcal U\subseteq\RR^d$,
\begin{equation}
\label{app:notes:eq:errorFunctionLowerBound-SE}
E_{d,\lambda}(\batchsize;\mathcal U)
\ \ge\
E_{d,\lambda}(\batchsize)
\ \ge\
\frac{e\,\lambda d^2}{\ell^2\,(\batchsize+e\lambda d)}
\ \ge\
\frac{1}{2\ell^2}\min\Bigl\{d,\ \frac{e\,\lambda d^2}{\batchsize}\Bigr\}.
\end{equation}
\end{lemma}
In particular, $E_{d,\lambda}(\batchsize;\mathcal U)\ge \tfrac{e}{2}\,\ell^{-2}\,\lambda d^2 \batchsize^{-1}$ whenever $\batchsize\ge e\lambda d$.
Consequently, if $D_d(r)\subseteq\mathcal U$, $\batchsize\ge e\lambda d$, and the budget condition of \cref{cor:se-constrained-gradient-error} holds, \eqref{eq:se_constrained_gradient_error_rate} and \eqref{app:notes:eq:errorFunctionLowerBound-SE} differ only by the factor $\chi_{\batchsize}^4$ and constants depending on $\ell$ and $r$.
For fixed $d$, $\ell,r,\lambda>0$, and a fixed constraint set $\mathcal U$ containing $D_d(r)$, the budget condition of \cref{cor:se-constrained-gradient-error} holds for all sufficiently large $\batchsize$.
Its bound is $o(\batchsize^{-2/3})$ as $\batchsize\to\infty$, so the two-point bound of Proposition~\ref{app:notes:prop:errorFuncBoundConstrained-SE} is not asymptotically sharp in this regime.
\begin{proof}
If $\mathcal U=\emptyset$, then $E_{d,\lambda}(\batchsize;\mathcal U)=+\infty$ and there is nothing to prove.
Otherwise $\mathcal U^\batchsize\subseteq(\RR^d)^\batchsize$, so the infimum defining $E_{d,\lambda}(\batchsize;\mathcal U)$ is taken over a smaller set than the one defining $E_{d,\lambda}(\batchsize)$, which gives the first inequality.

For the second inequality, fix a design $Z=(z_1,\ldots,z_\batchsize)\in(\RR^d)^\batchsize$ and a coordinate $i\in\{1,\ldots,d\}$.
Since the SE kernel satisfies Assumption~\ref{ass:regular-radial-kernel} with $-\Phi''(0)=\ell^{-2}$, \eqref{app:notes:eq:normpsi} and \eqref{app:notes:eq:crossgen} give
\[
a:=\|\psi_i\|_k^2=\frac{1}{\ell^2},
\qquad
\bigl\langle\psi_i,k(\cdot,z)\bigr\rangle_k
=\partial_{1,i}k(0,z)
=\frac{z_i}{\ell^2}\,e^{-\|z\|^2/(2\ell^2)}
=:\beta_i(z)
\qquad(z\in\RR^d).
\]
Set
\[
s_i:=\Bigl(\sum_{j=1}^\batchsize\beta_i(z_j)^2\Bigr)^{1/2}\ \ge 0 .
\]
Let $w\in\RR^\batchsize$ be arbitrary, and put $q:=\sum_{j=1}^\batchsize w_jk(\cdot,z_j)$ and $\varepsilon:=\|\psi_i-q\|_k$.
Splitting $\psi_i=(\psi_i-q)+q$, and using the Cauchy--Schwarz inequality first in $\rkhs$ and then in $\RR^\batchsize$, we get
\[
a=\langle\psi_i,\psi_i-q\rangle_k+\langle\psi_i,q\rangle_k
\le\sqrt a\,\varepsilon+\sum_{j=1}^\batchsize w_j\beta_i(z_j)
\le\sqrt a\,\varepsilon+s_i\|w\|_2 .
\]
Writing $s_i\|w\|_2=(s_i/\sqrt\lambda)\cdot\sqrt\lambda\,\|w\|_2$ and applying the Cauchy--Schwarz inequality in $\RR^2$ gives
\[
a\le\Bigl(a+\frac{s_i^2}{\lambda}\Bigr)^{1/2}\bigl(\varepsilon^2+\lambda\|w\|_2^2\bigr)^{1/2},
\]
that is,
\[
\Bigl\|\psi_i-\sum_{j=1}^\batchsize w_jk(\cdot,z_j)\Bigr\|_k^2+\lambda\|w\|_2^2
\ \ge\
\frac{a^2}{a+s_i^2/\lambda}
=\frac{\lambda a^2}{\lambda a+s_i^2}.
\]
Since $w$ was arbitrary, Lemma~\ref{lem:gradient-error-variational} yields
\begin{equation}
\label{app:notes:eq:errorFunctionLowerBound-SE:perCoordinate}
\sigma_Z^{\partial_i}(0)^2\ \ge\ \frac{\lambda a^2}{\lambda a+s_i^2}.
\end{equation}

We now sum over $i$.
By the Cauchy--Schwarz inequality, $d^2\le\bigl(\sum_{i=1}^d x_i\bigr)\bigl(\sum_{i=1}^d x_i^{-1}\bigr)$ for all $x_1,\ldots,x_d>0$.
Applying this with $x_i=\lambda a+s_i^2>0$ to \eqref{app:notes:eq:errorFunctionLowerBound-SE:perCoordinate} gives
\[
\sum_{i=1}^d\sigma_Z^{\partial_i}(0)^2
\ \ge\
\lambda a^2\sum_{i=1}^d\frac{1}{\lambda a+s_i^2}
\ \ge\
\frac{\lambda a^2d^2}{d\lambda a+\sum_{i=1}^d s_i^2}.
\]
For every $z\in\RR^d$, with $u:=\|z\|^2/\ell^2\ge0$,
\[
\sum_{i=1}^d\beta_i(z)^2
=\frac{\|z\|^2}{\ell^4}\,e^{-\|z\|^2/\ell^2}
=\frac{1}{\ell^2}\,u\,e^{-u}
\le\frac{1}{e\,\ell^2},
\]
because $u\mapsto ue^{-u}$ attains its maximum $e^{-1}$ on $[0,\infty)$ at $u=1$.
Hence
\[
\sum_{i=1}^d s_i^2=\sum_{j=1}^\batchsize\sum_{i=1}^d\beta_i(z_j)^2\le\frac{\batchsize}{e\,\ell^2}.
\]
Inserting this and $a=\ell^{-2}$, we obtain
\[
\sum_{i=1}^d\sigma_Z^{\partial_i}(0)^2
\ \ge\
\frac{\lambda d^2\ell^{-4}}{d\lambda\ell^{-2}+\batchsize e^{-1}\ell^{-2}}
=\frac{e\,\lambda d^2}{\ell^2\,(\batchsize+e\lambda d)}.
\]
The right-hand side does not depend on $Z$, so taking the infimum over $Z\in(\RR^d)^\batchsize$ proves the second inequality in \eqref{app:notes:eq:errorFunctionLowerBound-SE}.

Finally, $\batchsize+e\lambda d\le2\max\{\batchsize,e\lambda d\}$ gives
\[
\frac{e\,\lambda d^2}{\ell^2\,(\batchsize+e\lambda d)}
\ \ge\
\frac{e\,\lambda d^2}{2\ell^2\max\{\batchsize,e\lambda d\}}
=\frac{1}{2\ell^2}\min\Bigl\{\frac{e\,\lambda d^2}{\batchsize},\ d\Bigr\},
\]
which is the last inequality.
\end{proof}

\section[Proofs and Additional Results for Convergence]{PROOFS AND ADDITIONAL RESULTS FOR CONVERGENCE}
\label{app:convergence-proofs}

Gradient estimation enters the descent analysis through an additive squared-error term, leaving batch size to balance gradient accuracy against the number of updates.
\appref{app:inexact-gradient-descent} proves the common descent inequality.
\appref{app:notes:sec:noiselessConvergence} applies it to noiseless interpolation and finite regularization, followed by the noisy stationarity bound in \appref{app:noisy-convergence-feasibility}.
\appref{app:batch-allocation-rates} derives fixed-horizon and anytime allocations and compares their consequences with \citet{wu2023behavior}.

\subsection{Inexact Gradient Descent}
\label{app:inexact-gradient-descent}

The following is a local form of \cite[Lemma~15]{wu2023behavior} in which feasibility is required only along the update segments.

\begin{lemma}[Biased gradient descent]\label{app:notes:lem:GDwithInexactGradients}
Let $\domain\subseteq\RR^d$, and let $f$ admit a continuously differentiable extension to an open neighborhood of $\domain$, whose gradient is $L$-Lipschitz on $\domain$ for some $L>0$.
Define
\begin{equation*}
    f_{\inf}:=\inf_{x\in\domain}f(x)>-\infty.
\end{equation*}
Suppose that, for $k=0,\ldots,K$,
\begin{equation*}
    x_{k+1}=x_k-\zeta_k\hat g_k,
    \qquad
    0<\zeta_k\le\frac1L,
    \qquad
    [x_k,x_{k+1}]\subseteq\domain,
\end{equation*}
and
\begin{equation*}
    \|\nabla f(x_k)-\hat g_k\|^2\le\xi_k.
\end{equation*}
Then
\begin{equation}
    \min_{0\le k\le K}\|\nabla f(x_k)\|^2
    \le
    \frac{2\bigl(f(x_0)-f_{\inf}\bigr)}{\sum_{k=0}^K\zeta_k}
    +
    \frac{\sum_{k=0}^K\zeta_k\xi_k}{\sum_{k=0}^K\zeta_k}.
\end{equation}
\end{lemma}

\begin{proof}
Fix $k\in\{0,\ldots,K\}$ and write $e_k:=\hat g_k-\nabla f(x_k)$.
Since the update segment lies in $\domain$, $L$-smoothness gives
\begin{equation*}
    f(x_{k+1})
    \le
    f(x_k)-\zeta_k\langle\nabla f(x_k),\hat g_k\rangle
    +\frac{L\zeta_k^2}{2}\|\hat g_k\|^2.
\end{equation*}
Using
\begin{equation*}
    2\langle\nabla f(x_k),\hat g_k\rangle
    =\|\nabla f(x_k)\|^2+\|\hat g_k\|^2-\|e_k\|^2,
\end{equation*}
we obtain
\begin{align*}
    f(x_{k+1})
    &\le f(x_k)
    -\frac{\zeta_k}{2}\|\nabla f(x_k)\|^2
    +\frac{\zeta_k}{2}\|e_k\|^2
    -\frac{\zeta_k}{2}(1-L\zeta_k)\|\hat g_k\|^2 \\
    &\le f(x_k)
    -\frac{\zeta_k}{2}\|\nabla f(x_k)\|^2
    +\frac{\zeta_k}{2}\xi_k.
\end{align*}
Summing over $k=0,\ldots,K$ and telescoping the function values yields
\begin{equation}
    \sum_{k=0}^K\zeta_k\|\nabla f(x_k)\|^2
    \leq
    2\bigl(f(x_0)-f(x_{K+1})\bigr)
    +\sum_{k=0}^K\zeta_k\xi_k.
    \label{app:eq:inexact-descent-sum}
\end{equation}
Since every $\zeta_k>0$ and $f(x_{K+1})\geq f_{\inf}$, we obtain
\begin{align*}
    \min_{0\le k\le K}\|\nabla f(x_k)\|^2
    \sum_{k=0}^K\zeta_k
    &\le
    \sum_{k=0}^K\zeta_k\|\nabla f(x_k)\|^2 \\
    &\le
    2\bigl(f(x_0)-f_{\inf}\bigr)
    +\sum_{k=0}^K\zeta_k\xi_k.
\end{align*}
Dividing by $\sum_{k=0}^K\zeta_k$ gives the claim.
\end{proof}

Taking $\zeta_k=1/L$ in the proof gives
\begin{equation}
    f(x_{k+1})\leq f(x_k)-\frac{1}{2L}\|\nabla f(x_k)\|^2+\frac{1}{2L}\|e_k\|^2,
    \label{app:eq:inexact-step-specialization}
\end{equation}
which is \eqref{eq:inexact-descent-step} for the GIBO gradient estimate.

\subsection{Noiseless Interpolation and Finite Regularization}\label{app:notes:sec:noiselessConvergence}

We first consider minimum-norm interpolation and then record the finite-regularization variant.
The minimum-norm interpolant is the RKHS projection of $\fstar$ onto the observed kernel sections, so derivative reproduction bounds its gradient error by the interpolation gradient width.
The construction of \citet[Lemma~2]{wu2023behavior} makes this width arbitrarily small using $d+1$ suitably placed query points.
Combining this gradient-error bound with the inexact-descent inequality \eqref{eq:inexact-descent-step} gives the convergence guarantee in \cref{thm:noiseless-interpolation-convergence}.
For $\lambda>0$, the same descent argument gives an additional term $B^2E_{d,\lambda}(d+1)$ in the bound, as shown in \cref{app:notes:thm:noiselessConvergence}.

\paragraph{Setup.}
We use \cref{ass:rkhs-model,ass:optimization-regularity} on $\domain=\RR^d$ and define
\begin{equation*}
    f_{\inf}:=\inf_{x\in\RR^d}\fstar(x).
\end{equation*}
The observations are noiseless, so $\eta_t=0$ almost surely and $R=0$.
Run GIBO with the GI acquisition, fixed batch size $\batchsize_k=d+1$, and step size $\zeta_k=1/L$.

\paragraph{Interpolation regime.}
When $\lambda=0$ and the Gram matrices are invertible, the posterior mean is the minimum-norm kernel interpolant.
We first establish its deterministic gradient-error bound.
\begin{lemma}[Noiseless interpolation gradient error]\label{app:notes:lem:noiselessInterpolationGradientError}
Suppose that \cref{ass:rkhs-model} holds, that $k$ is strictly positive definite, and that the query points $x_1,\ldots,x_t$ are distinct.
Let $\hat f_t^0$ be the minimum-norm kernel interpolant of the noiseless data, and let $\gradwidth_{t,0}$ denote the posterior gradient width obtained by replacing $(K_t+\lambda I)^{-1}$ with $K_t^{-1}$ in the definition of $\gradwidth_t$.
Then
    \begin{equation}
        \left\|\nabla \hat f_t^0(x) - \nabla \fstar(x)\right\|
        \le B\,\gradwidth_{t,0}(x)
        \qquad \forall x\in\RR^d,\ t\geq1.
    \end{equation}
\end{lemma}
\begin{proof}
Let $\Phi_t:\rkhs\to\RR^t$ be the evaluation operator and set $P_t:=\Phi_t^\top K_t^{-1}\Phi_t$.
Since $k$ is strictly positive definite and the query points are distinct, $K_t$ is invertible.
The minimum-norm interpolant satisfies $\hat f_t^0=\Phi_t^\top K_t^{-1}\Phi_t \fstar=P_t \fstar$, and $P_t$ is the orthogonal projection onto $\mathrm{span}\{k(\cdot,x_s):s=1,\ldots,t\}$.
Hence, by the derivative reproducing property, for each $i=1,\ldots,d$,
    \begin{align*}
        \left|\partial_i \hat f_t^0(x)-\partial_i \fstar(x)\right|
        &=
        \left|\left\langle (P_t-I)\fstar,
        \partial_{2,i}k(\cdot,x)\right\rangle_k\right| \\
        &=
        \left|\left\langle \fstar,
        (P_t-I)\partial_{2,i}k(\cdot,x)\right\rangle_k\right| \\
        &\le B\,
        \left\|(I-P_t)\partial_{2,i}k(\cdot,x)\right\|_k.
    \end{align*}
Squaring and summing over $i$ gives the claim, since the squared norms on the right are the diagonal entries whose sum defines $\gradwidth_{t,0}(x)^2$.
\end{proof}

The error function is an infimum over batch designs, so $E_{d,0}(d+1)=0$ does not assert that a batch with zero acquisition value exists.
In the construction underlying \cref{app:notes:lem:noiselessErrorFunction}, $d+1$ distinct query offsets approach the origin and their squared acquisition values converge to zero.
At the limiting design the query points coincide, so its Gram matrix is singular and the interpolant above is not defined.
Thus, for every $\varepsilon>0$, a distinct batch can be chosen with squared acquisition value at most $\varepsilon$, while exact attainment requires an additional assumption.
Accordingly, the result below is stated for $\varepsilon$-optimal batches.

\begin{restatable}{theorem}{noiselessInterpolationConvergence}
\label{thm:noiseless-interpolation-convergence}
Suppose that \cref{ass:rkhs-model,ass:optimization-regularity} hold with $\domain=\RR^d$ and that the observations are noiseless.
Set $\lambda=0$ and use the minimum-norm kernel interpolant.
Fix $K\geq0$ and $\varepsilon>0$.
Suppose additionally that $k$ is strictly positive definite and that all query points generated through iteration $K$ are distinct.
Run GIBO with step size $1/L$ and batch size $\batchsize_k=d+1$ for $k=0,\ldots,K$.
If each batch is $\varepsilon$-optimal in squared GI acquisition value, then
\begin{align}
    \min_{0\leq k\leq K}\norm{\nabla\fstar(x^{(k)})}^2
    &\leq
    \frac{2L\bigl(\fstar(x^{(0)})-f_{\inf}\bigr)(d+1)}{T_K}
    \notag\\[-1mm]
    &\quad+B^2\varepsilon
    \notag\\[-1mm]
    &=\mathcal O\!\left(\frac{d}{T_K}+\varepsilon\right).
    \label{eq:noiseless-interpolation-convergence}
\end{align}
\end{restatable}

\begin{proof}
Set $\hat g_k:=\nabla\hat f_{T_k}^0(x^{(k)})$ and $\xi_k:=B^2\varepsilon$.
By \cref{app:notes:lem:noiselessInterpolationGradientError},
\begin{equation*}
    \|\hat g_k-\nabla\fstar(x^{(k)})\|^2\leq B^2\gradwidth_{T_k,0}(x^{(k)})^2.
\end{equation*}
By $\varepsilon$-optimality, the squared acquisition value is at most its infimum plus $\varepsilon$.
To bound this infimum, consider any reference design $U$ of size $d+1$ and translate it to $x^{(k)}$.
Discard repeated points and points that have already been queried, and complete the batch with arbitrary new distinct points.
The combined Gram matrix is then invertible, and the span of the observed kernel sections contains all kernel sections of the translated design.
By \cref{rem:interpolation-acquisition-comparison}, the additional observations can only decrease the approximation error.
Taking the infimum over all reference designs therefore gives
    \begin{equation*}
        \gradwidth_{T_k,0}(x^{(k)})^2
        \le E_{d,0}(d+1)+\varepsilon.
    \end{equation*}
Since $E_{d,0}(d+1)=0$ by \cref{app:notes:lem:noiselessErrorFunction}, we obtain
\begin{equation*}
    \|\hat g_k-\nabla\fstar(x^{(k)})\|^2\leq B^2\varepsilon=\xi_k
    \qquad \text{for } k=0,\ldots,K.
\end{equation*}
Applying \cref{app:notes:lem:GDwithInexactGradients} with $\zeta_k=1/L$ gives
\begin{equation*}
    \min_{0\leq k\leq K}\|\nabla\fstar(x^{(k)})\|^2\leq\frac{2L(\fstar(x^{(0)})-f_{\inf})}{K+1}+B^2\varepsilon.
\end{equation*}
Since $T_K=(K+1)(d+1)$, this is \eqref{eq:noiseless-interpolation-convergence}.
\end{proof}

\paragraph{Discussion.}
The limiting form of \cref{thm:noiseless-interpolation-convergence} as $\varepsilon\downarrow0$ recovers \cite[Corollary~1]{wu2023behavior} in the present frequentist RKHS setting.
Both noiseless bounds are deterministic because $R=0$ makes the gradient confidence bound deterministic.

\paragraph{Finite regularization.}
For finite regularization, fix $\lambda>0$ and use the kernel ridge-regression estimator with regularization parameter $\lambda$.
Since $R=0$, the confidence parameter is $\beta_t(\delta)=B$ for every $t$ and $\delta$.
Hence \eqref{eq:gradient_confidence_bound} becomes the deterministic bound
\begin{equation}\label{app:notes:eq:noiselessGradientBound}
    \left\|\nabla \hat f_t(x) - \nabla \fstar(x)\right\| \le B\, \gradwidth_t(x)
    \qquad \forall x \in \RR^d,\ t\geq1.
\end{equation}

\begin{theorem}[Noiseless convergence with finite regularization]
\label{app:notes:thm:noiselessConvergence}
Under the setup above, suppose that the acquisition minimum in \eqref{eq:gibo_batch_selection} is attained at every iteration.
Then, for every $K\in\NN$, the GIBO iterates satisfy
    \begin{equation}\label{app:notes:eq:noiselessFiniteLambda}
        \min_{k=0,\ldots,K} \left\|\nabla \fstar(x^{(k)})\right\|^2
        \le
        \frac{2L\,\bigl(\fstar(x^{(0)}) - f_{\inf}\bigr)}{K+1}
        + B^2\, E_{d,\lambda}(d+1).
    \end{equation}
\end{theorem}

\begin{proof}
Set
    \begin{equation*}
        \hat g_k:=\nabla\hat f_{T_k}(x^{(k)}),
        \qquad
        \xi_k:=B^2E_{d,\lambda}(d+1).
    \end{equation*}
Squaring \eqref{app:notes:eq:noiselessGradientBound} and applying \cref{prop:acquisition-error-function} with $\mathcal U=\RR^d$ gives
    \begin{equation*}
        \|\nabla \fstar(x^{(k)})-\hat g_k\|^2
        \le B^2\gradwidth_{T_k}(x^{(k)})^2
        \le B^2E_{d,\lambda}(d+1)
        =\xi_k.
    \end{equation*}
The segment condition in \cref{app:notes:lem:GDwithInexactGradients} is automatic on $\RR^d$.
Applying that lemma with $\zeta_k=1/L$ and $\sum_{k=0}^K\zeta_k=(K+1)/L$ gives \eqref{app:notes:eq:noiselessFiniteLambda}.
\end{proof}

The term $B^2E_{d,\lambda}(d+1)$ bounds the squared gradient-estimation error using only the current batch.
Although the observations are noiseless, the kernel ridge-regression estimator with $\lambda>0$ need not interpolate them.

\subsection{Noisy Convergence and Feasibility}
\label{app:noisy-convergence-feasibility}

We now allow conditionally sub-Gaussian observation noise.
The gradient confidence bound \eqref{eq:gradient_confidence_bound} and the acquisition comparison \eqref{eq:gibo-gradient-error-function} reduce the convergence analysis to the confidence factor of \cref{sec:gradient-confidence} and the constrained error functions of \cref{sec:gradient-error-function}.

\paragraph{Setup.}
We use \cref{ass:rkhs-model,ass:optimization-regularity,ass:sequential-observations}.
Fix $r>0$, $\delta\in(0,1)$, $\lambda>0$, a horizon $K\geq0$, and predetermined batch sizes $\batchsize_k\geq1$.
Use the squared gradient-error bounds $\xi_k$ and $\xi_{\max}$ from \eqref{eq:local_gradient_error_envelope} and \eqref{eq:feasibility-error-bound}.
The reproducing property and stationarity give $|\fstar(x)|\leq B\sqrt{k(x,x)}=B\sqrt{k(0,0)}$, so $f_{\inf}>-\infty$.

\begin{remark}
\label{rem:feasible-continuation}
To apply \cref{thm:gradient-confidence}, we need a predictable query process in $\domain$ defined on all sample paths, including those outside the confidence event.
If the proposed update segment or the closed ball of radius $r$ at its endpoint extends outside $\domain$, we may reject the update.
In that case, we make no further updates and use the current iterate for all subsequent queries.
Every query is then predictable and belongs to $\domain$, so \cref{thm:gradient-confidence} gives a confidence event $\confEvent_\delta$ of probability at least $1-\delta$ for this process.
The proof of \cref{lem:component-feasibility} shows that this continuation is never used on $\confEvent_\delta$ through iteration $K$, so the trajectory agrees with GIBO throughout the prescribed horizon.
\end{remark}

\componentFeasibility*

\begin{proof}
Work on $\confEvent_\delta$.
We prove by induction that every proposed update segment remains in $\mathcal C_c$, so each update is accepted and condition \eqref{eq:component-buffer} ensures feasibility of the reference designs.
The component $\mathcal C_c$ is closed and lies in the interior of $\domain$.
Indeed, continuity of $\fstar$ and compactness of $\domain$ make the sublevel set $\{x\in\domain:\fstar(x)\leq c\}$ compact, so its connected component $\mathcal C_c$ is closed.
Condition \eqref{eq:component-buffer} gives $\mathcal C_c\subseteq\operatorname{int}(\domain)$.
Initially, $x^{(0)}\in\mathcal C_c$ by definition.

Suppose that the first $k$ GIBO updates have been accepted and that $x^{(k)}\in\mathcal C_c$.
Since $\mathcal C_c+\overline B_r\subseteq\domain$, the reference designs are feasible at this iterate.
As before, we denote the gradient-estimation error after collecting batch $k$ by
\begin{equation*}
    e_k:=\nabla\widehat f_{T_k}(x^{(k)})-\nabla\fstar(x^{(k)}).
\end{equation*}
Applying \eqref{eq:gibo-gradient-error-function} gives
\begin{equation*}
    \norm{e_k}^2\leq\xi_k\leq\xi_{\max}.
\end{equation*}
Write $g_k:=\nabla\fstar(x^{(k)})$ and parametrize the proposed update segment by
\begin{equation*}
    x_s:=x^{(k)}-\frac{s}{L}(g_k+e_k),
    \qquad s\in[0,1].
\end{equation*}
Let $s_\ast$ be the first $s\in[0,1]$ for which $x_s\in\partial\domain$, and set $s_\ast=1$ if the segment does not meet $\partial\domain$.
Since $x^{(k)}\in\operatorname{int}(\domain)$ and $\domain$ is closed, $[x^{(k)},x_{s_\ast}]\subseteq\domain$.
Thus, for every $s\in[0,s_\ast]$, smoothness and $s^2\leq s$ give
\begin{align}
    \fstar(x_s)
    &\leq\fstar(x^{(k)})
       -\frac{s}{L}\langle g_k,g_k+e_k\rangle
       +\frac{s^2}{2L}\norm{g_k+e_k}^2
       \notag\\
    &\leq\fstar(x^{(k)})
       +\frac{s}{2L}\bigl(\norm{e_k}^2-\norm{g_k}^2\bigr).
    \label{app:eq:component-segment-descent}
\end{align}

We first consider two cases in which \eqref{app:eq:component-segment-descent} ensures that the objective remains at or below level $c$ throughout this interval.
If $\norm{g_k}^2\geq\xi_{\max}$, then
\begin{equation*}
    \fstar(x_s)\leq\fstar(x^{(k)})\leq c.
\end{equation*}
If $\fstar(x^{(k)})<c-\xi_{\max}/(2L)$, then
\begin{equation*}
    \fstar(x_s)\leq\fstar(x^{(k)})+\frac{\xi_{\max}}{2L}<c.
\end{equation*}

In either case, the segment $[x^{(k)},x_{s_\ast}]$ is a connected subset of the sublevel set containing $x^{(k)}$ and hence lies entirely in $\mathcal C_c$.
In particular,
\begin{equation*}
    x_{s_\ast}\in\mathcal C_c\subseteq\operatorname{int}(\domain).
\end{equation*}
Thus the proposed segment cannot meet $\partial\domain$, so $s_\ast=1$ and the entire update segment lies in $\mathcal C_c$.

In the remaining case, $\norm{g_k}^2<\xi_{\max}$ and $\fstar(x^{(k)})\geq c-\xi_{\max}/(2L)$.
Assumption~\ref{ass:initial-sublevel-component} then gives
\begin{equation*}
    \operatorname{dist}(x^{(k)},\partial\mathcal C_c)
    >\frac{2\sqrt{\xi_{\max}}}{L}.
\end{equation*}
Every point on the proposed segment satisfies
\begin{equation*}
    \norm{x_s-x^{(k)}}
    \leq\frac{\norm{g_k}+\norm{e_k}}{L}
    <\frac{2\sqrt{\xi_{\max}}}{L},
\end{equation*}
so the segment cannot reach $\partial\mathcal C_c$ and remains in $\mathcal C_c$.

In all cases, the proposed endpoint belongs to $\mathcal C_c$ and the closed ball of radius $r$ around it lies in $\domain$ by \eqref{eq:component-buffer}.
The update is therefore accepted, which closes the induction and proves \eqref{eq:noisy_feasibility}.
\end{proof}

For an anytime schedule, this argument applies to every finite prefix of the same process on the same event.
The level $c$ and the component $\mathcal C_c$ remain fixed, and the fallback is never used on $\confEvent_\delta$.

\noisyConvergence*

\begin{proof}
Work on $\confEvent_\delta$.
By \cref{lem:component-feasibility}, the reference designs and update segments are feasible.
Applying \eqref{eq:gibo-gradient-error-function} with $\mathcal U_k=\overline B_r$ gives
    \begin{equation*}
        \bigl\|\nabla\hat f_{T_k}(x^{(k)})
        -\nabla \fstar(x^{(k)})\bigr\|^2
        \leq\xi_k.
    \end{equation*}
The result follows from \cref{app:notes:lem:GDwithInexactGradients} with $\hat g_k=\nabla\hat f_{T_k}(x^{(k)})$, $\zeta_k=1/L$, and $\sum_{k=0}^K\zeta_k=(K+1)/L$.
\end{proof}

The contribution of any fixed number of initial batches to the average in \eqref{eq:noisy_convergence} is $\mathcal O((K+1)^{-1})$.
For batches below the design-size thresholds of \cref{prop:matern-gradient-error,prop:se-gradient-error}, the prior gradient variance suffices to bound this contribution.
Feasibility, however, requires control of every update.
Even if $\xi_k\to0$, the first bound $\xi_0$ alone may be too large for \eqref{eq:component-gradient-margin} to hold.
We can reduce the error bound throughout the run by starting with larger batches.
For a fixed integer $m\geq0$, we use the batch sizes $\batchsize_m,\batchsize_{m+1},\ldots$ starting at $x^{(0)}$ with no previous observations.

\begin{proposition}
\label{prop:shifted-feasibility}
Suppose that \cref{ass:sequential-observations,ass:rkhs-model,ass:optimization-regularity} hold.
Fix $r,\lambda>0$ and $\delta\in(0,1)$, and let $(\batchsize_k)_{k\geq0}$ be a predetermined schedule for which $\xi_k\to0$ in \eqref{eq:local_gradient_error_envelope}.
Suppose that for some $c>\fstar(x^{(0)})$ the initial sublevel component $\mathcal C_c$ satisfies \eqref{eq:component-buffer} and contains no stationary points on its boundary.
Then, for every sufficiently large integer $m$, the shifted schedule $\batchsize_k^{(m)}=\batchsize_{k+m}$ satisfies \cref{ass:initial-sublevel-component} with the same $c$ and $r$.
\end{proposition}

\begin{proof}
The shifted schedule uses
\[
    T_k^{(m)}=\sum_{j=0}^k\batchsize_{j+m}=T_{k+m}-T_{m-1}\leq T_{k+m}
\]
evaluations through batch $k$.
Since the confidence factor in \eqref{eq:confidence_information_gain_bound} is nondecreasing in the number of evaluations, the squared gradient-error bound for this batch satisfies
\[
    \xi_k^{(m)}
    =\overline\beta_{T_k^{(m)}}(\delta)^2 E_{d,\lambda}(\batchsize_{k+m};\overline B_r)
    \leq\overline\beta_{T_{k+m}}(\delta)^2 E_{d,\lambda}(\batchsize_{k+m};\overline B_r)
    =\xi_{k+m}.
\]
Taking the supremum over all iterations gives
\[
    \xi_{\max}^{(m)}:=\sup_{k\geq0}\xi_k^{(m)}
    \leq\sup_{j\geq m}\xi_j\longrightarrow0
    \qquad\text{as }m\to\infty.
\]

It remains to verify the gradient condition in \eqref{eq:component-gradient-margin}.
The boundary of $\mathcal C_c$ is compact and contains no stationary points, so $g_{\min}:=\min_{x\in\partial\mathcal C_c}\norm{\nabla\fstar(x)}>0$.
Choose $m$ large enough that $\xi_{\max}^{(m)}\leq g_{\min}^2/9$.
For any $x\in\mathcal C_c$ satisfying the distance condition in \eqref{eq:component-gradient-margin}, Lipschitz continuity of the gradient gives
\[
    \norm{\nabla\fstar(x)}
    \geq g_{\min}-L\operatorname{dist}(x,\partial\mathcal C_c)
    \geq g_{\min}-2\sqrt{\xi_{\max}^{(m)}}
    \geq\sqrt{\xi_{\max}^{(m)}}.
\]
This proves \eqref{eq:component-gradient-margin}.
\end{proof}

Under \eqref{eq:component-buffer}, every $x\in\partial\mathcal C_c$ satisfies $\fstar(x)=c$.
Indeed, if $\fstar(x)<c$, a small open ball around $x$ would lie in the sublevel set and hence in the same component, contradicting $x\in\partial\mathcal C_c$.
Under \cref{ass:local-gradient-dominance}, it follows that $\norm{\nabla\fstar(x)}^2\geq2\mu(c-f^\diamond)>0$ on the boundary.

The schedules in \cref{app:notes:cor:maternConvergenceRate,app:notes:cor:seConvergenceRate,cor:matern-last-iterate-regret,cor:se-last-iterate-regret} all satisfy $\xi_k\to0$.
To see this directly from \eqref{eq:local_gradient_error_envelope}, take $(q,\rho)=(q_\nu,\rho_\nu)$ for Mat\'ern kernels and $(q,\rho)=(0,1)$ for the squared-exponential kernel.
Combining the information-gain and error-function bounds with $T_k\leq(k+1)\batchsize_k$ gives, for some $p\geq0$,
\[
    \xi_k=\mathcal O\!\left((k+1)^q\batchsize_k^{-(\rho-q)}(\log T_k)^p\right).
\]
For the polynomial schedules with $a=(1+q)/(\rho-q)$, the first two factors give $\mathcal O((k+1)^{-1})$ and $\log T_k=\mathcal O(\log(k+1))$.
For the stretched-exponential schedules, $\log T_k=\mathcal O((k+1)^s)$ and $\batchsize_k^{-(\rho-q)}$ decays faster than any inverse power of $k+1$.

For either schedule and any fixed $m$, we have
\[
    \frac{\batchsize_{k+m}}{\batchsize_k}\longrightarrow1,
    \qquad
    \frac{T_k^{(m)}}{T_k}\longrightarrow1.
\]
For polynomial schedules the first limit follows from $(k+m+1)/(k+1)\to1$, and for stretched-exponential schedules it follows from $(k+m+1)^s-(k+1)^s\to0$.
Summing the batch sizes gives the second limit, since any fixed initial segment contributes a vanishing fraction of $T_k$.
The bounds on consecutive batch-size ratios also hold after shifting the index.
When the shifted schedule satisfies \cref{ass:initial-sublevel-component}, the proofs in Appendices~\ref{app:batch-allocation-rates} and~\ref{app:local-regret-proofs} therefore give the same rates in terms of $T_K^{(m)}$, up to constants depending on $m$.

\subsection{Batch Allocation and Kernel-Specific Rates}
\label{app:batch-allocation-rates}

The common allocation calculation balances the descent term against the accumulated gradient error.
Fixed-horizon batches use the terminal budget, while polynomial schedules give an anytime alternative.
We use the assumptions and GIBO setup of \cref{thm:noisy-convergence} for each prescribed schedule.

Throughout this subsection, asymptotic rates are stated for fixed dimension and other problem and schedule parameters.
The notation $\widetilde{\mathcal O}$ suppresses polylogarithmic factors in the evaluation budget and constants depending on these fixed parameters.
The displayed powers of $d$ retain factors from gradient estimation and batch allocation.
Additional dimension dependence may enter through information gain and implicit constants.
We sometimes explicitly show the information-gain factor.

Fix $\rho\in(0,1]$ and suppose that, along the batch schedule,
\begin{equation}\label{app:notes:eq:genericErrorFunctionRate}
    E_{d,\lambda}(\batchsize_k;\overline B_r)
    =\widetilde{\mathcal O}\!\left(
        d^{1+\rho}\batchsize_k^{-\rho}
      \right).
\end{equation}

\begin{proposition}\label{app:notes:prop:gammaExplicitConvergenceRate}
Under the noisy setup above, on $\confEvent_\delta$,
\begin{equation}\label{app:notes:eq:gammaExplicitConvergenceRate}
    \min_{0\leq k\leq K}
    \left\|\nabla \fstar(x^{(k)})\right\|^2
    =\mathcal O\!\left(\frac{1}{K+1}\right)
    +\widetilde{\mathcal O}\!\left(
        \frac{d^{1+\rho}}{K+1}
        \sum_{k=0}^K
        \gamma_{T_k}(\lambda)\batchsize_k^{-\rho}
      \right).
\end{equation}
\end{proposition}

\begin{proof}
Equation~\eqref{eq:confidence_information_gain_bound} and \eqref{app:notes:eq:genericErrorFunctionRate} give
\begin{equation*}
    \overline\beta_{T_k}(\delta)^2
    E_{d,\lambda}(\batchsize_k;\overline B_r)
    =\widetilde{\mathcal O}\!\left(
        d^{1+\rho}\gamma_{T_k}(\lambda)\batchsize_k^{-\rho}
      \right).
\end{equation*}
Substitution into \cref{thm:noisy-convergence} proves the result.
\end{proof}

\subsubsection{Fixed-Horizon Batch Allocation}
\label{app:fixed-horizon-allocation}

Fix an integer evaluation budget $T$ and use a budget-dependent constant batch size $\batchsize_k=\batchsize$, where
\begin{equation}
    u_T:=d\bigl(\gamma_T(\lambda)T\bigr)^{1/(1+\rho)},
    \qquad
    \batchsize:=\lceil u_T\rceil,
    \qquad
    K+1:=\left\lfloor\frac{T}{\batchsize}\right\rfloor.
    \label{eq:balanced_batch_allocation}
\end{equation}
The maximum information gain is deterministic and may be replaced by a deterministic upper bound of the same order.
Suppose that $u_T\geq1$, $\batchsize\leq T/2$, and $\batchsize$ meets the threshold in the chosen error-function bound.
Rounding gives $u_T\leq\batchsize\leq2u_T$ and $T-\batchsize<T_K=(K+1)\batchsize\leq T$, so $T_K\geq T/2$ and $(K+1)^{-1}\leq2\batchsize/T$.
Equation~\eqref{app:notes:eq:gammaExplicitConvergenceRate} and monotonicity of the maximum information gain therefore give
\begin{equation}\label{app:notes:eq:constantBatchGammaRate}
    \min_{0\leq k\leq K}
    \left\|\nabla \fstar(x^{(k)})\right\|^2
    =\widetilde{\mathcal O}\!\left(
        \frac{\batchsize}{T}
        +d^{1+\rho}\gamma_T(\lambda)\batchsize^{-\rho}
      \right).
\end{equation}
The identity $u_T^{1+\rho}=d^{1+\rho}\gamma_T(\lambda)T$ balances the two terms, and $\batchsize=\Theta(u_T)$ preserves their order after rounding.
To express the rate in terms of $T_K$, note that $\gamma_{T_K}(\lambda)\leq\gamma_T(\lambda)\leq2\gamma_{T_K}(\lambda)$: partition any $T$-point design into two designs of at most $T_K$ points and apply the block determinant inequality to $I_T+\lambda^{-1}K_T$.
Thus
\begin{equation}\label{app:notes:eq:balancedGammaConvergenceRate}
    \min_{0\leq k\leq K}
    \left\|\nabla \fstar(x^{(k)})\right\|^2
    =\widetilde{\mathcal O}\!\left(
        d\,\gamma_{T_K}(\lambda)^{1/(1+\rho)}
        T_K^{-\rho/(1+\rho)}
      \right).
\end{equation}
If $\gamma_t(\lambda)=\widetilde{\mathcal O}(t^q)$ for some $q\in[0,\rho)$, then
\begin{equation}\label{app:notes:eq:balancedPowerConvergenceRate}
    \min_{0\leq k\leq K}
    \left\|\nabla \fstar(x^{(k)})\right\|^2
    =\widetilde{\mathcal O}\!\left(
        dT_K^{-\frac{\rho-q}{1+\rho}}
      \right)
    =\widetilde{\mathcal O}\!\left(
        dT_K^{-\frac{\rho-q}{2}}
      \right),
\end{equation}
where the second bound uses $\rho\leq1$.
For fixed dimension and other parameters, $\gamma_T(\lambda)\geq\gamma_1(\lambda)>0$ implies $u_T\to\infty$, while $q<\rho$ gives $u_T/T\to0$.
Hence the rounding conditions and the fixed batch-size thresholds of the Mat\'ern and squared-exponential constructions hold for all sufficiently large budgets.
The unused evaluations are fewer than one batch and do not change the rate.
More generally, using a deterministic upper bound $G_T\geq\gamma_T(\lambda)$ in \eqref{eq:balanced_batch_allocation} gives $\widetilde{\mathcal O}(dG_T^{1/(1+\rho)}T^{-\rho/(1+\rho)})$ under the same batch-size conditions.
These again hold eventually if $G_T=\widetilde{\mathcal O}(T^q)$ with $q<\rho$.
The polynomial schedule below gives an anytime alternative.

\subsubsection{Polynomial Batch Schedules}
\label{app:polynomial-batch-schedules}

\begin{proposition}\label{app:notes:prop:sharedKernelRate}
Fix $q\in[0,\rho)$ and suppose that
\begin{equation*}
    \gamma_t(\lambda)=\widetilde{\mathcal O}(t^q).
\end{equation*}
Use the polynomial schedule
\begin{equation}\label{app:notes:eq:polynomialBatchSchedule}
    \batchsize_k=2d\left\lceil(k+1)^a\right\rceil,
    \qquad k\ge0,
\end{equation}
with
\begin{equation}\label{app:notes:eq:criticalSchedule}
    a=a^\star:=\frac{1+q}{\rho-q}.
\end{equation}
Then, on $\confEvent_\delta$,
\begin{equation}\label{app:notes:eq:sharedKernelRate}
    \min_{0\le k\le K}
    \left\|\nabla \fstar(x^{(k)})\right\|^2
    =
    \widetilde{\mathcal O}\!\left(
        d^{1+q+\frac{\rho-q}{1+\rho}}
        T_K^{-\frac{\rho-q}{1+\rho}}
      \right)
    =
    \widetilde{\mathcal O}\!\left(
        d^{1+\rho}T_K^{-\frac{\rho-q}{2}}
      \right).
\end{equation}
\end{proposition}

\begin{proof}
The schedule gives
\begin{equation*}
    T_k=\Theta\!\left(d(k+1)^{a+1}\right).
\end{equation*}
Consequently,
\begin{equation*}
    \gamma_{T_k}(\lambda)
    =\widetilde{\mathcal O}\!\left(
        d^q(k+1)^{q(a+1)}
      \right),
\end{equation*}
and \eqref{app:notes:eq:gammaExplicitConvergenceRate} becomes
\begin{equation}\label{app:notes:eq:polynomialGammaConvergenceSum}
    \min_{0\leq k\leq K}
    \left\|\nabla \fstar(x^{(k)})\right\|^2
    =\mathcal O\!\left(\frac{1}{K+1}\right)
    +\widetilde{\mathcal O}\!\left(
        \frac{d^{1+q}}{K+1}
        \sum_{k=0}^K
        (k+1)^{q(a+1)-a\rho}
      \right).
\end{equation}
For the choice \eqref{app:notes:eq:criticalSchedule},
\begin{equation*}
    a\rho-q(a+1)
    =a(\rho-q)-q
    =1.
\end{equation*}
The same calculation gives $\xi_k=\widetilde{\mathcal O}(d^{1+q}(k+1)^{-1})$ for all sufficiently large $k$.
Thus $\xi_k\to0$.
Since the prior gradient variance also controls the finitely many initial error bounds, we have $\xi_{\max}<\infty$.
The sum in \eqref{app:notes:eq:polynomialGammaConvergenceSum} is therefore logarithmic, and
\begin{equation*}
    \min_{0\leq k\leq K}
    \left\|\nabla \fstar(x^{(k)})\right\|^2
    =\widetilde{\mathcal O}\!\left(
        \frac{d^{1+q}}{K+1}
      \right).
\end{equation*}
Finally,
\begin{equation*}
    K+1
    =\Theta\!\left(
        (T_K/d)^{1/(a+1)}
      \right),
    \qquad
    \frac{1}{a^\star+1}
    =\frac{\rho-q}{1+\rho}.
\end{equation*}
Substitution first gives
\begin{equation*}
    \widetilde{\mathcal O}\!\left(
        d^{1+q+\frac{\rho-q}{1+\rho}}
        T_K^{-\frac{\rho-q}{1+\rho}}
      \right).
\end{equation*}
Since
\begin{equation*}
    \frac{\rho-q}{1+\rho}\geq\frac{\rho-q}{2},
    \qquad
    q+\frac{\rho-q}{1+\rho}\leq\rho,
\end{equation*}
this proves \eqref{app:notes:eq:sharedKernelRate}.
\end{proof}

The exponent $a^\star$ is the polynomial growth exponent at which the accumulated squared gradient error grows only logarithmically.
A smaller exponent slows the decay of the average squared gradient-error bound, while a larger one uses more evaluations per iteration without improving the order in $K$.

\subsubsection{Fixed-horizon kernel rates}
\label{app:fixed-horizon-kernel-rates}

The allocation in \eqref{eq:balanced_batch_allocation} depends on the evaluation budget $T$.
In the following two corollaries, we therefore assume that Assumption~\ref{ass:initial-sublevel-component} holds for each sufficiently large $T$, with $\xi_{\max}$ defined for the corresponding run.
Each guarantee holds on the confidence event $\confEvent_\delta$ of that run, which has probability at least $1-\delta$.

\begin{restatable}{corollary}{maternNoisyConvergence}
\label{cor:matern-noisy-convergence}
Suppose that \cref{ass:rkhs-model,ass:optimization-regularity,ass:sequential-observations,ass:initial-sublevel-component} hold.
Let $k$ be a Mat\'ern-$\nu$ kernel with $\nu>1$ and $\nu\notin\NN$, and define
\begin{equation*}
    q_\nu:=\frac{d}{2\nu+d}.
\end{equation*}
Suppose that $q_\nu<\rho_\nu$.
Run GIBO with $\lambda>0$ and use the fixed-horizon allocation in \eqref{eq:balanced_batch_allocation} with $\rho=\rho_\nu$.
For all sufficiently large budgets $T$, the following bound holds on $\confEvent_\delta$,
\begin{equation}
    \min_{0\leq k\leq K}\norm{\nabla\fstar(x^{(k)})}^2
    =\widetilde{\mathcal O}\!\left(
        dT_K^{-(\rho_\nu-q_\nu)/2}
      \right).
    \label{eq:matern_noisy_convergence}
\end{equation}
\end{restatable}
\begin{proof}
By \cref{prop:matern-gradient-error}, the error-function exponent is $\rho=\rho_\nu$ once the batch size exceeds the stated threshold.
Equation~\eqref{eq:matern_information_gain_rate} gives $\gamma_t(\lambda)=\widetilde{\mathcal O}(t^{q_\nu})$.
Substitution into \eqref{app:notes:eq:balancedPowerConvergenceRate} gives the sharper bound
\begin{equation}
    \min_{0\leq k\leq K}\|\nabla\fstar(x^{(k)})\|^2
    =\widetilde{\mathcal O}\!\left(dT_K^{-(\rho_\nu-q_\nu)/(1+\rho_\nu)}\right).
    \label{app:eq:matern-fixed-horizon-sharp}
\end{equation}
Since $\rho_\nu\leq1$, this implies \eqref{eq:matern_noisy_convergence}.
\end{proof}

\begin{restatable}{corollary}{seNoisyConvergence}
\label{cor:se-noisy-convergence}
Suppose that \cref{ass:rkhs-model,ass:optimization-regularity,ass:sequential-observations,ass:initial-sublevel-component} hold.
Let $k$ be the squared-exponential kernel.
Run GIBO with $\lambda>0$ and use the fixed-horizon allocation in \eqref{eq:balanced_batch_allocation} with $\rho=1$.
For all sufficiently large budgets $T$, the following bound holds on $\confEvent_\delta$,
\begin{equation}
    \min_{0\leq k\leq K}\norm{\nabla\fstar(x^{(k)})}^2
    =\widetilde{\mathcal O}\!\left(dT_K^{-1/2}\right).
    \label{eq:se_noisy_convergence}
\end{equation}
\end{restatable}
\begin{proof}
Proposition~\ref{prop:se-gradient-error} gives $\rho=1$, while \eqref{eq:se_information_gain_rate} gives $\gamma_t(\lambda)=\widetilde{\mathcal O}(1)$.
Equation~\eqref{app:notes:eq:balancedGammaConvergenceRate} therefore becomes
\begin{equation*}
    \min_{0\leq k\leq K}\|\nabla\fstar(x^{(k)})\|^2
    =\widetilde{\mathcal O}\!\left(d\gamma_{T_K}(\lambda)^{1/2}T_K^{-1/2}\right)
    =\widetilde{\mathcal O}\!\left(dT_K^{-1/2}\right).
\end{equation*}
\end{proof}

The following anytime results use a batch schedule that does not depend on the terminal budget.

\subsubsection{Mat\'ern kernels}
\label{app:matern-anytime-convergence}

Let $k$ be a Mat\'ern-$\nu$ kernel with $\nu>1$, $\nu\notin\mathbb Z$, and define
\begin{equation}\label{app:notes:eq:maternRateParameters}
    \begin{aligned}
        \alpha_\nu&:=\min\{4,2\nu-2\},
        &\rho_\nu&:=\frac{\alpha_\nu}{\alpha_\nu+2},
        &q_\nu&:=\frac{d}{2\nu+d}.
    \end{aligned}
\end{equation}

\maternAnytimeConvergence*

\begin{proof}
The Mat\'ern information-gain bound \eqref{eq:matern_information_gain_rate} gives $\gamma_t(\lambda)=\widetilde{\mathcal O}(t^{q_\nu})$.
By \cref{lem:central-difference-error-function,prop:matern-gradient-error}, the central-difference design gives
    \begin{equation*}
        E_{d,\lambda}(\batchsize_k;\overline B_r)
        =
        \widetilde{\mathcal O}\!\left(
            d^{1+\rho_\nu}\batchsize_k^{-\rho_\nu}
        \right).
    \end{equation*}
Once the optimal offset lies in $\overline B_r$, this is the constrained bound in \cref{lem:central-difference-error-function}; the prior gradient-variance bound handles the preceding iterations and is absorbed by $\widetilde{\mathcal O}$.
The calculation in the proof of \cref{app:notes:prop:sharedKernelRate} gives the sharper intermediate bound
    \begin{equation*}
        \widetilde{\mathcal O}\!\left(
            d^{1+q_\nu+\frac{\rho_\nu-q_\nu}{1+\rho_\nu}}
            T_K^{-\frac{\rho_\nu-q_\nu}{1+\rho_\nu}}
          \right).
    \end{equation*}
Since $\rho_\nu\leq2/3$,
    \begin{equation*}
        \frac{\rho_\nu-q_\nu}{1+\rho_\nu}
        \geq\frac35(\rho_\nu-q_\nu),
        \qquad
        q_\nu+\frac{\rho_\nu-q_\nu}{1+\rho_\nu}
        \leq\rho_\nu\leq\frac23.
    \end{equation*}
This proves the stated rate.
\end{proof}

\begin{remark}
The condition $q_\nu<\rho_\nu$ is equivalent to
    \begin{equation*}
        d<2\nu(\nu-1)
        \quad\text{for }1<\nu<3,
        \qquad
        d<4\nu
        \quad\text{for }\nu>3.
    \end{equation*}
The noninteger range in \cref{app:notes:cor:maternConvergenceRate} is inherited from \cref{prop:matern-gradient-error}; it includes the usual half-integer Mat\'ern kernels.
\end{remark}

For the common half-integer kernels, retaining the exact exponent from the calculation above gives the following dimension-dependent rates.

\begin{center}
\small
\begin{tabular}{@{}lccc@{}}
    \toprule
    kernel & $d_{\max}$ & rate & rate at $d=d_{\max}$ \\
    \midrule
    Mat\'ern-$3/2$
    & $1$
    & $\widetilde{\mathcal O}\!\left(
        d^{4/3}T_K^{-\frac{3-2d}{4(d+3)}}
      \right)$
    & $\widetilde{\mathcal O}\!\left(T_K^{-1/16}\right)$ \\[1.2ex]
    Mat\'ern-$5/2$
    & $7$
    & $\widetilde{\mathcal O}\!\left(
        d^{8/5}T_K^{-\frac{15-2d}{8(d+5)}}
      \right)$
    & $\widetilde{\mathcal O}\!\left(T_K^{-1/96}\right)$ \\[1.2ex]
    Mat\'ern-$7/2$
    & $13$
    & $\widetilde{\mathcal O}\!\left(
        d^{5/3}T_K^{-\frac{14-d}{5(d+7)}}
      \right)$
    & $\widetilde{\mathcal O}\!\left(T_K^{-1/100}\right)$ \\
    \bottomrule
\end{tabular}
\end{center}

The slow rates in the last column occur near the admissibility threshold: $(\rho_\nu-q_\nu)/(1+\rho_\nu)\downarrow0$ as $q_\nu$ approaches $\rho_\nu$.
At fixed low dimension, the smoother kernels give substantially faster rates.

\subsubsection{Squared-exponential kernel}
\label{app:se-anytime-convergence}

\seAnytimeConvergence*

\begin{proof}
By \cref{prop:se-gradient-error,prop:acquisition-error-function}, the high-order derivative design gives
    \begin{equation*}
        E_{d,\lambda}(\batchsize_k;\overline B_r)
        =
        \widetilde{\mathcal O}\!\left(d^2\batchsize_k^{-1}\right).
    \end{equation*}
The trivial prior gradient-variance bound absorbs the initial iterations before the design-size threshold of \cref{prop:se-gradient-error} is met.
Hence \eqref{app:notes:eq:gammaExplicitConvergenceRate}, monotonicity of the maximum information gain, and the harmonic-sum bound give
    \begin{align*}
        \min_{0\le k\le K}
        \left\|\nabla \fstar(x^{(k)})\right\|^2
        & =
        \widetilde{\mathcal O}\!\left(
            \frac{1}{K+1}
            +
            \frac{d\,\gamma_{T_K}(\lambda)}{K+1}
            \sum_{k=0}^{K}\frac{1}{k+1}
        \right) \\
        & =
        \widetilde{\mathcal O}\!\left(
            \frac{d\,\gamma_{T_K}(\lambda)}{K+1}
        \right).
    \end{align*}
The schedule \eqref{app:notes:eq:seBatchSchedule} satisfies $T_K=\Theta(d(K+1)^2)$, which proves the first rate in \eqref{app:notes:eq:seConvergenceRate}.
The squared-exponential information-gain bound \eqref{eq:se_information_gain_rate} gives $\gamma_{T_K}(\lambda)=\widetilde{\mathcal O}(1)$ and therefore the second rate.
\end{proof}

\begin{remark}
The central-difference construction of \cref{prop:se-two-point-gradient-error} gives $\rho=2/3$.
With
    \begin{equation*}
        \batchsize_k=2d\left\lceil(k+1)^{3/2}\right\rceil,
    \end{equation*}
\cref{app:notes:prop:sharedKernelRate} yields
    \begin{equation*}
        \min_{0\le k\le K}
        \left\|\nabla \fstar(x^{(k)})\right\|^2
        =
        \widetilde{\mathcal O}\!\left(
            d^{7/5}T_K^{-2/5}
        \right).
    \end{equation*}
This is the same two-point construction used for the Mat\'ern family; the high-order squared-exponential design gives the faster evaluation-budget exponent in \eqref{app:notes:eq:seConvergenceRate}.
\end{remark}

\subsubsection{Comparison with Wu et al.}
\label{app:convergence-wu-comparison}

The bounds of \cite{wu2023behavior} and those above both control the smallest squared gradient norm attained by the outer iterates and count every function evaluation.
In the noiseless setting, \cite[Corollary~1]{wu2023behavior} uses batches of size $d+1$ and obtains the rate $\mathcal O(d/n)$ in the total number $n$ of observations.
This agrees with \cref{thm:noiseless-interpolation-convergence} after identifying $n=T_K$ and letting the batch-optimization tolerance tend to zero.

The noisy results use different statistical assumptions.
\citeauthor{wu2023behavior} assume a Gaussian-process sample path with Gaussian observation noise; their gradient confidence factor grows logarithmically with the iteration count.
Here the objective is a fixed RKHS function, the noise is sub-Gaussian, and the confidence factor is controlled by $\gamma_t(\lambda)$.
Thus the comparison below concerns the algebraic dependence on dimension and total evaluations, with fixed noise and kernel parameters.

For the squared-exponential and Mat\'ern-$5/2$ kernels, the error-function bounds of \citet[Lemmas~4--5]{wu2023behavior} have batch-size exponent $1/2$; see the comparisons in \appref{app:central-differences}.
With observation-noise standard deviation $\sigma$ and the schedule $\batchsize_k\asymp d(k+1)^2$, their Corollary~2 gives
\begin{equation*}
    \min_{0\le k\le K}\|\nabla\fstar(x^{(k)})\|^2
    =\widetilde{\mathcal O}\!\left(
        \sigma d^{4/3}n^{-1/3}
    \right),
\end{equation*}
which is \cite[Corollary~2]{wu2023behavior}.
More generally, inserting the error-function exponent $\rho=1/2$ and a logarithmic confidence factor ($q=0$) into the shared calculation of \cref{app:notes:prop:sharedKernelRate} gives $a^\star=2$ and reproduces these algebraic powers.

For the squared-exponential kernel, the available error-function bounds give the following progression, up to logarithmic factors:
\begin{center}
\small
\begin{tabular}{@{}lccc@{}}
    \toprule
    error-function bound & $\rho$ & $a^\star$ & stationarity rate \\
    \midrule
    \citeauthor{wu2023behavior} & $1/2$ & $2$
    & $\widetilde{\mathcal O}(d^{4/3}T_K^{-1/3})$ \\
    two-point design & $2/3$ & $3/2$
    & $\widetilde{\mathcal O}(d^{7/5}T_K^{-2/5})$ \\
    high-order design & $1$ & $1$
    & $\widetilde{\mathcal O}(d^{3/2}T_K^{-1/2})$ \\
    \bottomrule
\end{tabular}
\end{center}
The stronger evaluation-budget exponents are accompanied by larger explicit powers of $d$.
For fixed $d$, the high-order design therefore improves the $T_K^{-1/3}$ rate of \citeauthor{wu2023behavior} to $T_K^{-1/2}$.

For the Mat\'ern-$5/2$ kernel, the central-difference analysis improves the error-function exponent from $1/2$ to $\rho_{5/2}=3/5$.
The resulting frequentist convergence rate in \cref{app:notes:cor:maternConvergenceRate} also contains the information-gain exponent $q_{5/2}=d/(d+5)$, whereas the Bayesian confidence factor of \citeauthor{wu2023behavior} is logarithmic.
The full convergence rates are therefore not directly ordered, even though the underlying error-function bound is sharper.
The same analysis covers noninteger Mat\'ern smoothness $\nu>1$ subject to the admissibility condition in \cref{app:notes:cor:maternConvergenceRate}; the assumptions of \cite{wu2023behavior} require four continuous kernel derivatives, and their explicit Mat\'ern bound is stated for $\nu=5/2$.

There is also a difference in design feasibility.
The error function of \cite{wu2023behavior} takes its infimum over designs in $\RR^d$, while the optimization domain is compact.
The constrained error functions used here restrict the reference designs to $\overline B_r$.
Once the corresponding design-size threshold is met, the reference designs lie in this ball, and \cref{lem:component-feasibility} makes both the reference designs and update segments feasible.

\section[Proofs and Additional Results for Local Regret]{PROOFS AND ADDITIONAL RESULTS FOR LOCAL REGRET}
\label{app:local-regret-proofs}

\appref{app:local-gap-recursion} derives the descent inequality on $\mathcal C_c$ and the resulting gap recursion under local gradient dominance.
\appref{app:cumulative-stationarity} and \appref{app:best-iterate-guarantees} give cumulative stationarity and best-iterate guarantees.
\appref{app:last-iterate-regret} shows how contraction discounts earlier gradient errors, and \appref{app:local-regret-schedules} translates this bound into evaluation-budget rates for growing batches.
\appref{app:cumulative-recommendation-regret} bounds cumulative recommendation regret, accounting for the evaluations spent at each recommendation.

Throughout this appendix, \cref{ass:rkhs-model,ass:optimization-regularity,ass:sequential-observations} hold, the regularization satisfies $\lambda>0$, and the step size is $1/L$.
We use the squared gradient-error bounds $\xi_k$ from \eqref{eq:local_gradient_error_envelope} and the value gaps $\Delta_k$ from \cref{sec:local-gradient-dominance}.
All arguments take place on the common event $\confEvent_\delta$ from \appref{app:noisy-convergence-feasibility}.

\subsection{Local Gap Recursion}
\label{app:local-gap-recursion}

\begin{lemma}\label{app:notes:lem:localPLRecursion}
Fix $K\geq0$ and suppose that \cref{ass:initial-sublevel-component} holds.
Then, on $\confEvent_\delta$, for every $k=0,\ldots,K$,
\begin{equation}\label{app:notes:eq:localDescent}
    \fstar(x^{(k+1)})
    \leq
    \fstar(x^{(k)})
    -\frac{1}{2L}\left\lVert\nabla \fstar(x^{(k)})\right\rVert^2
    +\frac{1}{2L}\xi_k.
\end{equation}
If, in addition, \cref{ass:local-gradient-dominance} holds, then
\begin{equation}\label{app:notes:eq:localPLRecursion}
    0\leq\Delta_{k+1}
    \leq
    \kappa\Delta_k+\frac{1}{2L}\xi_k.
\end{equation}
\end{lemma}

\begin{proof}
Fix $k\in\{0,\ldots,K\}$.
By \cref{lem:component-feasibility}, the update segment lies in $\mathcal C_c$ and $x^{(k)}+\overline B_r\subseteq\domain$.
The first inclusion allows us to apply \eqref{eq:inexact-descent-step}, while the second gives $\norm{e_k}^2\leq\xi_k$ by \eqref{eq:gibo-gradient-error-function}.
Together these bounds give \eqref{app:notes:eq:localDescent}.

Now suppose that \cref{ass:local-gradient-dominance} holds.
Subtracting $f^\diamond$ from \eqref{app:notes:eq:localDescent} and applying \eqref{eq:local_gradient_dominance} at $x^{(k)}\in\mathcal C_c$ gives
\begin{align*}
    \Delta_{k+1}
    &\leq \Delta_k-\frac{1}{2L}\norm{\nabla\fstar(x^{(k)})}^2+\frac{\xi_k}{2L}\\
    &\leq \left(1-\frac{\mu}{L}\right)\Delta_k+\frac{\xi_k}{2L}
    =\kappa\Delta_k+\frac{\xi_k}{2L}.
\end{align*}
Here we used the definition of $\kappa$ in \eqref{eq:local_gap_and_contraction}.
Since $x^{(k+1)}\in\mathcal C_c$, we also have $\Delta_{k+1}\geq0$.
\end{proof}

\subsection{Cumulative stationarity}
\label{app:cumulative-stationarity}

For smooth non-convex optimization, first-order convergence is commonly measured by the squared gradient norm.
Finite-time guarantees are often stated for the best iterate or for an iterate sampled from the optimization trajectory; see, for example, \cite[Theorem~2.1]{ghadimi2013stochastic}.
To measure stationarity along the entire GIBO trajectory, we define the \emph{cumulative stationarity measure}
\begin{equation}\label{app:notes:eq:cumulativeStationarity}
    \mathfrak S_K
    :=\sum_{k=0}^K
      \left\lVert\nabla \fstar(x^{(k)})\right\rVert^2.
\end{equation}
For a fixed trajectory on $\confEvent_\delta$, draw $J$ uniformly from $\{0,\ldots,K\}$.
Then
\begin{equation*}
    \EE_J\left[
        \left\lVert\nabla \fstar(x^{(J)})\right\rVert^2
    \right]
    =\frac{\mathfrak S_K}{K+1},
\end{equation*}
where the expectation is over $J$ only.
If $\mathfrak S_K=o(K)$, this expected squared gradient norm tends to zero.

Note that this is the analogue of the local regret introduced by \citet{hazan2017efficient} for online non-convex optimization, now for a fixed objective and using an ordinary gradient.
In contrast, the definition in \cite{hazan2017efficient} accommodates time-varying losses by applying projected gradients to sliding-window averages of the loss sequence.

Summing the descent inequality accumulates the squared gradient errors.
For \(K\geq0\), define their \emph{cumulative squared gradient-error bound} by
\begin{equation}\label{app:notes:eq:localCumulativeBias}
    \Xi_K:=\sum_{k=0}^K\xi_k.
\end{equation}
\begin{theorem}\label{app:notes:thm:cumulativeStationarity}
Fix $K\geq0$ and suppose that \cref{ass:initial-sublevel-component} holds.
Then, on $\confEvent_\delta$,
\begin{equation}\label{app:notes:eq:cumulativeStationarityBound}
    \mathfrak S_K
    \leq 2L\Delta_0+\Xi_K.
\end{equation}
For an anytime schedule, \(\mathfrak S_K=o(K)\) whenever \(\xi_k\to0\), and \(\mathfrak S_K\) is uniformly bounded in \(K\) whenever \(\sum_{k=0}^\infty\xi_k<\infty\).
\end{theorem}

\begin{proof}
By \cref{lem:component-feasibility}, the terminal iterate $x^{(K+1)}$ belongs to $\mathcal C_c$, so $\fstar(x^{(K+1)})\geq f^\diamond$.
Summing \eqref{app:notes:eq:localDescent} over $k=0,\ldots,K$ and rearranging gives
\begin{align*}
    \mathfrak S_K
    &\leq 2L\bigl(\fstar(x^{(0)})-\fstar(x^{(K+1)})\bigr)+\Xi_K \\
    &\leq 2L\Delta_0+\Xi_K,
\end{align*}
which proves \eqref{app:notes:eq:cumulativeStationarityBound}.

If \(\xi_k\to0\), then
\begin{equation*}
    \frac{\Xi_K}{K+1}
    =
    \frac{1}{K+1}\sum_{k=0}^K\xi_k
    \longrightarrow0
\end{equation*}
by Ces\`aro convergence.
Dividing \eqref{app:notes:eq:cumulativeStationarityBound} by \(K+1\) therefore gives
\begin{equation*}
    \frac{\mathfrak S_K}{K+1}
    \leq
    \frac{2L\Delta_0}{K+1}
    +\frac{\Xi_K}{K+1}
    \longrightarrow0,
\end{equation*}
so \(\mathfrak S_K=o(K)\).
Finally, if \(\sum_{k=0}^\infty\xi_k<\infty\), then
\begin{equation*}
    \sup_{K\geq0}\Xi_K
    \leq
    \sum_{k=0}^\infty\xi_k
    <\infty.
\end{equation*}
The uniform bound on \(\mathfrak S_K\) follows once more from \eqref{app:notes:eq:cumulativeStationarityBound}.
\end{proof}

\subsection{Best-iterate guarantees}
\label{app:best-iterate-guarantees}

Averaging the cumulative stationarity bound gives a guarantee for the smallest gradient norm along the trajectory.

\begin{corollary}\label{app:notes:cor:bestIterateStationarity}
Fix $K\geq0$ and suppose that \cref{ass:initial-sublevel-component} holds.
Then, on $\confEvent_\delta$,
\begin{equation}\label{app:notes:eq:bestIterateStationarity}
    \min_{0\leq k\leq K}
    \left\lVert\nabla \fstar(x^{(k)})\right\rVert^2
    \leq
    \frac{2L\Delta_0+\Xi_K}{K+1}.
\end{equation}
\end{corollary}

\begin{proof}
Every term in the sum defining \(\mathfrak S_K\) is at least its smallest term, hence
\begin{align*}
    (K+1)
    \min_{0\leq k\leq K}
    \left\lVert\nabla \fstar(x^{(k)})\right\rVert^2
    &\leq
    \sum_{k=0}^K
    \left\lVert\nabla \fstar(x^{(k)})\right\rVert^2 \\
    &=\mathfrak S_K.
\end{align*}
Dividing by \(K+1\) and applying \eqref{app:notes:eq:cumulativeStationarityBound} proves \eqref{app:notes:eq:bestIterateStationarity}.
\end{proof}

Using the local gradient-dominance inequality allows us to derive a bound on the function value from the preceding stationarity bound.

\begin{corollary}\label{app:notes:cor:bestIterateValueGap}
Fix $K\geq0$ and suppose that \cref{ass:initial-sublevel-component,ass:local-gradient-dominance} hold.
Then, on $\confEvent_\delta$,
\begin{equation}\label{app:notes:eq:bestIterateValueGap}
    \min_{0\leq k\leq K}\Delta_k
    \leq
    \frac{2L\Delta_0+\Xi_K}
         {2\mu(K+1)}.
\end{equation}
\end{corollary}

\begin{proof}
Choose an index
\begin{equation*}
    k_\ast\in
    \operatorname*{arg\,min}_{0\leq k\leq K}
    \left\lVert\nabla \fstar(x^{(k)})\right\rVert^2.
\end{equation*}
By \cref{lem:component-feasibility}, $x^{(k_\ast)}\in\mathcal C_c$, so \eqref{eq:local_gradient_dominance} gives
\begin{equation*}
    \Delta_{k_\ast}
    \leq
    \frac{1}{2\mu}
    \left\lVert\nabla \fstar(x^{(k_\ast)})\right\rVert^2.
\end{equation*}
The smallest value gap is no larger than the gap at this particular index.
Consequently,
\begin{align*}
    \min_{0\leq k\leq K}\Delta_k
    &\leq \Delta_{k_\ast} \\
    &\leq
    \frac{1}{2\mu}
    \min_{0\leq k\leq K}
    \left\lVert\nabla \fstar(x^{(k)})\right\rVert^2.
\end{align*}
Applying \eqref{app:notes:eq:bestIterateStationarity} proves \eqref{app:notes:eq:bestIterateValueGap}.
\end{proof}

This is an existence guarantee for a good iterate; it does not provide a rule for identifying that iterate from noisy observations.

\subsection{Last-iterate local simple regret}
\label{app:last-iterate-regret}

We now bound the gap of the current iterate, the recommendation specified in \cref{sec:performance-criteria}.
After \(K\) updates, this gap is
\begin{equation}\label{app:notes:eq:localSimpleRegret}
    r_K^{\mathrm{loc}}
    :=\fstar(x^{(K)})-f^\diamond
    =\Delta_K.
\end{equation}
Note that the auxiliary points queried within each batch serve to estimate the gradient and are not candidate recommendations in \eqref{app:notes:eq:localSimpleRegret}.
The use of recommended points is related to inference regret \citep[Section~2.3]{wang2017maxvalue}, which assesses a posterior-mean recommendation.

The following result bounds the quality of the point returned by GIBO for an arbitrary batch schedule.
\lastIterateLocalSimpleRegret*

\begin{proof}
Fix the horizon $K$ and prove \eqref{eq:last_iterate_convolution} with $k$ in place of $K$ by induction on $k=0,\ldots,K$.
For $k=0$, the sum is empty and the claimed inequality is just \(\Delta_0\leq\Delta_0\).

Suppose that the bound holds at some $k<K$.
Applying \eqref{app:notes:eq:localPLRecursion} at update $k$ and using the induction hypothesis with $\kappa\geq0$ gives
\begin{align*}
    \Delta_{k+1}
    &\leq
    \kappa\Delta_k+\frac{1}{2L}\xi_k \\
    &\leq
    \kappa^{k+1}\Delta_0
    +\frac{1}{2L}
      \sum_{j=0}^{k-1}\kappa^{k-j}\xi_j
    +\frac{1}{2L}\xi_k \\
    &=
    \kappa^{k+1}\Delta_0
    +\frac{1}{2L}
      \sum_{j=0}^{k}\kappa^{k-j}\xi_j.
\end{align*}
This proves the bound at $k+1$ and closes the induction.
\end{proof}

If $\xi_k$ eventually decreases, contraction suppresses early errors and one bound suffices for all later errors.
\begin{corollary}\label{cor:last-iterate-localized}
Under the assumptions of \cref{thm:last-iterate-local-simple-regret}, suppose that there is an index $j_0\geq0$ such that $\xi_j$ is non-increasing for $j\geq j_0$.
For $K\geq2j_0+1$, on $\confEvent_\delta$,
\begin{equation}\label{app:notes:eq:lastIterateLocalized}
    r_K^{\mathrm{loc}}
    \leq
    \kappa^K\Delta_0
    +\frac{\kappa^{\lfloor K/2\rfloor}}
          {2\mu}\xi_{\max}
    +\frac{1}{2\mu}
      \xi_{\lceil K/2\rceil}.
\end{equation}
\end{corollary}

\begin{proof}
Set $m:=\lceil K/2\rceil$ and split the convolution in \eqref{eq:last_iterate_convolution} into early and late errors:
\begin{equation*}
    \sum_{j=0}^{K-1}\kappa^{K-1-j}\xi_j
    =
    \sum_{j=0}^{m-1}\kappa^{K-1-j}\xi_j
    +
    \sum_{j=m}^{K-1}\kappa^{K-1-j}\xi_j.
\end{equation*}
For the first sum, use $\xi_j\leq\xi_{\max}$ from \eqref{eq:feasibility-error-bound} together with \(K-m=\lfloor K/2\rfloor\) to obtain
\begin{align*}
    \sum_{j=0}^{m-1}\kappa^{K-1-j}\xi_j
    &\leq
    \xi_{\max}
    \sum_{j=0}^{m-1}\kappa^{K-1-j} \\
    &=
    \xi_{\max}\kappa^{\lfloor K/2\rfloor}
    \sum_{r=0}^{m-1}\kappa^r \\
    &\leq
    \frac{\xi_{\max}}
         {1-\kappa}\kappa^{\lfloor K/2\rfloor}.
\end{align*}
Because \(m\geq j_0\), monotonicity gives \(\xi_j\leq\xi_m\) for every \(j\geq m\).
Therefore,
\begin{align*}
    \sum_{j=m}^{K-1}\kappa^{K-1-j}\xi_j
    &\leq
    \xi_m
    \sum_{j=m}^{K-1}\kappa^{K-1-j} \\
    &\leq
    \frac{\xi_m}{1-\kappa}.
\end{align*}
Substituting these two estimates into \eqref{eq:last_iterate_convolution} and using \(L(1-\kappa)=\mu\) proves \eqref{app:notes:eq:lastIterateLocalized}.
\end{proof}

In the convolution bound \eqref{eq:last_iterate_convolution}, $\kappa$ acts as a discounting factor for earlier errors, and for non-increasing errors the localized bound in \eqref{app:notes:eq:lastIterateLocalized} hence reflects the magnitude of the last errors instead of a running average over all errors.
For example, if \(\xi_k\asymp k^{-p}\) for some \(p>0\), then
\begin{equation*}
    r_K^{\mathrm{loc}}
    =\mathcal O\!\left(
        \mu^{-1}\xi_K
      \right).
\end{equation*}

Suppose instead that the errors satisfy a geometric bound $\xi_j\leq C\theta^j$ for some $\theta\in(\kappa,1)$ and $C>0$.
In this case we have
\begin{align*}
    \sum_{j=0}^{K-1}
    \kappa^{K-1-j}\xi_j
    &\leq
    C\theta^{K-1}
    \sum_{r=0}^{K-1}\left(\frac{\kappa}{\theta}\right)^r \\
    &\leq
    \frac{C\theta^K}{\theta-\kappa},
\end{align*}
so we find that
\begin{equation}\label{app:notes:eq:lastIterateGeometric}
    r_K^{\mathrm{loc}}
    \leq
    \kappa^K\Delta_0
    +\frac{C\theta^K}{2L(\theta-\kappa)}.
\end{equation}

Finally, note that the oracle best-iterate gap is bounded by $r_K^{\mathrm{loc}}$,
\begin{equation*}
    \min_{0\leq k\leq K}\Delta_k
    \leq\Delta_K
    =r_K^{\mathrm{loc}},
\end{equation*}
so \Cref{thm:last-iterate-local-simple-regret} provides also a bound for this quantity.

\subsection{Schedule- and kernel-dependent simple-regret rates}
\label{app:local-regret-schedules}

Growing batches reduce gradient error while contraction suppresses the effect of earlier updates.
We compare polynomial, stretched-exponential, and geometric growth in terms of the total evaluation budget, then substitute the kernel-specific error-function and information-gain exponents.

Batch \(K\) produces the iterate \(x^{(K+1)}\), so the recommendation after \(T_K\) evaluations has local simple regret \(r_{K+1}^{\mathrm{loc}}\).

Throughout this subsection, asymptotic rates are stated for fixed dimension and other problem and schedule parameters.
The notation $\widetilde{\mathcal O}$ suppresses polylogarithmic factors in the evaluation budget and constants depending on these fixed parameters.
The displayed powers of $d$ retain factors from gradient estimation and batch allocation.
Additional dimension dependence may enter through information gain and implicit constants.
We sometimes explicitly show the information-gain factor.

Fix \(\rho\in(0,1]\) and suppose that the error function satisfies
\begin{equation}\label{app:notes:eq:lastIterateRateInputs}
    E_{d,\lambda}(\batchsize;\overline B_r)
    =\widetilde{\mathcal O}\!\left(
        d^{1+\rho}\batchsize^{-\rho}
      \right).
\end{equation}
For the normalized kernels considered here, \(\gamma_t(\lambda)\geq\gamma_1(\lambda)>0\) for \(t\geq1\).
Combining \eqref{app:notes:eq:lastIterateRateInputs} with the definition of $\overline\beta_t(\delta)$ gives the squared gradient-error bound
\begin{equation}\label{app:notes:eq:genericLastIterateBiasRate}
    \xi_k
    =\widetilde{\mathcal O}\!\left(
        d^{1+\rho}\gamma_{T_k}(\lambda)\batchsize_k^{-\rho}
      \right).
\end{equation}

\subsubsection{Rates for generic schedules}
\label{app:generic-last-iterate-schedules}

\paragraph{Polynomial schedule}

\begin{restatable}{proposition}{polynomialLastIterateRegret}
\label{prop:polynomial-last-iterate-regret}
Suppose that \cref{ass:rkhs-model,ass:optimization-regularity,ass:sequential-observations,ass:initial-sublevel-component,ass:local-gradient-dominance} hold.
Assume \eqref{app:notes:eq:lastIterateRateInputs} for some $\rho\in(0,1]$.
For $a>0$, use the schedule
\begin{equation}
    \batchsize_k=2d\left\lceil(k+1)^a\right\rceil.
\end{equation}
Then, on $\confEvent_\delta$,
\begin{equation}
    r_{K+1}^{\mathrm{loc}}
    =\widetilde{\mathcal O}\!\left(
        d^{1+\rho}\gamma_{T_K}(\lambda)
        T_K^{-\frac{a\rho}{a+1}}
      \right).
    \label{eq:polynomial_last_iterate_regret_rate}
\end{equation}
\end{restatable}

\begin{proof}
Under \eqref{eq:polynomial_batch_schedule},
\begin{equation*}
    T_k=\Theta\!\left(d(k+1)^{a+1}\right).
\end{equation*}
For \(0\leq k\leq K\), monotonicity of the maximum information gain and \eqref{app:notes:eq:genericLastIterateBiasRate} give
\begin{equation*}
    \xi_k
    =\widetilde{\mathcal O}\!\left(
        d\,\gamma_{T_K}(\lambda)(k+1)^{-a\rho}
      \right).
\end{equation*}
The suppressed polylogarithmic factors may be bounded by their terminal values.
Apart from this common factor, the sequence on the right is non-increasing.
Applying the convolution split from the proof of \eqref{app:notes:eq:lastIterateLocalized} to this upper bound yields
\begin{equation*}
    r_{K+1}^{\mathrm{loc}}
    =\widetilde{\mathcal O}\!\left(
        d\,\gamma_{T_K}(\lambda)(K+1)^{-a\rho}
      \right).
\end{equation*}
Since
\begin{equation*}
    K+1
    =\Theta\!\left((T_K/d)^{1/(a+1)}\right),
\end{equation*}
we obtain
\begin{equation*}
    r_{K+1}^{\mathrm{loc}}
    =\widetilde{\mathcal O}\!\left(
        d^{1+\rho-\frac{\rho}{a+1}}
        \gamma_{T_K}(\lambda)
        T_K^{-\frac{a\rho}{a+1}}
      \right),
\end{equation*}
and \(d^{1+\rho-\rho/(a+1)}\leq d^{1+\rho}\).
This proves \eqref{eq:polynomial_last_iterate_regret_rate}.
\end{proof}

To arrive at a power-law rate, we need to make an assumption of the growth behaviour of the maximum information gain.
Suppose that for some \(q\in[0,\rho)\), we have
\begin{equation*}
    \gamma_t(\lambda)=\widetilde{\mathcal O}(t^q),
\end{equation*}
then \eqref{eq:polynomial_last_iterate_regret_rate} becomes
\begin{equation*}
    r_{K+1}^{\mathrm{loc}}
    =\widetilde{\mathcal O}\!\left(
        d^{1+\rho}
        T_K^{-\left(\frac{a\rho}{a+1}-q\right)}
      \right),
\end{equation*}
which decays whenever \(a>q/(\rho-q)\).
The same strict inequality ensures $\xi_{\max}<\infty$ for the polynomial schedules in \cref{prop:polynomial-last-iterate-regret,app:notes:prop:polynomialRecommendationRegretRate}.
Indeed, $T_k=\Theta(d(k+1)^{a+1})$ and \eqref{app:notes:eq:genericLastIterateBiasRate} give
\begin{equation*}
    \xi_k=\widetilde{\mathcal O}\!\left(
        d^{1+q}(k+1)^{q(a+1)-a\rho}
    \right).
\end{equation*}
For $a>q/(\rho-q)$, the exponent is negative, so $\xi_k\to0$ and $\sup_{k\geq0}\xi_k<\infty$.
At equality, the suppressed logarithmic factors may grow, so this bound does not ensure a finite supremum.
A natural finite choice for $a$ is the schedule already used for the stationarity rates in \cref{app:notes:prop:sharedKernelRate},
\begin{equation}\label{app:notes:eq:canonicalLastIteratePolynomialSchedule}
    a=a^\star:=\frac{1+q}{\rho-q}.
\end{equation}
For this choice, relaxing the exponent gives the simplified upper bound
\begin{equation}\label{app:notes:eq:canonicalPolynomialLastIterateRate}
    r_{K+1}^{\mathrm{loc}}
    =\widetilde{\mathcal O}\!\left(
        d^{1+\rho}T_K^{-\frac{\rho-q}{2}}
      \right).
\end{equation}
Indeed, the exact evaluation-budget exponent is $(\rho-q)/(1+\rho)\geq(\rho-q)/2$.
Note that the canonical exponent \(a^\star\) depends only on the kernel rate parameters \(\rho\) and \(q\), and not on the gradient-dominance contraction \(\kappa\).

\paragraph{Stretched-exponential schedule}
Next, we consider a stretched-exponential schedule, whose exponent grows as a sublinear power of the iteration count.
\begin{restatable}{proposition}{stretchedExponentialLastIterateRegret}
\label{prop:stretched-exponential-last-iterate-regret}
Suppose that \cref{ass:rkhs-model,ass:optimization-regularity,ass:sequential-observations,ass:initial-sublevel-component,ass:local-gradient-dominance} hold.
Assume \eqref{app:notes:eq:lastIterateRateInputs} for some $\rho\in(0,1]$.
For $\tau>0$ and $s\in(0,1)$, use the schedule
\begin{equation}
    \batchsize_k
    =2d\left\lceil
        \exp\!\left(\tau(k+1)^s\right)
      \right\rceil.
\end{equation}
Then, on $\confEvent_\delta$,
\begin{equation}
    r_{K+1}^{\mathrm{loc}}
    =\widetilde{\mathcal O}\!\left(
        d^{1+\rho}\gamma_{T_K}(\lambda)T_K^{-\rho}
      \right).
    \label{eq:stretched_exponential_last_iterate_regret_rate}
\end{equation}
\end{restatable}

\begin{proof}
Integral comparison and L'H\^opital's rule give
\begin{equation}\label{app:notes:eq:stretchedExponentialSampleCount}
    T_k
    =\Theta\!\left(
        d(k+1)^{1-s}\exp\!\left(\tau(k+1)^s\right)
      \right).
\end{equation}
Indeed,
\begin{equation*}
    \int_1^x \exp(\tau t^s)\,\mathrm dt
    \sim
    \frac{1}{\tau s}x^{1-s}\exp(\tau x^s),
\end{equation*}
and the contribution of the ceilings is negligible.
Substituting the schedule into \eqref{app:notes:eq:genericLastIterateBiasRate} and using monotonicity of the maximum information gain yields, uniformly for \(0\leq k\leq K\),
\begin{equation}\label{app:notes:eq:stretchedExponentialBiasInIterations}
    \xi_k
    =\widetilde{\mathcal O}\!\left(
        d\,\gamma_{T_K}(\lambda)
        \exp\!\left(-\tau\rho(k+1)^s\right)
      \right).
\end{equation}

It remains to check that the convolution in \eqref{eq:last_iterate_convolution} preserves this order.
The polylogarithmic factors in \eqref{app:notes:eq:stretchedExponentialBiasInIterations} can be bounded by fixed powers of \(k+1\) and \(\log(d+1)\).
It therefore suffices to consider a sequence of the form
\begin{equation*}
    v_k=(k+1)^p
    \exp\!\left(-\tau\rho(k+1)^s\right),
    \qquad p\geq0.
\end{equation*}
Its consecutive ratios satisfy
\begin{equation*}
    \frac{v_{k-1}}{v_k}
    =\left(\frac{k}{k+1}\right)^p
    \exp\!\left(
        \tau\rho\bigl((k+1)^s-k^s\bigr)
      \right)
    \longrightarrow 1.
\end{equation*}
Suppose first that \(\kappa>0\), choose \(\chi\in(1,\kappa^{-1})\), and then choose \(k_0\) such that \(v_{k-1}\leq\chi v_k\) for every \(k\geq k_0+1\).
Repeated application of this inequality gives
\begin{align*}
    \sum_{j=k_0}^{K}\kappa^{K-j}v_j
    &\leq
    v_K\sum_{i=0}^{K-k_0}(\kappa\chi)^i
    \leq \frac{v_K}{1-\kappa\chi}.
\end{align*}
The finite prefix \(j<k_0\), together with the initial-value term \(\kappa^{K+1}\Delta_0\), contributes \(\mathcal O(\kappa^K)\), which is \(o(v_K)\) because \(s<1\).
The same conclusion is immediate when \(\kappa=0\).
Hence the convolution of the squared gradient-error bounds is \(\mathcal O(v_K)\), up to the factors already suppressed in \eqref{app:notes:eq:stretchedExponentialBiasInIterations}, and \eqref{eq:last_iterate_convolution} gives
\begin{equation*}
    r_{K+1}^{\mathrm{loc}}
    =\widetilde{\mathcal O}\!\left(
        d\,\gamma_{T_K}(\lambda)
        \exp\!\left(-\tau\rho(K+1)^s\right)
      \right).
\end{equation*}
Finally, \eqref{app:notes:eq:stretchedExponentialSampleCount} implies that every fixed power of \(K+1\) is polylogarithmic in \(T_K\), and
\begin{equation*}
    d\exp\!\left(-\tau\rho(K+1)^s\right)
    =\widetilde{\mathcal O}\!\left(
        d^{1+\rho}T_K^{-\rho}
      \right).
\end{equation*}
This proves \eqref{eq:stretched_exponential_last_iterate_regret_rate}.
\end{proof}

The stretched-exponential schedule grows faster than every fixed power of \(k\), while its relative increase between consecutive iterations vanishes.
In particular,
\begin{equation*}
    \frac{\batchsize_{k+1}}{\batchsize_k}\longrightarrow1,
    \qquad
    \frac{T_k}{\batchsize_k}=\Theta\!\left((k+1)^{1-s}\right).
\end{equation*}
The second relation shows that \(T_k/\batchsize_k\) is polylogarithmic in \(T_k\), so the rate in \eqref{eq:stretched_exponential_last_iterate_regret_rate} retains the exponent \(\rho\) outside the information-gain factor without requiring knowledge of \(\kappa\).
If \(\gamma_t(\lambda)=\widetilde{\mathcal O}(t^q)\), this becomes the evaluation-budget exponent \(\rho-q\).
Ignoring the logarithmic factors already present in the information-gain and error-function bounds, the schedule contributes, up to a constant depending only on \(s\), the factor
\begin{equation*}
    \tau^{-\rho/s}
    \bigl[\log(T_K/d)\bigr]^{\rho(1-s)/s}.
\end{equation*}
Thus smaller values of \(\tau\) produce slower finite-horizon growth at the cost of a larger rate constant.
For example, \(s=1/2\) gives \(\batchsize_k\asymp d\exp(\tau\sqrt{k})\) and contributes a factor proportional to \(\tau^{-2\rho}\bigl[\log(T_K/d)\bigr]^\rho\).

\paragraph{Geometric schedule} Finally, we consider a classic geometric schedule.
\begin{proposition}\label{app:notes:prop:geometricLastIterateRate}
Suppose that \cref{ass:initial-sublevel-component,ass:local-gradient-dominance} hold.
Fix $\rho\in(0,1]$ and assume \eqref{app:notes:eq:lastIterateRateInputs}.
For $\theta\in(\kappa,1)$, use the geometric schedule
\begin{equation}\label{app:notes:eq:geometricBatchSchedule}
    \batchsize_k
    =2d\left\lceil\theta^{-k/\rho}\right\rceil.
\end{equation}
Then, on \(\confEvent_\delta\),
\begin{equation}\label{app:notes:eq:geometricLastIterateRate}
    r_{K+1}^{\mathrm{loc}}
    =\widetilde{\mathcal O}\!\left(
        d^{1+\rho}\gamma_{T_K}(\lambda)T_K^{-\rho}
      \right).
\end{equation}
\end{proposition}

\begin{proof}
The final batch is a constant fraction of the total evaluation count, and hence
\begin{equation*}
    T_k=\Theta(\batchsize_k)
    =\Theta\!\left(d\theta^{-k/\rho}\right).
\end{equation*}
For \(0\leq k\leq K\), equation~\eqref{app:notes:eq:genericLastIterateBiasRate} and monotonicity of the maximum information gain therefore give constants \(C>0\) and \(p\geq0\) such that
\begin{equation*}
    \xi_k
    \leq
    C d\,\gamma_{T_K}(\lambda)
    \theta^k(k+1)^p\bigl(\log(d+1)\bigr)^p.
\end{equation*}
The last two factors account for the polylogarithmic terms suppressed in \eqref{app:notes:eq:genericLastIterateBiasRate}.
The geometric-series calculation leading to \eqref{app:notes:eq:lastIterateGeometric}, with the polynomial factor retained, gives
\begin{align*}
    \sum_{j=0}^{K}
    \kappa^{K-j}\xi_j
    &\leq
    C d\,\gamma_{T_K}(\lambda)
    \theta^K(K+1)^p\bigl(\log(d+1)\bigr)^p
    \sum_{s=0}^{K}\left(\frac{\kappa}{\theta}\right)^s \\
    &=\widetilde{\mathcal O}\!\left(
        d\,\gamma_{T_K}(\lambda)\theta^K
      \right).
\end{align*}
Applying \eqref{eq:last_iterate_convolution} at index \(K+1\) and absorbing the term \(\kappa^{K+1}\Delta_0\) gives
\begin{equation*}
    r_{K+1}^{\mathrm{loc}}
    =\widetilde{\mathcal O}\!\left(
        d\,\gamma_{T_K}(\lambda)\theta^K
      \right).
\end{equation*}
Finally,
\begin{equation*}
    \theta^K
    =\Theta\!\left(
        d^\rho T_K^{-\rho}
      \right),
\end{equation*}
which proves \eqref{app:notes:eq:geometricLastIterateRate}.
\end{proof}

The geometric schedule provides a benchmark in which \(\batchsize_K=\Theta(T_K)\).
It retains the exponent \(\rho\) outside the information-gain factor without the schedule-induced logarithmic factor of the stretched-exponential schedule.
Under \(\gamma_t(\lambda)=\widetilde{\mathcal O}(t^q)\), this again gives the evaluation-budget exponent \(\rho-q\).
The schedule uses only \(\Theta(\log T_K)\) outer iterations, and its base must satisfy \(\theta>\kappa\).

For both stretched-exponential and geometric schedules, $T_k/\batchsize_k$ grows at most polylogarithmically in $T_k$.
Thus, if $\gamma_t(\lambda)=\widetilde{\mathcal O}(t^q)$ with $q<\rho$, \eqref{app:notes:eq:genericLastIterateBiasRate} gives $\xi_k=\widetilde{\mathcal O}(T_k^{q-\rho})$.
In particular, $\xi_{\max}<\infty$.

\subsubsection{Kernel-dependent rates}
\label{app:kernel-last-iterate-rates}
We next substitute the kernel exponents from the convergence results.
All rates below hold on $\confEvent_\delta$.
For a Mat\'ern-\(\nu\) kernel, let \(\rho_\nu\) be as in \eqref{eq:matern_exponents} and set $q_\nu=d/(2\nu+d)$.

\maternLastIterateRegret*

\begin{proof}
Proposition~\ref{prop:matern-gradient-error} gives \eqref{app:notes:eq:lastIterateRateInputs} with $\rho=\rho_\nu$, and \eqref{eq:matern_information_gain_rate} gives $\gamma_t(\lambda)=\widetilde{\mathcal O}(t^{q_\nu})$.
For the polynomial schedule, apply \cref{prop:polynomial-last-iterate-regret} with $a=a_\nu^\star=(1+q_\nu)/(\rho_\nu-q_\nu)$.
Its evaluation-budget exponent satisfies
\[
    \frac{a_\nu^\star\rho_\nu}{a_\nu^\star+1}
    =q_\nu+\frac{\rho_\nu-q_\nu}{1+\rho_\nu}
    \geq\frac{3\rho_\nu+2q_\nu}{5},
\]
where the inequality uses $\rho_\nu\leq2/3$ and $q_\nu<\rho_\nu$.
The dimension factor is at most $d^{1+\rho_\nu}\leq d^{5/3}$.
These two bounds give the information-gain-explicit rate in \eqref{eq:matern_polynomial_last_iterate_rate}.
Substituting $\gamma_{T_K}(\lambda)=\widetilde{\mathcal O}(T_K^{q_\nu})$ gives the stated power-law exponent $\tfrac35(\rho_\nu-q_\nu)$.

For the stretched-exponential schedule, \cref{prop:stretched-exponential-last-iterate-regret} gives the factor $d^{1+\rho_\nu}\gamma_{T_K}(\lambda)T_K^{-\rho_\nu}$.
The same dimension bound and information-gain substitution give \eqref{eq:matern_stretched_last_iterate_rate}.
\end{proof}
The stretched-exponential schedule gives $r_{K+1}^{\mathrm{loc}}=\widetilde{\mathcal O}(T_K^{-1/2})$ whenever $\rho_\nu-q_\nu\geq1/2$, with dimension fixed.
A sufficient condition is $\nu>3$ and $\nu\geq5d/2$, retaining the restriction $\nu\notin\NN$, since then $\rho_\nu=2/3$ and $q_\nu\leq1/6$.

\seLastIterateRegret*

\begin{proof}
Proposition~\ref{prop:se-gradient-error} gives \eqref{app:notes:eq:lastIterateRateInputs} with $\rho=1$, and \eqref{eq:se_information_gain_rate} gives $\gamma_t(\lambda)=\widetilde{\mathcal O}(1)$.
Thus $q=0$ and the canonical polynomial exponent is $a^\star=1$.
Retaining the dimension exponent from the proof of \cref{prop:polynomial-last-iterate-regret} gives
\[
    1+\rho-\frac{\rho}{a+1}=\frac32,
    \qquad
    \frac{a\rho}{a+1}=\frac12.
\]
Hence that proof yields $\widetilde{\mathcal O}(d^{3/2}\gamma_{T_K}(\lambda)T_K^{-1/2})$, as asserted in \eqref{eq:se_polynomial_last_iterate_rate}.
For the stretched-exponential schedule, substituting $\rho=1$ into \cref{prop:stretched-exponential-last-iterate-regret} gives $\widetilde{\mathcal O}(d^2\gamma_{T_K}(\lambda)T_K^{-1})$.
The information-gain bound then gives the second rate in each display.
\end{proof}
For fixed dimension and all other parameters, \Cref{eq:confidence_information_gain_bound,eq:se_information_gain_rate,eq:se_gradient_error_rate} give $\xi_k=\mathcal O(d^2(\log T_k)^{d+5}/\batchsize_k)$.
The convolution argument in the proof of \cref{prop:stretched-exponential-last-iterate-regret} preserves this batch-size bound.
Using $T_K/\batchsize_K=\mathcal O((\log T_K)^{(1-s)/s})$ then gives, on $\confEvent_\delta$,
\begin{equation}\label{app:eq:se-last-iterate-batch-rate}
    r_{K+1}^{\mathrm{loc}}
    =\mathcal O\!\left(
        \frac{d^2(\log T_K)^{d+5}}{\batchsize_K}
      \right)
    =\mathcal O\!\left(
        \frac{d^2(\log T_K)^{d+4+1/s}}{T_K}
      \right).
\end{equation}
In particular, $s=1/2$ gives $\mathcal O(d^2(\log T_K)^{d+6}/T_K)$.

The geometric schedule gives the same powers of the evaluation budget.
\begin{corollary}\label{cor:geometric-kernel-last-iterate-regret}
Under the assumptions of \cref{cor:matern-last-iterate-regret}, the geometric schedule \eqref{app:notes:eq:geometricBatchSchedule} with $\rho=\rho_\nu$ and $\theta\in(\kappa,1)$ gives \eqref{eq:matern_stretched_last_iterate_rate} on $\confEvent_\delta$.
Under the assumptions of \cref{cor:se-last-iterate-regret}, the same schedule with $\rho=1$ and $\theta\in(\kappa,1)$ gives \eqref{eq:se_stretched_last_iterate_rate} on $\confEvent_\delta$.
\end{corollary}

\begin{proof}
Proposition~\ref{app:notes:prop:geometricLastIterateRate} gives $\widetilde{\mathcal O}(d^{1+\rho}\gamma_{T_K}(\lambda)T_K^{-\rho})$.
For Mat\'ern kernels, set $\rho=\rho_\nu$, use $1+\rho_\nu\leq5/3$, and substitute $\gamma_{T_K}(\lambda)=\widetilde{\mathcal O}(T_K^{q_\nu})$.
For the squared-exponential kernel, set $\rho=1$ and substitute $\gamma_{T_K}(\lambda)=\widetilde{\mathcal O}(1)$.
\end{proof}

For the common half-integer Mat\'ern kernels, the kernel-specific exponents and dimension bounds give the following rates.
For Mat\'ern kernels, the polynomial column uses the canonical exponent $a_\nu^\star$ and retains the exponent $(\rho_\nu-q_\nu)/(1+\rho_\nu)$ and dimension factor $d^{1+\rho_\nu}$ before the uniform bounds used in \cref{cor:matern-last-iterate-regret}.
The stretched-exponential and geometric schedules have the same rate in \(\widetilde{\mathcal O}\) notation and therefore share the final column.

\begin{center}
\scriptsize
\begin{tabular}{@{}lccc@{}}
    \toprule
    kernel & \(d_{\max}\) & polynomial schedule
    & \shortstack{stretched-exponential\\or geometric schedule} \\
    \midrule
    squared exponential
    & --
    & \(\widetilde{\mathcal O}(d^{3/2}T_K^{-1/2})\)
    & \(\widetilde{\mathcal O}(d^2T_K^{-1})\) \\[1.2ex]
    Mat\'ern-\(3/2\)
    & \(1\)
    & \(\widetilde{\mathcal O}\!\left(
        d^{4/3}T_K^{-\frac{3-2d}{4(d+3)}}\right)\)
    & \(\widetilde{\mathcal O}\!\left(
        d^{4/3}T_K^{-\frac{3-2d}{3(d+3)}}\right)\) \\[1.2ex]
    Mat\'ern-\(5/2\)
    & \(7\)
    & \(\widetilde{\mathcal O}\!\left(
        d^{8/5}T_K^{-\frac{15-2d}{8(d+5)}}\right)\)
    & \(\widetilde{\mathcal O}\!\left(
        d^{8/5}T_K^{-\frac{15-2d}{5(d+5)}}\right)\) \\[1.2ex]
    Mat\'ern-\(7/2\)
    & \(13\)
    & \(\widetilde{\mathcal O}\!\left(
        d^{5/3}T_K^{-\frac{14-d}{5(d+7)}}\right)\)
    & \(\widetilde{\mathcal O}\!\left(
        d^{5/3}T_K^{-\frac{14-d}{3(d+7)}}\right)\) \\
    \bottomrule
\end{tabular}
\end{center}

As in the stationarity analysis, the Mat\'ern rates deteriorate near the admissibility threshold \(q_\nu=\rho_\nu\); at fixed low dimension they are substantially faster.

\subsection{Cumulative recommendation regret}
\label{app:cumulative-recommendation-regret}

We use the recommendation sequence from \cref{sec:performance-criteria}: throughout batch \(k\), the recommendation is the pre-update iterate \(x^{(k)}\).
For \(t=0,\ldots,T_K-1\), the recommendation available before evaluation \(t+1\) is
\begin{equation}\label{app:notes:eq:giboRecommendationSequence}
    x_t^{\mathrm{rec}}:=x^{(k)}
    \qquad\text{whenever}\qquad
    T_{k-1}\leq t<T_k.
\end{equation}
The cumulative recommendation regret after batch \(K\) is then
\begin{align}
    R_{T_K}^{\mathrm{rec}}
    &:=
    \sum_{t=0}^{T_K-1}
    \bigl(\fstar(x_t^{\mathrm{rec}})-f^\diamond\bigr)
    \label{app:notes:eq:cumulativeRecommendationRegret}\\
    &=
    \sum_{k=0}^{K}\batchsize_k\Delta_k.
    \label{app:notes:eq:cumulativeRecommendationRegretBatches}
\end{align}
The factor \(\batchsize_k\) counts the evaluations spent before the recommendation changes.
Standard cumulative query regret sums the value gaps at all queried points \citep{srinivas2010gaussian}.
Our criterion instead measures the gaps at the incumbents, while auxiliary queries serve to estimate their gradients.

The batch weights in \eqref{app:notes:eq:cumulativeRecommendationRegretBatches} can amplify both the initial gap and the effect of earlier gradient errors.
The following result controls these two contributions for any schedule whose growth is compatible with the gradient-dominance contraction.

\begin{restatable}{theorem}{cumulativeRecommendationRegret}
\label{thm:cumulative-recommendation-regret}
Suppose that \cref{ass:rkhs-model,ass:optimization-regularity,ass:sequential-observations,ass:initial-sublevel-component,ass:local-gradient-dominance} hold.
Define
\begin{equation}
    S:=\sum_{k=0}^{\infty}\batchsize_k\kappa^k,
    \qquad
    \Psi:=\sup_{j\geq0}(1-\kappa)
      \sum_{i=0}^{\infty}
      \frac{\batchsize_{j+1+i}}{\batchsize_j}\kappa^i.
    \label{eq:cumulative_recommendation_schedule_constants}
\end{equation}
If $S<\infty$ and $\Psi<\infty$, then, on $\confEvent_\delta$, for every $K\geq0$,
\begin{equation}
    R_{T_K}^{\mathrm{rec}}
    \leq S\Delta_0
    +\frac{\Psi}{2\mu}
      \sum_{j=0}^{K-1}\batchsize_j\xi_j.
    \label{eq:cumulative_recommendation_bound}
\end{equation}
The sum is zero when $K=0$, and $\kappa^0=1$, including when $\kappa=0$.
\end{restatable}

\begin{proof}
Apply \eqref{eq:last_iterate_convolution} at each index \(k\), multiply by \(\batchsize_k\), and sum over \(k=0,\ldots,K\).
This gives
\begin{align}
    R_{T_K}^{\mathrm{rec}}
    &\leq
    \Delta_0\sum_{k=0}^{K}\batchsize_k\kappa^k
    +\frac{1}{2L}
      \sum_{k=0}^{K}\batchsize_k
      \sum_{j=0}^{k-1}\kappa^{k-1-j}\xi_j.
      \label{app:notes:eq:cumulativeRecommendationProofStart}
\end{align}
The first term is at most \(S\Delta_0\).
For the second term, interchange the order of summation and set \(i=k-1-j\) to obtain
\begin{align*}
    \sum_{k=0}^{K}\batchsize_k
      \sum_{j=0}^{k-1}\kappa^{k-1-j}\xi_j
    &=
    \sum_{j=0}^{K-1}\xi_j
      \sum_{k=j+1}^{K}\batchsize_k\kappa^{k-1-j}\\
    &=
    \sum_{j=0}^{K-1}\xi_j
      \sum_{i=0}^{K-1-j}\batchsize_{j+1+i}\kappa^i.
\end{align*}
All summands are nonnegative.
Extending the inner sum to infinity and using the definition of \(\Psi\) gives
\begin{equation*}
    \sum_{i=0}^{K-1-j}\batchsize_{j+1+i}\kappa^i
    \leq
    \frac{\Psi}{1-\kappa}\batchsize_j.
\end{equation*}
Substitution into \eqref{app:notes:eq:cumulativeRecommendationProofStart}, together with \(L(1-\kappa)=\mu\), proves \eqref{eq:cumulative_recommendation_bound}.
\end{proof}

The constant \(S\) controls the cumulative contribution of the initial gap.
The constant \(\Psi\) controls how the future batch sizes amplify a gradient error made at the current update.
Once these schedule effects are bounded, the kernel and acquisition enter only through the weighted sum of squared gradient-error bounds \(\sum_j \batchsize_j\xi_j\).

For the schedules considered below, we obtain cumulative rates by summing the last-iterate bounds over the successive prefixes.
We enlarge the implicit constants in these bounds to include the finitely many initial indices.
We start with polynomial batch growth.

\begin{proposition}\label{app:notes:prop:polynomialRecommendationRegretRate}
Suppose that \cref{ass:initial-sublevel-component,ass:local-gradient-dominance} hold.
Fix \(\rho\in(0,1]\) and assume \eqref{app:notes:eq:lastIterateRateInputs}.
Use the polynomial schedule
\begin{equation*}
    \batchsize_k=2d\left\lceil(k+1)^a\right\rceil
\end{equation*}
with \(a>0\).
Then, on \(\confEvent_\delta\),
\begin{equation}\label{app:notes:eq:polynomialRecommendationRegretRate}
    R_{T_K}^{\mathrm{rec}}
    =\widetilde{\mathcal O}\!\left(
        d^{1+\rho}
        \gamma_{T_K}(\lambda)
        T_K^{\,1-\frac{a\rho}{a+1}}
      \right).
\end{equation}
\end{proposition}

\begin{proof}
The recommendation during batch $k$ uses only the preceding $T_{k-1}$ evaluations.
Apply the proof of \cref{prop:polynomial-last-iterate-regret} at each prefix, retaining its bound in terms of the iteration count:
\begin{equation*}
    \Delta_k=r_k^{\mathrm{loc}}
    =\widetilde{\mathcal O}\!\left(
        d\,\gamma_{T_{k-1}}(\lambda)k^{-a\rho}
      \right),
    \qquad 1\leq k\leq K.
\end{equation*}
Here $T_{k-1}=\Theta(dk^{a+1})$.
The shift from batch $k-1$ to batch $k$ changes the batch size by at most a constant:
\begin{equation*}
    \frac{\batchsize_k}{\batchsize_{k-1}}
    \leq 2\left(\frac{k+1}{k}\right)^a
    \leq 2^{a+1}.
\end{equation*}
Since $\batchsize_{k-1}=\Theta(dk^a)$, multiplication by $\batchsize_k$ and monotonicity of the maximum information gain give
\begin{equation*}
    \batchsize_k\Delta_k
    =\widetilde{\mathcal O}\!\left(
        d^2\gamma_{T_K}(\lambda)k^{a(1-\rho)}
      \right).
\end{equation*}
Bound the suppressed logarithmic factors by their terminal values and sum these prefix bounds in \eqref{app:notes:eq:cumulativeRecommendationRegretBatches}.
Because $a(1-\rho)\geq0$, this yields
\begin{equation*}
    R_{T_K}^{\mathrm{rec}}
    =\batchsize_0\Delta_0+\sum_{k=1}^{K}\batchsize_k\Delta_k
    =\widetilde{\mathcal O}\!\left(
        d\Delta_0+d^2\gamma_{T_K}(\lambda)(K+1)^{a(1-\rho)+1}
      \right).
\end{equation*}
The initial term is absorbed into the second term.
Substituting $K+1=\Theta((T_K/d)^{1/(a+1)})$ gives the sharper intermediate rate
\begin{equation*}
    R_{T_K}^{\mathrm{rec}}
    =\widetilde{\mathcal O}\!\left(
        d^{1+\rho-\rho/(a+1)}\gamma_{T_K}(\lambda)
        T_K^{1-a\rho/(a+1)}
      \right).
\end{equation*}
The stated bound follows from $d^{1+\rho-\rho/(a+1)}\leq d^{1+\rho}$.
\end{proof}

If \(\gamma_t(\lambda)=\widetilde{\mathcal O}(t^q)\) for \(q\in[0,\rho)\), then \eqref{app:notes:eq:polynomialRecommendationRegretRate} becomes
\begin{equation*}
    R_{T_K}^{\mathrm{rec}}
    =\widetilde{\mathcal O}\!\left(
        d^{1+\rho}
        T_K^{\,1-\left(\frac{a\rho}{a+1}-q\right)}
      \right).
\end{equation*}
This rate is sublinear precisely when \(a>q/(\rho-q)\), which is also the condition under which the corresponding last-iterate local simple regret decays.
For the canonical choice \(a=a^\star\) in \eqref{app:notes:eq:canonicalLastIteratePolynomialSchedule}, the two rates take the parallel information-gain-explicit form
\begin{align*}
    r_{K+1}^{\mathrm{loc}}
    &=\widetilde{\mathcal O}\!\left(
        d^{1+\rho}\gamma_{T_K}(\lambda)
        T_K^{-\frac{\rho+q}{2}}
      \right),
    \\
    R_{T_K}^{\mathrm{rec}}
    &=\widetilde{\mathcal O}\!\left(
        d^{1+\rho}\gamma_{T_K}(\lambda)
        T_K^{1-\frac{\rho+q}{2}}
      \right),
\end{align*}
because the exact exponent outside the information-gain factor satisfies
\begin{equation*}
    q+\frac{\rho-q}{1+\rho}\geq\frac{\rho+q}{2}.
\end{equation*}
Substituting the power-law bound on \(\gamma_{T_K}(\lambda)\) gives the rates \(T_K^{-(\rho-q)/2}\) and \(T_K^{1-(\rho-q)/2}\), respectively.

The cumulative polynomial exponent approaches \(1-(\rho-q)\) only as \(a\to\infty\).
The stretched-exponential schedules below attain this limit up to polylogarithmic factors.

\begin{restatable}{proposition}{stretchedExponentialRecommendationRegret}
\label{prop:stretched-exponential-recommendation-regret}
Suppose that \cref{ass:rkhs-model,ass:optimization-regularity,ass:sequential-observations,ass:initial-sublevel-component,ass:local-gradient-dominance} hold.
Assume \eqref{app:notes:eq:lastIterateRateInputs} for some $\rho\in(0,1]$.
Under \eqref{eq:stretched_exponential_batch_schedule}, on $\confEvent_\delta$,
\begin{equation}
    R_{T_K}^{\mathrm{rec}}
    =\widetilde{\mathcal O}\!\left(
        d^{1+\rho}\gamma_{T_K}(\lambda)T_K^{1-\rho}
      \right).
    \label{eq:stretched_exponential_recommendation_regret_rate}
\end{equation}
Consequently,
\begin{equation}
    \frac{R_{T_K}^{\mathrm{rec}}}{T_K}
    =\widetilde{\mathcal O}\!\left(
        d^{1+\rho}\gamma_{T_K}(\lambda)T_K^{-\rho}
      \right).
    \label{eq:average_recommendation_regret_rate}
\end{equation}
\end{restatable}

\begin{proof}
Apply the proof of \cref{prop:stretched-exponential-last-iterate-regret} to each prefix ending at batch $k-1$.
Its iteration-count bound gives, for $1\leq k\leq K$,
\begin{equation*}
    \Delta_k
    =\widetilde{\mathcal O}\!\left(
        d\,\gamma_{T_{k-1}}(\lambda)\exp(-\tau\rho k^s)
      \right).
\end{equation*}
Since $(k+1)^s-k^s\leq1$, the consecutive batch sizes satisfy
\begin{equation*}
    \frac{\batchsize_k}{\batchsize_{k-1}}
    \leq 2\exp\!\left(\tau\bigl((k+1)^s-k^s\bigr)\right)
    \leq 2e^\tau.
\end{equation*}
Together with $\batchsize_{k-1}=\Theta(d\exp(\tau k^s))$ and monotonicity of the maximum information gain, this gives
\begin{equation*}
    \batchsize_k\Delta_k
    =\widetilde{\mathcal O}\!\left(
        d^2\gamma_{T_K}(\lambda)\exp\!\left(\tau(1-\rho)k^s\right)
      \right).
\end{equation*}
Because $1-\rho\geq0$, this exponential factor is nondecreasing in $k$.
Bound it and the suppressed logarithmic factors by their terminal values, then sum the prefix bounds:
\begin{equation*}
    R_{T_K}^{\mathrm{rec}}
    =\batchsize_0\Delta_0+\sum_{k=1}^{K}\batchsize_k\Delta_k
    =\widetilde{\mathcal O}\!\left(
        d\Delta_0+d^2\gamma_{T_K}(\lambda)(K+1)
        e^{\tau(1-\rho)(K+1)^s}
      \right).
\end{equation*}
By \eqref{app:notes:eq:stretchedExponentialSampleCount}, the second term has order
\begin{equation*}
    d^{1+\rho}\gamma_{T_K}(\lambda)T_K^{1-\rho}
    (K+1)^{s+\rho(1-s)}.
\end{equation*}
Every fixed power of $K+1$ is polylogarithmic in $T_K$.
Absorbing this factor and the initial term proves \eqref{eq:stretched_exponential_recommendation_regret_rate}.
\end{proof}

Dividing \eqref{eq:stretched_exponential_recommendation_regret_rate} by \(T_K\) gives
\begin{equation*}
    \frac{R_{T_K}^{\mathrm{rec}}}{T_K}
    =\widetilde{\mathcal O}\!\left(
        d^{1+\rho}\gamma_{T_K}(\lambda)T_K^{-\rho}
      \right),
\end{equation*}
which, by \eqref{eq:stretched_exponential_last_iterate_regret_rate}, has the same rate as the corresponding last-iterate local simple regret up to logarithmic factors.

For the squared-exponential kernel, the logarithmic factors can be made explicit under the assumptions of \cref{cor:se-last-iterate-regret}, with the stretched-exponential schedule \eqref{eq:stretched_exponential_batch_schedule}.
Fix the dimension and all other parameters.
Apply the batch-size bound in \eqref{app:eq:se-last-iterate-batch-rate} at index $k-1$ and use $\batchsize_k/\batchsize_{k-1}\leq2e^\tau$.
For all sufficiently large $k$,
\begin{equation*}
    \batchsize_k\Delta_k
    =\mathcal O\!\left(
        d^2\frac{\batchsize_k}{\batchsize_{k-1}}
        (\log T_{k-1})^{d+5}
      \right)
    =\mathcal O\!\left(d^2(\log T_k)^{d+5}\right).
\end{equation*}
The finite prefix contributes a constant to cumulative recommendation regret.
Moreover, \eqref{app:notes:eq:stretchedExponentialSampleCount} gives $K+1=\mathcal O((\log T_K)^{1/s})$.
Summing the prefix bounds in \eqref{app:notes:eq:cumulativeRecommendationRegretBatches} therefore yields, on $\confEvent_\delta$,
\begin{equation*}
    R_{T_K}^{\mathrm{rec}}
    =\mathcal O\!\left(d^2(\log T_K)^{d+5+1/s}\right).
\end{equation*}
This proves \eqref{eq:se_explicit_average_recommendation_regret}.
Dividing by $T_K$ gives the average recommendation-regret bound, which for $s=1/2$ becomes $\mathcal O(d^2(\log T_K)^{d+7}/T_K)$.

The geometric schedule attains the same evaluation-budget exponent while placing a constant fraction of the total budget in the final batch.

\begin{proposition}\label{app:notes:prop:geometricRecommendationRegretRate}
Suppose that \cref{ass:initial-sublevel-component,ass:local-gradient-dominance} hold.
Fix \(\rho\in(0,1]\) and assume \eqref{app:notes:eq:lastIterateRateInputs}.
For \(\theta\in(\kappa,1)\), use the geometric schedule
\begin{equation*}
    \batchsize_k
    =2d\left\lceil\theta^{-k/\rho}\right\rceil.
\end{equation*}
Then, on \(\confEvent_\delta\),
\begin{equation}\label{app:notes:eq:geometricRecommendationRegretRate}
    R_{T_K}^{\mathrm{rec}}
    =\widetilde{\mathcal O}\!\left(
        d^{1+\rho}\gamma_{T_K}(\lambda)T_K^{1-\rho}
      \right).
\end{equation}
\end{proposition}

\begin{proof}
The geometric schedule satisfies
\begin{equation*}
    \batchsize_k=\Theta\!\left(d\theta^{-k/\rho}\right),
    \qquad
    T_k=\Theta\!\left(d\theta^{-k/\rho}\right).
\end{equation*}
Applying \eqref{app:notes:eq:geometricLastIterateRate} to each prefix of the schedule and using monotonicity of the maximum information gain gives, for \(1\leq k\leq K\),
\begin{align*}
    \Delta_k
    &=\widetilde{\mathcal O}\!\left(
        d^{1+\rho}\gamma_{T_{k-1}}(\lambda)T_{k-1}^{-\rho}
      \right) \\
    &=\widetilde{\mathcal O}\!\left(
        d\,\gamma_{T_K}(\lambda)\theta^{k-1}
      \right).
\end{align*}
Consequently,
\begin{equation}\label{app:notes:eq:geometricWeightedRecommendationGap}
    \batchsize_k\Delta_k
    =\widetilde{\mathcal O}\!\left(
        d^2\gamma_{T_K}(\lambda)\theta^{k(1-1/\rho)}
      \right).
\end{equation}

Because \(\rho\in(0,1]\), the exponent \(1-1/\rho\) is nonpositive, and the explicit geometric factor on the right-hand side of \eqref{app:notes:eq:geometricWeightedRecommendationGap} is nondecreasing in \(k\).
The suppressed polylogarithmic factors can likewise be bounded by their values at \(K\).
Therefore,
\begin{equation*}
    R_{T_K}^{\mathrm{rec}}
    =\widetilde{\mathcal O}\!\left(
        d\Delta_0
        +K d^2\gamma_{T_K}(\lambda)\theta^{K(1-1/\rho)}
      \right).
\end{equation*}
The relation \(T_K=\Theta(d\theta^{-K/\rho})\) implies \(K=\Theta(\log(T_K/d))\), so the factor \(K\) is absorbed by \(\widetilde{\mathcal O}\).
Moreover,
\begin{equation*}
    d^2\gamma_{T_K}(\lambda)\theta^{K(1-1/\rho)}
    =\Theta\!\left(
        d^{1+\rho}\gamma_{T_K}(\lambda)T_K^{1-\rho}
      \right).
\end{equation*}
The initial term \(\batchsize_0\Delta_0=\mathcal O(d\Delta_0)\) is absorbed into this bound, which proves \eqref{app:notes:eq:geometricRecommendationRegretRate}.
\end{proof}

Dividing \eqref{app:notes:eq:geometricRecommendationRegretRate} by \(T_K\) and comparing with \eqref{app:notes:eq:geometricLastIterateRate} shows that the average recommendation regret again has the same rate as the last-iterate local simple regret.
For the geometric schedule, the conditions in \eqref{eq:cumulative_recommendation_schedule_constants} hold precisely when \(\theta>\kappa^\rho\).
The direct argument above gives the stated rate on the full range \(\theta>\kappa\) because it bounds the transient contribution at the target regret rate instead of requiring that contribution to be summable.

\newpage We conclude by substituting the kernel exponents used in \cref{cor:matern-last-iterate-regret,cor:se-last-iterate-regret}.

\begin{corollary}\label{app:notes:cor:kernelRecommendationRegretRates}
Suppose that \cref{ass:initial-sublevel-component,ass:local-gradient-dominance} hold.
On \(\confEvent_\delta\), the following statements hold.
\begin{enumerate}[label=\textup{(\roman*)}]
    \item Let \(k\) be a Mat\'ern-\(\nu\) kernel with \(\nu>1\),
\(\nu\notin\NN\), and \(q_\nu<\rho_\nu\).
Under the polynomial schedule with $a=a_\nu^\star:=(1+q_\nu)/(\rho_\nu-q_\nu)$ as in \eqref{app:notes:eq:canonicalLastIteratePolynomialSchedule},
    \begin{equation}\label{app:notes:eq:maternPolynomialRecommendationRegretRate}
        R_{T_K}^{\mathrm{rec}}
        =\widetilde{\mathcal O}\!\left(
            d^{5/3}\gamma_{T_K}(\lambda)
            T_K^{1-\frac{3\rho_\nu+2q_\nu}{5}}
          \right)
        =\widetilde{\mathcal O}\!\left(
            d^{5/3}T_K^{1-\frac35(\rho_\nu-q_\nu)}
          \right).
    \end{equation}
Under either \eqref{eq:stretched_exponential_batch_schedule} with any \(\tau>0\) and \(s\in(0,1)\), or \eqref{app:notes:eq:geometricBatchSchedule} with \(\rho=\rho_\nu\) and any \(\theta\in(\kappa,1)\),
    \begin{equation}\label{app:notes:eq:maternFastRecommendationRegretRate}
        R_{T_K}^{\mathrm{rec}}
        =\widetilde{\mathcal O}\!\left(
            d^{5/3}\gamma_{T_K}(\lambda)T_K^{1-\rho_\nu}
          \right)
        =\widetilde{\mathcal O}\!\left(
            d^{5/3}T_K^{1-(\rho_\nu-q_\nu)}
          \right).
    \end{equation}

    \item Let \(k\) be the squared-exponential kernel.  Under the polynomial
schedule \(\batchsize_k=2d(k+1)\),
    \begin{equation}\label{app:notes:eq:sePolynomialRecommendationRegretRate}
        R_{T_K}^{\mathrm{rec}}
        =\widetilde{\mathcal O}\!\left(
            d^{3/2}\gamma_{T_K}(\lambda)T_K^{1/2}
          \right)
        =\widetilde{\mathcal O}\!\left(
            d^{3/2}T_K^{1/2}
          \right).
    \end{equation}
Under either \eqref{eq:stretched_exponential_batch_schedule} with any \(\tau>0\) and \(s\in(0,1)\), or \eqref{app:notes:eq:geometricBatchSchedule} with \(\rho=1\) and any \(\theta\in(\kappa,1)\),
    \begin{equation}\label{app:notes:eq:seFastRecommendationRegretRate}
        R_{T_K}^{\mathrm{rec}}
        =\widetilde{\mathcal O}\!\left(
            d^2\gamma_{T_K}(\lambda)
          \right)
        =\widetilde{\mathcal O}\!\left(d^2\right).
    \end{equation}
Thus the dependence on \(T_K\) in \eqref{app:notes:eq:seFastRecommendationRegretRate} is confined to the polylogarithmic factors suppressed by \(\widetilde{\mathcal O}\).
\end{enumerate}
\end{corollary}

\begin{proof}
For the Mat\'ern kernel, substitute \(\rho=\rho_\nu\) into \cref{app:notes:prop:polynomialRecommendationRegretRate,prop:stretched-exponential-recommendation-regret,app:notes:prop:geometricRecommendationRegretRate}.
This first gives the information-gain-explicit rates.
Substitution of \(\gamma_t(\lambda)=\widetilde{\mathcal O}(t^{q_\nu})\) gives the power-law rates.
The exponent and dimension bounds are the same as in the proof of \cref{cor:matern-last-iterate-regret}.
For the squared-exponential kernel, substitute \(\rho=1\), \(\gamma_t(\lambda)=\widetilde{\mathcal O}(1)\), and \(a^\star=1\), retaining the exact dimension exponent from the proof of \cref{app:notes:prop:polynomialRecommendationRegretRate}.
\end{proof}

Thus the average recommendation regret \(R_{T_K}^{\mathrm{rec}}/T_K\) has the kernel-dependent rates displayed for last-iterate local simple regret in \cref{cor:matern-last-iterate-regret,cor:se-last-iterate-regret,cor:geometric-kernel-last-iterate-regret}.
In particular, the entries in the table above also give the average recommendation-regret rates.

\section[Numerical Illustrations]{NUMERICAL ILLUSTRATIONS}
\label{app:additional-numerics}

The illustrations compute the finite-design quantities entering the analysis.
These calculations use query geometry and the regret recursion, without simulating objective observations or optimization trajectories.
\Cref{fig:gradient-bounds} compares gradient-width bounds with posterior uncertainty, while \cref{fig:batch-schedule-bounds} propagates a gradient-error bound through the regret recursion.
\Cref{tab:numerical-parameters} gives the parameters for both calculations.

\begin{table}[htbp]
    \centering
    \caption{Parameters for the numerical illustrations.
    All kernels have unit variance and lengthscale.}
    \label{tab:numerical-parameters}
    \small
    \renewcommand{\arraystretch}{1.18}
    \begin{tabular}{@{}>{\raggedright\arraybackslash}p{0.25\textwidth}>{\raggedright\arraybackslash}p{0.34\textwidth}>{\raggedright\arraybackslash}p{0.34\textwidth}@{}}
        \toprule
        & \textbf{Gradient widths (\cref{fig:gradient-bounds})} & \textbf{Batch schedules (\cref{fig:batch-schedule-bounds})} \\
        \midrule
        Kernel & SE; Mat\'ern-$5/2$ & SE \\
        Dimension $d$ & $16$ & $1$ \\
        Domain $\domain$ & $\overline B_2$ & $[-2,2]$ \\
        Reference design region & $\overline B_1$ about the target & $[-1,1]$ about the current iterate \\
        Regularization $\lambda$ & $0.01,\ 0.001$ & $0.001$ \\
        Evaluation budgets & Posterior: $\batchsize=32,64,128,256$; bounds also at $512,1024$ & Complete batches within $10^6$ evaluations \\
        Prior data & None, or a 64-point batch centered at $0.2e_1$ & Widths without prior observations \\
        Statistical parameters & --- & $B=1$, $R=0.005$, $\delta=0.05$ \\
        Descent parameters & --- & $L=1$, $U_0=0.05$, $\kappa=0.1,0.7$, $\mu=1-\kappa$ \\
        Polynomial schedules & --- & $a=1,2,4$ \\
        Stretched-exponential schedules & --- & $s=0.5$; $\tau=0.25,0.5,1$ \\
        \bottomrule
    \end{tabular}
\end{table}

\subsection{Gradient-Estimation Illustrations}
\label{app:numerical-gradient-bounds}

For a query design $Z$, we compute the trace of its posterior gradient covariance at zero.
The central-difference curve uses $m=\batchsize/(2d)$ observations at each point $\pm he_i$.
We choose $h\in[10^{-4},1]$ by numerically minimizing $d(A(h)+\lambda/(2mh^2))$ from \eqref{eq:central_difference_error_function}.
Computing this expression gives the bound curve; conditioning the GP on the same query points gives the stencil posterior curve.
Their difference is the gain from replacing the central-difference weights by posterior-optimal weights.

For the SE bound, we use the Chebyshev--Lobatto nodes $t_j=r\cos(j\pi/p)$ and differentiation weights $w=(w_{j,p}^{(r)})_{j=0}^p$ from \eqref{eq:appendix_chebyshev_rule} on each coordinate axis.
Each node is repeated $m=\lfloor \batchsize/(d(p+1))\rfloor$ times.
With $K_{ij}=\exp(-(t_i-t_j)^2/2)$ and $c_j=t_j\exp(-t_j^2/2)$, the variational identity yields
\begin{equation}
    E_{d,\lambda}(\batchsize;\overline B_1)
    \leq d\left(1-2w^\top c+w^\top Kw+\frac{\lambda}{m}\norm{w}^2\right).
    \label{eq:numerical_lobatto_bound}
\end{equation}
We compute the squared RKHS residual in the first three terms directly and select the smallest bound over admissible degrees $p\geq2$, $\batchsize\geq2d(p+1)$, and numerically chosen radii $r\in[10^{-4},1]$.
Unused observations receive zero estimator weight.
This computes the bounds for the finite differentiation rules underlying the SE analysis without assigning numerical values to the constants in its asymptotic rate.

The GI curves report the smallest posterior trace found by numerical optimization.
For GI with prior data, a 64-point GI batch is translated to $0.2e_1$ and held fixed as $\batchsize$ varies.
The bound curves ignore these prior data, whereas the conditional covariance uses all $64+\batchsize$ observations.

\subsection{Batch-Schedule Bounds}
\label{app:numerical-batch-schedules}

\begin{figure}[ht]
    \centering \includegraphics[width=3.25in]{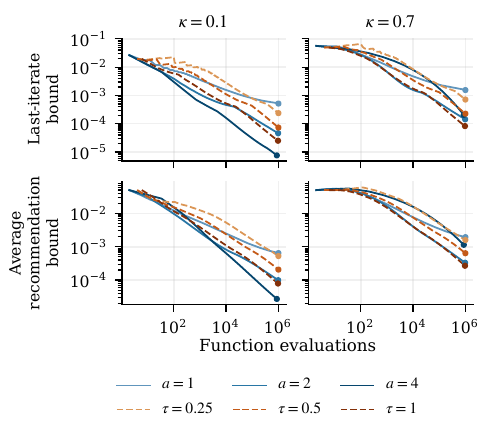} \caption{Last-iterate and average recommendation regret bounds for SE under polynomial (solid) and stretched-exponential (dashed) batch schedules.
    Columns vary contraction with identical squared gradient-error bounds.
    Markers show the last completed batch within $10^6$ evaluations.}
    \label{fig:batch-schedule-bounds}
\end{figure}

\Cref{fig:batch-schedule-bounds} shows that the asymptotic advantage of stretched-exponential schedules need not translate into smaller bounds at a fixed budget.
At the marked endpoints, both bounds are smallest for $a=4$ when $\kappa=0.1$ and for $\tau=1$ when $\kappa=0.7$.
The schedule with $\tau=1$ permits $103$ updates compared with $18$ for $a=4$, an advantage when early errors decay slowly.
The ordering also depends on the regret measure.
At $\kappa=0.7$, $a=4$ gives a smaller last-iterate bound than $\tau=0.5$, but a larger bound on average recommendation regret.

For each schedule in \eqref{eq:polynomial_batch_schedule} or \eqref{eq:stretched_exponential_batch_schedule}, we combine a squared posterior gradient width computed without prior observations with a bound on the confidence factor.
We first compute posterior derivative variances for supports $z_i=h\cos(\pi i/(n-1))$, $i=0,\ldots,n-1$, using $n\in\{2,4,8,12,16,24,32\}$ and $h\in\{0.05,0.1,0.2,0.4,0.7,1\}$.
For $m=\lfloor \batchsize/n\rfloor\geq1$ replicates per point, these are
\begin{equation}
    W(\batchsize;n,h)=1-c^\top\left(K+\frac{\lambda}{m}I_n\right)^{-1}c,
    \label{eq:numerical_comparison_width}
\end{equation}
where $K=(k(z_i,z_j))_{i,j}$ and $c=(z_i e^{-z_i^2/2})_i$.
Taking the minimum over these supports and the prior variance, one, defines $W(\batchsize)$.
Padding with additional observations gives $E_{1,\lambda}(\batchsize;[-1,1])\leq W(\batchsize)$.

To compute the confidence bound, expand the SE kernel in features $\phi_j(x)=e^{-x^2/2}x^j/\sqrt{j!}$.
Truncating after $n$ terms leaves a positive-semidefinite residual whose diagonal on $[-2,2]$ is at most $\epsilon_n=\PP\{N\geq n\}$ for $N\sim\operatorname{Poisson}(4)$.
Indeed, the residual diagonal is $\sum_{j=n}^{\infty}e^{-x^2}x^{2j}/j!$, the tail probability of a Poisson variable with mean $x^2\leq4$.
The retained Gram matrix has rank at most $n$ and trace at most $t$, while the residual has trace at most $t\epsilon_n$.
Concavity of the logarithm and the trace bound on the residual therefore give $\gamma_t(\lambda)\leq\widehat\gamma_t$, where
\begin{equation}
    \widehat\gamma_t
    :=\min\left\{\frac{t}{2\lambda},\,
      \min_{1\leq n\leq128}
      \left[\frac n2\log\left(1+\frac{t}{n\lambda}\right)
      +\frac{t\epsilon_n}{2\lambda}\right]\right\}.
    \label{eq:numerical_information_bound}
\end{equation}
Starting from $U_0=0.05$, we propagate these bounds as
\begin{equation}
    U_{k+1}=\kappa U_k+\frac{\widehat\xi_k}{2L},
    \qquad
    \widehat\xi_k=\left[2B^2+\frac{4R^2}{\lambda}
    \left(\widehat\gamma_{T_k}+\log\frac1\delta\right)\right]W(\batchsize_k).
    \label{eq:numerical_regret_recursion}
\end{equation}
Since $\xi_k\leq\widehat\xi_k$, \eqref{eq:local_gap_recursion} gives $\Delta_k\leq U_k$ on $\confEvent_\delta$ whenever $\Delta_0\leq U_0$.
We plot $U_{K+1}$ and $T_K^{-1}\sum_{k=0}^K \batchsize_kU_k$, which bound last-iterate and average recommendation regret, respectively.
Each batch contributes its size times the pre-update bound, and each schedule stops before the next full batch would exceed the evaluation budget.

We verify \cref{ass:initial-sublevel-component,ass:local-gradient-dominance} for the two contraction factors in \cref{fig:batch-schedule-bounds}.
Consider $\fstar(x)=-A k(x,0)=-A e^{-x^2/2}$ with $x^{(0)}=1/4$.
For $\kappa=0.1$ and $\kappa=0.7$, take $(A,u)=(1,1/3)$ and $(A,u)=(2/3,1)$, respectively.
In both cases, $\norm{\fstar}_{\rkhs}=A\leq B$, $\abs{\fstar''(x)}\leq A\leq L$ and $\Delta_0=A(1-e^{-1/32})\leq U_0$.
Setting $c=\fstar(u)$ gives $\mathcal C_c=[-u,u]$, $f^\diamond=\fstar(0)=-A$ and $\mathcal C_c+[-1,1]\subseteq\domain$.
For $0<\abs{x}\leq u$, the ratio
\begin{equation*}
    \frac{\abs{\fstar'(x)}^2}{2(\fstar(x)-f^\diamond)}
    =A e^{-t}\frac{t}{e^t-1},
    \qquad t=\frac{x^2}{2},
\end{equation*}
decreases with $t$ and exceeds $\mu=1-\kappa$ at $\abs{x}=u$.
Thus \eqref{eq:local_gradient_dominance} holds on $\mathcal C_c$, with equality at $x=0$.

Across all six schedules, the largest value of $\widehat\xi_k$ computed within the budget is less than $0.043$.
For $x\in\mathcal C_c$ with $\fstar(x)\geq c-\xi_{\max}/(2L)$, \eqref{eq:local_gradient_dominance} gives
\begin{equation*}
    \abs{\fstar'(x)}^2
    \geq 2\mu\left(c-f^\diamond-\frac{\xi_{\max}}{2L}\right)
    \geq 0.043 \geq \xi_{\max}.
\end{equation*}
Hence both components satisfy \cref{ass:initial-sublevel-component} throughout the prescribed budget.

\end{document}